\RequirePackage{fix-cm}
\PassOptionsToPackage{table,dvipsnames}{xcolor}
\documentclass[a4paper]{article}
\makeatletter

\RequirePackage[top=2.25cm, bottom=2.5cm, left=2.5cm, right=2.5cm, columnsep=0.65cm]{geometry}
\RequirePackage{microtype}
\RequirePackage{placeins}
\RequirePackage{hyphenat}
\RequirePackage{setspace}
\RequirePackage{parskip}
\RequirePackage[latin, english]{babel}
\RequirePackage{lipsum}
\RequirePackage{etoolbox}

\DisableLigatures[f]{family=sf*} 

\RequirePackage{graphicx}

\RequirePackage{booktabs}
\RequirePackage{nicematrix}
\RequirePackage{multirow}
\RequirePackage{bm}

\RequirePackage[most]{tcolorbox}
\RequirePackage{xcolor}
\definecolor{metabg}{HTML}{EDF1FA} 
\definecolor{metablue}{HTML}{5276F6} 
\definecolor{metafg}{HTML}{1C2B33}

\RequirePackage{mathtools,amssymb,subcaption}
\RequirePackage{hyperref}
\RequirePackage[capitalize,noabbrev,nameinlink]{cleveref}

\hypersetup{
    colorlinks=true,
    linkcolor=cyan,
    citecolor=cyan,
    filecolor=magenta,      
    urlcolor=magenta,
    }

\RequirePackage[round,authoryear]{natbib}
\def\bibfont{\small}

\RequirePackage{titlesec}
\titleformat*{\paragraph}{\bfseries}
\titleformat*{\section}{\Large\sffamily\bfseries}
\titleformat*{\subsection}{\large\sffamily\bfseries}
\titleformat*{\subsubsection}{\normalsize\sffamily\bfseries}
\DeclareTextFontCommand{\textbf}{\bfseries\sffamily}

\RequirePackage{caption}
\DeclareCaptionLabelSeparator{custom}{}
\DeclareCaptionFormat{custom}{{\sffamily\textbf{#1 #2}} #3}
\RequirePackage[T1]{fontenc}
\RequirePackage[scale=0.875]{tgheros}

\renewcommand\addtolist[5][]{
  \begingroup
    \if\relax#3\relax\def\sep{}\else\def\sep{#5}\fi
    \let\protect\@unexpandable@protect 
    \xdef#3{\expandafter{#3}\sep #4[#1]{#2}}%
  \endgroup
}

\newcommand\authorlist{}
\newcommand\authorformat[2][]{{\sffamily \bfseries #2$^{#1}$}}
\renewcommand\author[2][]{\addtolist[#1]{#2}{\authorlist}{\authorformat}{, }}

\newcommand\affiliationlist{}

\newcommand\contributionlist{}

\newcommand\metadatalist{}
\newcommand\metadataformat[2][]{{\small {\sffamily \bfseries #1:} #2}}
\newcommand\metadata[2][]{\addtolist[#1]{#2}{\metadatalist}{\metadataformat}{\par}}

\renewcommand{\abstract}[1]{\def\abstractlist{{\color{metafg} #1}}}

\renewcommand\date[1]{\metadata[\faCalendar\ Date]{#1}}

\renewcommand{\title}[1]{\newcommand{\titlelist}{{\huge\sffamily\bfseries #1}}}

\newcommand{\mymaketitle}{%
  \tcbset{enhanced,frame hidden}
  \tcbset{left=0.5cm}
  \tcbset{right=0.5cm}
  \tcbset{top=0.30cm,bottom=0.30cm}
  \tcbset{arc=10pt}
  \tcbset{colback=metabg}
  \tcbset{before skip=0pt}
  \tcbset{grow to left by=1.5pt}
  \tcbset{grow to right by=1.5pt}
  \tcbset{overlay={\node[
    anchor=south east,
    at= (frame.south east),
    xshift=-0.5cm,
    yshift=0.5cm] {};}}
  \begin{tcolorbox}
    \setlength{\parindent}{0cm}
    \setlength{\parskip}{0.5cm}
    {
      \setlength{\parskip}{0cm}
      \centering
      \nohyphens
      {
        \setstretch{1.618}
        \titlelist\par
      }
      \vskip 0.2cm
      {
        \centering
        \authorlist\par
        \vskip 0.2cm
        \affiliationlist\par
        \contributionlist\par
      }
    }
    \setlength{\parskip}{0.30cm}%
\abstractlist\par
\ifdefempty{\metadatalist}{}{%
  \vskip 0.10cm
  {\setlength{\parskip}{0cm}\metadatalist\par}%
}
  \end{tcolorbox}
  \tcbset{reset}
  \FloatBarrier
}

\if@twocolumn%
\renewcommand{\maketitle}{
\twocolumn[%
  \mymaketitle
  \vskip 0.38cm
]
}%
\else%
\renewcommand{\maketitle}{
  \mymaketitle
}%
\fi

\makeatother
\usepackage{tabularx,pifont,needspace,enumitem,fancyhdr}
\usetikzlibrary{arrows.meta,calc,fit,positioning}
\definecolor{selfevolagent_dark}{HTML}{1B42E0}
\definecolor{papercolor}{HTML}{EDF1FA}
\newcommand{\bench}{CodeWorld-Bench}

\newcommand{\cwgroupdivider}{\noalign{%
  \vskip 1.5pt
  \hbox to \linewidth{\xleaders\hbox{\rule{3pt}{0.4pt}\kern 2pt}\hfill}%
  \vskip 1.5pt}}

\newcommand{\cmark}{\ding{51}}
\newcommand{\xmark}{\ding{55}}
\newcommand{\pmark}{$\circ$}

\definecolor{ink}{HTML}{25272A}
\definecolor{guideblue}{HTML}{355D80}
\definecolor{editred}{HTML}{A45136}

\newcommand{\cwtable}{\centering\footnotesize\setlength{\tabcolsep}{3pt}\renewcommand{\arraystretch}{1.09}}
\title{\setstretch{1.0}\fontsize{18.4}{21.5}\selectfont
  \textcolor{selfevolagent_dark}{CodeWorld-Bench: Evaluating Code-to-Video Pipelines}\\[1pt]%
  \textcolor{selfevolagent_dark}{from Scene Construction to Video Synthesis}}
\usepackage{fontawesome5}
\renewcommand{\authorlist}{%
  \vspace{4pt}\begingroup\centering\rmfamily\bfseries\fontsize{10pt}{12pt}\selectfont
  \hypersetup{hidelinks}\color{black}%
  \href{https://github.com/YiMu-VidGen/CodeWorld-Bench}{\raisebox{-.14em}{\includegraphics[height=.95em]{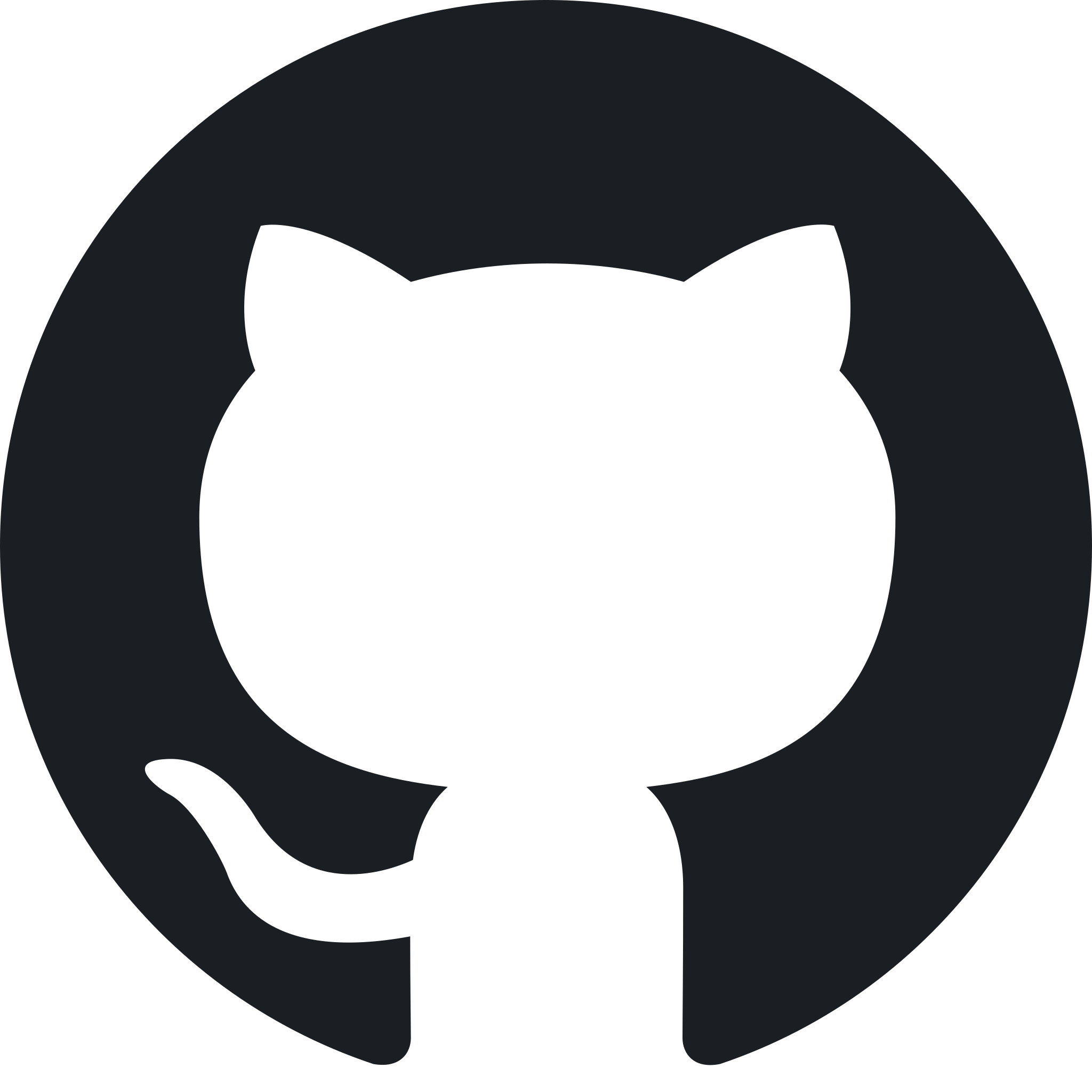}}\hspace{.35em}GitHub}%
  \hspace{1.65em}%
  \href{https://huggingface.co/datasets/YiMu-VidGen/CodeWorld-Bench}{\raisebox{-.16em}{\includegraphics[height=1em]{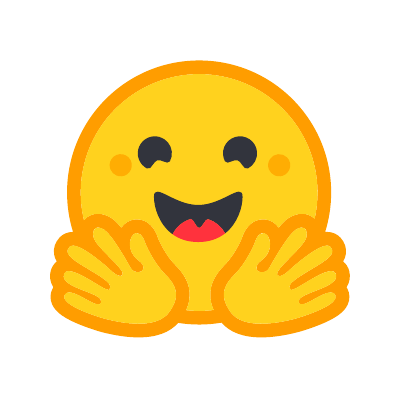}}\hspace{.35em}Hugging Face}%
  \hspace{1.65em}%
  \href{https://yimu-vidgen.github.io/CodeWorld-Bench/}{\raisebox{-.095em}{\resizebox{!}{.86em}{\faIcon{home}}}\hspace{.35em}Homepage}\par
  \endgroup}
\newcommand{\frontRole}[2]{%
  \par\noindent\hangindent=0.235\linewidth\hangafter=1%
  \makebox[0.235\linewidth][l]{\sffamily\bfseries\color{selfevolagent_dark!77!black}#1}%
  #2\par\vspace{0.48em}%
}
\abstract{{\fontsize{11}{14.3}\selectfont In code-to-video generation, a coding agent writes a scene program whose rendering guides video synthesis. Providing a reference animation lets us test how well a generator follows a plan, but creating that plan is itself part of the task. To evaluate the full pipeline, we introduce \textbf{\bench{}}, which pairs recordings of the intended shots with editable reference programs across six task families. Each program renders a common guide for comparing generators on the same shot. Replay shows which requested actions occur and what the camera captures at sampled times. We assess the final video separately for task satisfaction and fidelity to the guide. Our evaluation covers 12 coding agent configurations and ten video generators. For the six generators that support direct generation, the pipeline with untextured agent-built guides raises the mean task score by 25.17 points out of 100, about two thirds of the gain with reference guides. Generators also reproduce errors in the plans they follow. We change one event in each of ten reference programs while keeping the request fixed. Across four generators, we detect the specified violation in 31 of 40 videos from edited guides and in none of the 40 controls.
\par} 
\par\begingroup
\setlength{\parskip}{0pt}%
\setlength{\parindent}{0pt}%
\vspace{0.9em}%
{\color{selfevolagent_dark!25!papercolor}\hrule height 0.45pt}%
\vspace{0.85em}%
\fontsize{10pt}{13.5pt}\selectfont
{\raggedright
\frontRole{Project Leader}{\mbox{Yuhao Liu$^{1}$}}
\frontRole{Core Contributors}{\mbox{Yunqiao Yang$^{1,2}$}, \mbox{Yuhao Liu$^{1}$}}
\frontRole{Contributors}{\mbox{Jiale Yuan$^{1,2}$}, \mbox{Rongjin Guo$^{1}$}, \mbox{Dong Liang$^{1}$}, \mbox{Yanghao Wang$^{1}$}, \newline \mbox{Leung Ka Chun$^{1}$}, \mbox{Yiling Kuang$^{1}$}, \mbox{Hongrui Wang$^{1}$}}
\frontRole{Correspondence}{\mbox{Rui Liu$^{1}$}, \mbox{Hongsheng Li$^{1,2}$}}
}
\vspace{0.45em}
{\fontsize{9pt}{11.7pt}\selectfont\centering
$^{1}$\,Huawei Research\qquad $^{2}$\,CUHK MMLab\par}
\endgroup
}
\hypersetup{allcolors=guideblue,pdftitle={CodeWorld-Bench: Evaluating Code-to-Video Pipelines from Scene Construction to Video Synthesis},pdfauthor={Yunqiao Yang, Yuhao Liu, Jiale Yuan, Rongjin Guo, Dong Liang, Yanghao Wang, Leung Ka Chun, Yiling Kuang, Hongrui Wang, Rui Liu, Hongsheng Li},pdfsubject={Technical Report v3.9}}
\fancypagestyle{cover}{%
  \fancyhf{}
  \fancyhead[R]{\includegraphics[height=6mm]{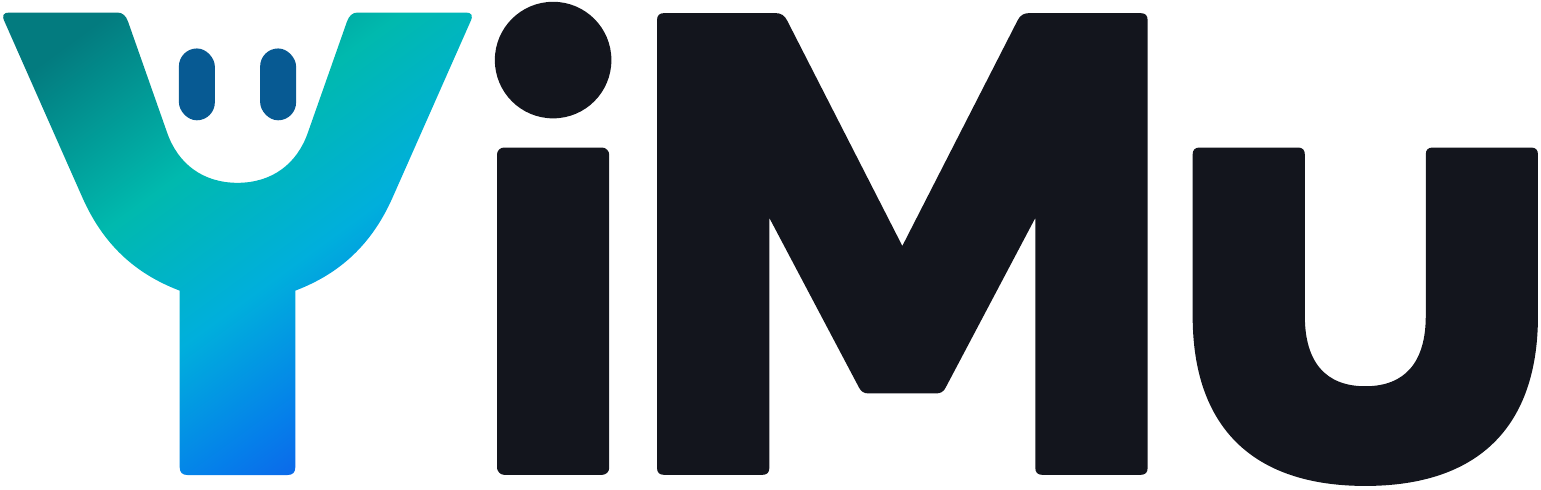}}
  \fancyfoot[C]{}}
\definecolor{sectionink}{HTML}{152F51}
\definecolor{accentink}{HTML}{254FAD}
\definecolor{folioink}{HTML}{536982}
\titleformat{\section}{\Large\sffamily\bfseries\color{sectionink}}{\textcolor{accentink}{\thesection}}{.65em}{}
\titleformat{\subsection}{\large\sffamily\bfseries\color{sectionink}}{\textcolor{accentink}{\thesubsection}}{.6em}{}
\titleformat{\subsubsection}{\normalsize\sffamily\bfseries\color{sectionink}}{\thesubsubsection}{.6em}{}
\titlespacing*{\section}{0pt}{15pt plus 2pt minus 2pt}{7pt}
\titlespacing*{\subsection}{0pt}{11pt plus 2pt minus 1pt}{5pt}
\titlespacing*{\subsubsection}{0pt}{9pt}{4pt}
\titlespacing*{\paragraph}{0pt}{6pt plus 1pt minus 1pt}{.6em}
\DeclareCaptionFormat{cwreport}{{\sffamily\bfseries\color{accentink}#1 #2}\enspace#3}
\newcommand{\cwfolio}{\sffamily\small\color{accentink}\thepage}
\fancypagestyle{reportbody}{%
  \fancyhf{}
  \fancyfoot[R]{\cwfolio}
  \fancyfoot[L]{\sffamily\footnotesize\color{folioink}CodeWorld-Bench}}
\fancypagestyle{supplement}{%
  \fancyhf{}
  
  \fancyfoot[L]{\sffamily\footnotesize\color{folioink}\nouppercase{\leftmark}}
  \fancyfoot[R]{\cwfolio}}
\begin{document}
\thispagestyle{cover}
\maketitle
\vspace{15pt}
\noindent\begin{minipage}{\linewidth}
\captionsetup{font=normalsize,skip=8pt}
\captionsetup{type=figure}
\centering
\includegraphics[width=\textwidth]{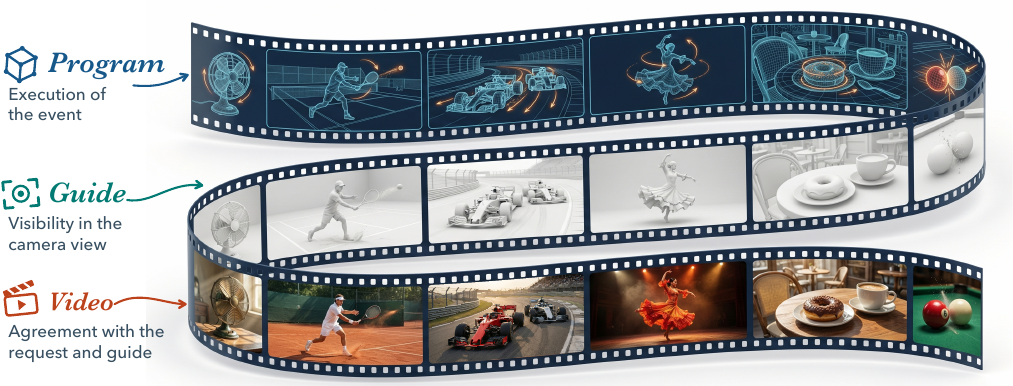}
\par\vspace{2pt}
{\small\textcolor{guideblue}{\textbf{Task satisfaction}}\quad Video vs.\ request\qquad\quad
\textcolor{editred}{\textbf{Guide fidelity}}\quad Video vs.\ rendered guide\par}
\caption{\textbf{Following an event through the code-to-video pipeline.} We check whether the event occurs in the program, appears in the guide, and survives video synthesis.}
\label{fig:concept}
\end{minipage}
\clearpage
\section{Introduction}
Video generators can synthesize detailed shots from short prompts and reference images~\citep{zheng2025vbench2}. Directing and editing these shots requires fine control over when actions occur, how subjects interact, and what the camera shows~\citep{li2026humanctrl}. A few words can specify which actions must coincide or what should trigger a movement. Planning how each subject and the camera should move to meet those constraints is considerably harder~\citep{sun2025t2vcompbench}.

Object trajectories and camera paths give users precise control once they have planned the motion~\citep{wang2024motionctrl,he2024cameractrl}. \emph{Code-to-video generation} delegates this planning to a coding agent~\citep{chen2026cwm,huang2026pwm}. Given a request and an opening image, the agent writes a program that coordinates the action with the camera. A renderer turns it into a simplified animation, or \emph{guide}, for a video generator to follow~\citep{fang2026solarrenderer,lu2026streamrender}.

\begin{figure}[!htbp]
\centering
\begingroup
\setlength{\tabcolsep}{1pt}
\renewcommand{\arraystretch}{0.94}
\sffamily\footnotesize
\begin{tabular}{@{}lccccc@{}}
&\multicolumn{3}{c}{\textcolor{guideblue}{\bfseries Hold the pose as the camera orbits}}&\multicolumn{2}{c}{\textcolor{editred}{\bfseries Landing}}\\
\cmidrule(lr){2-4}\cmidrule(lr){5-6}
&1.33\,s&2.67\,s&4.00\,s&4.83\,s&5.33\,s\\[2pt]
\bfseries Direct&\raisebox{-.5\height}{\includegraphics[width=.167\linewidth]{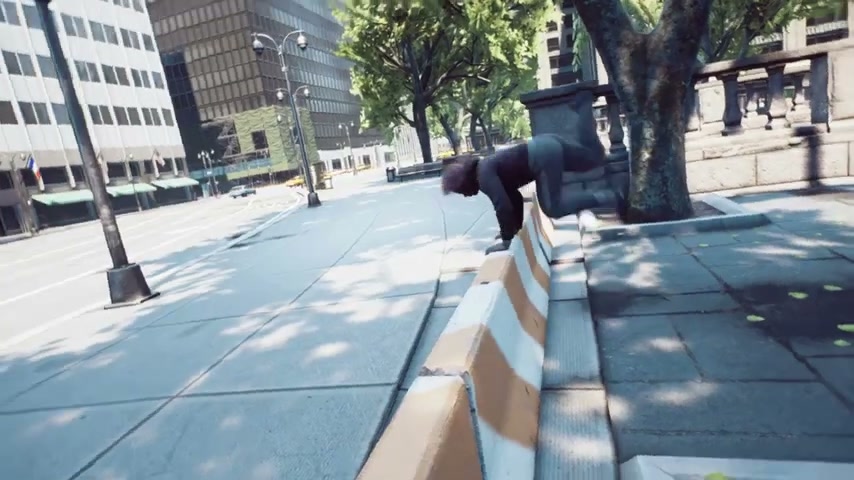}}&\raisebox{-.5\height}{\includegraphics[width=.167\linewidth]{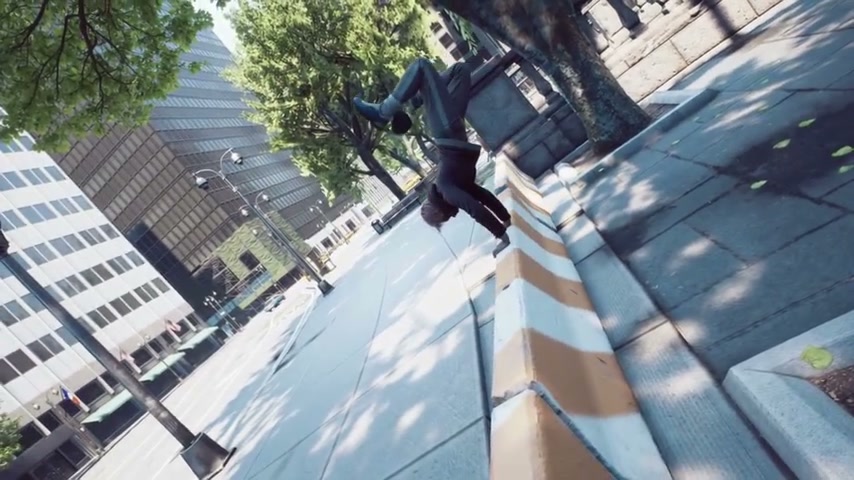}}&\raisebox{-.5\height}{\includegraphics[width=.167\linewidth]{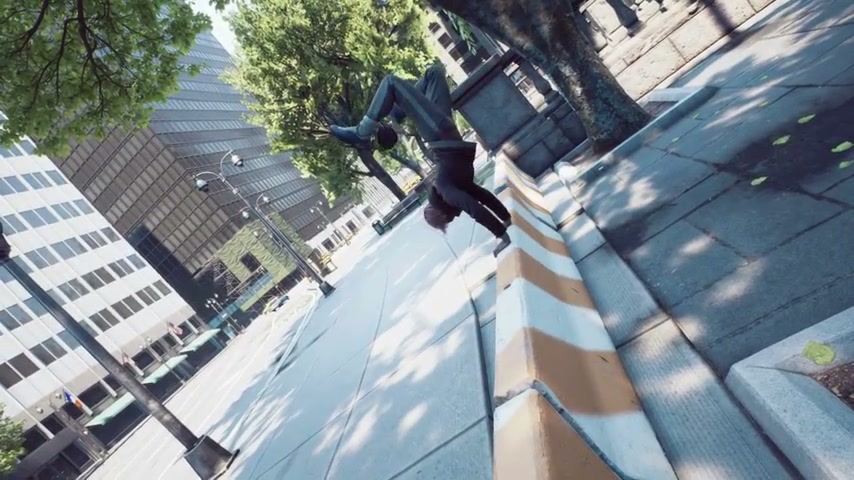}}&\raisebox{-.5\height}{\includegraphics[width=.167\linewidth]{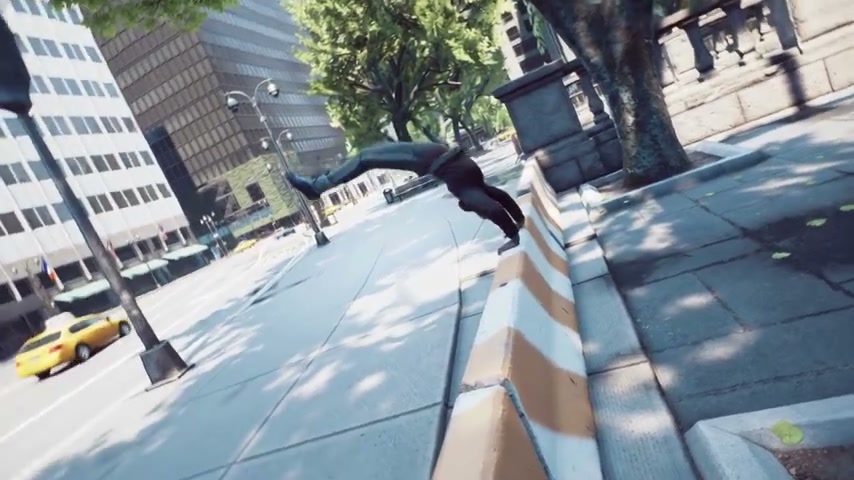}}&\raisebox{-.5\height}{\includegraphics[width=.167\linewidth]{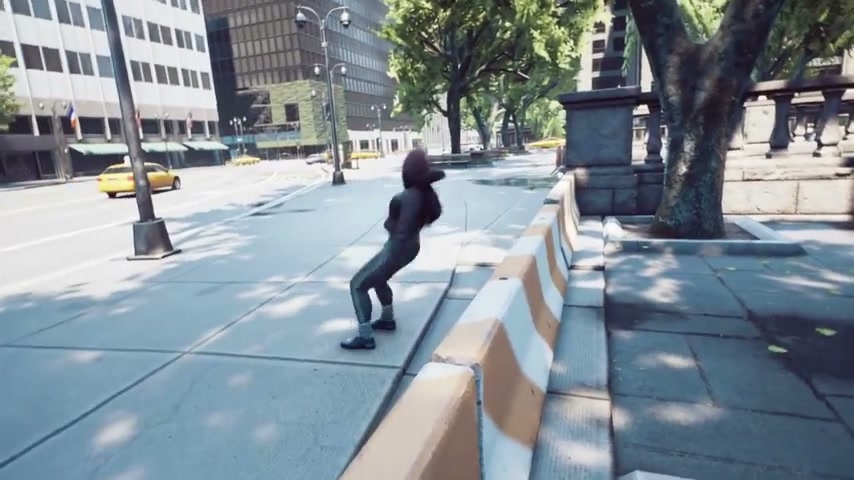}}\\[2pt]
\bfseries Ref.~guide&\raisebox{-.5\height}{\includegraphics[width=.167\linewidth]{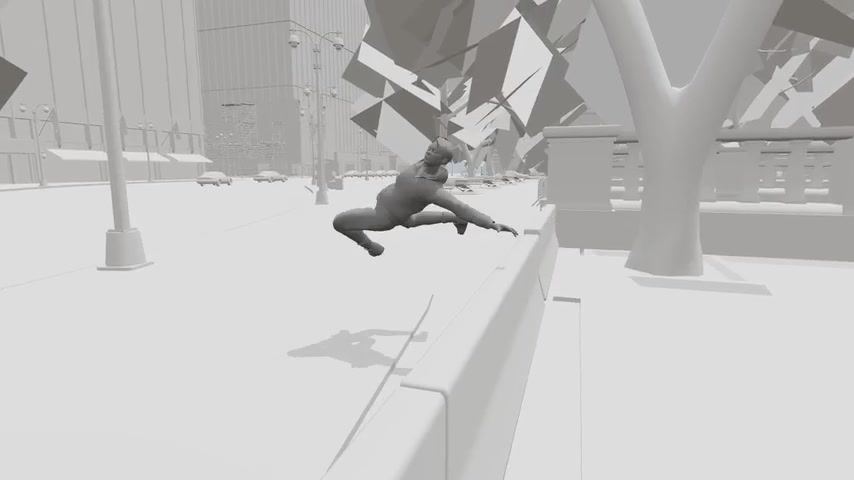}}&\raisebox{-.5\height}{\includegraphics[width=.167\linewidth]{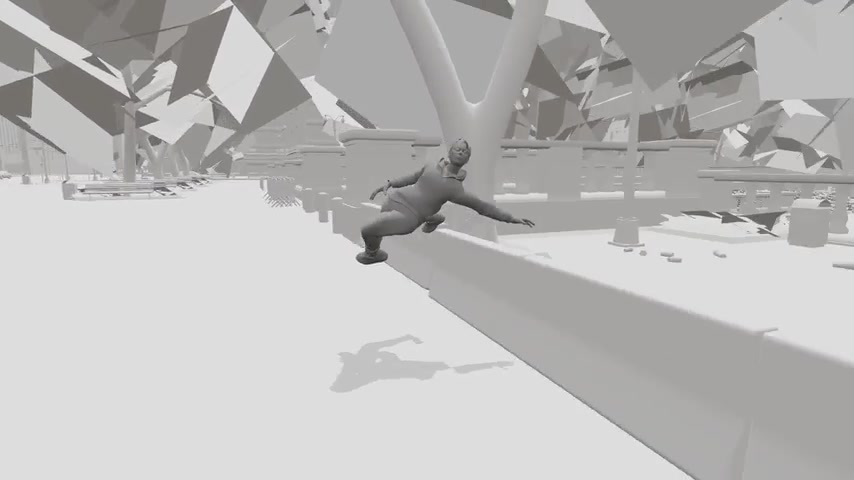}}&\raisebox{-.5\height}{\includegraphics[width=.167\linewidth]{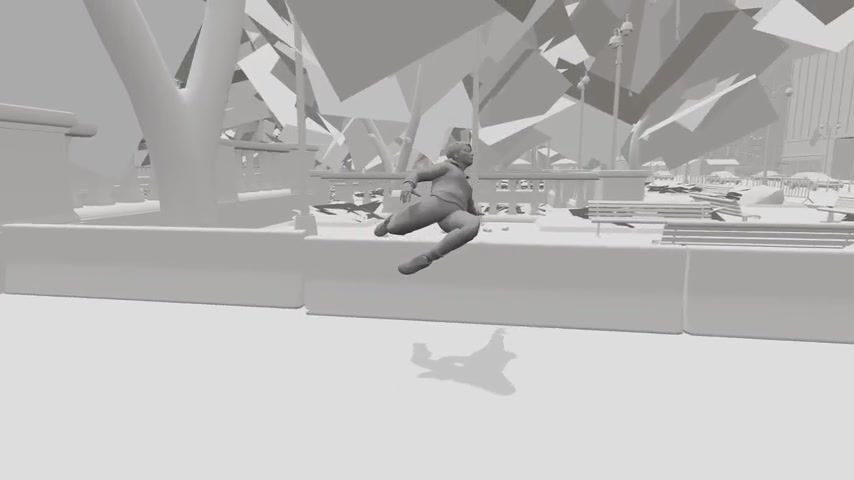}}&\raisebox{-.5\height}{\includegraphics[width=.167\linewidth]{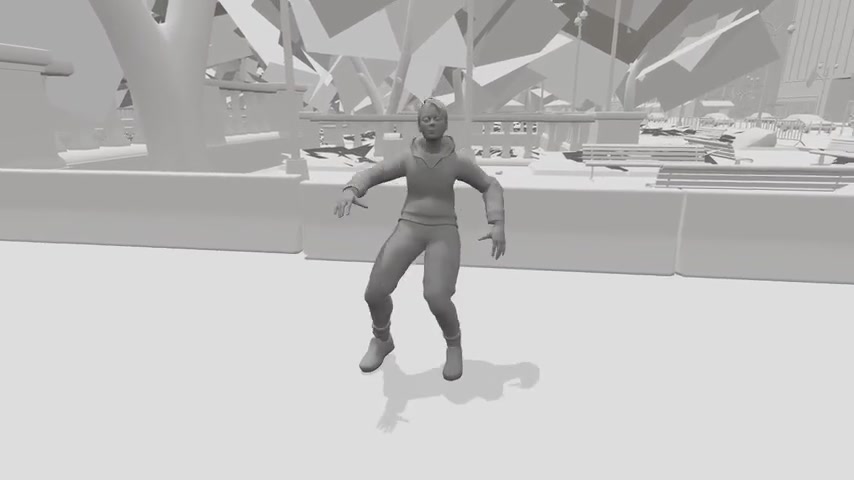}}&\raisebox{-.5\height}{\includegraphics[width=.167\linewidth]{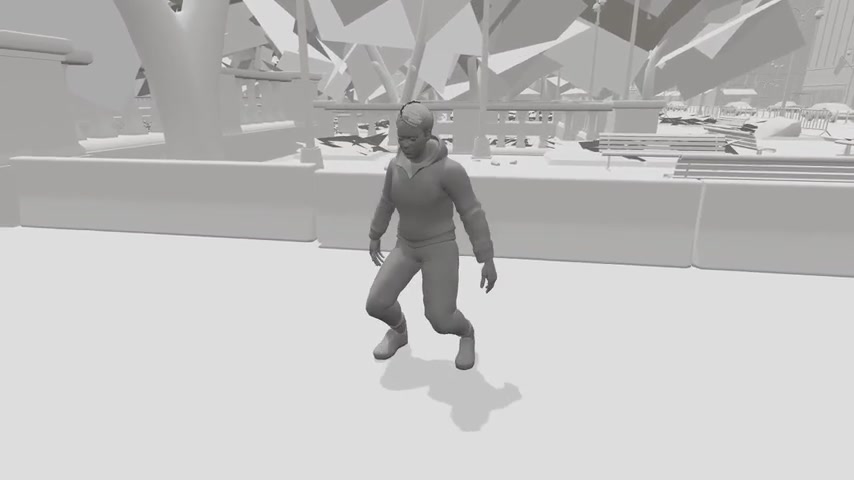}}\\[2pt]
\bfseries Guided&\raisebox{-.5\height}{\includegraphics[width=.167\linewidth]{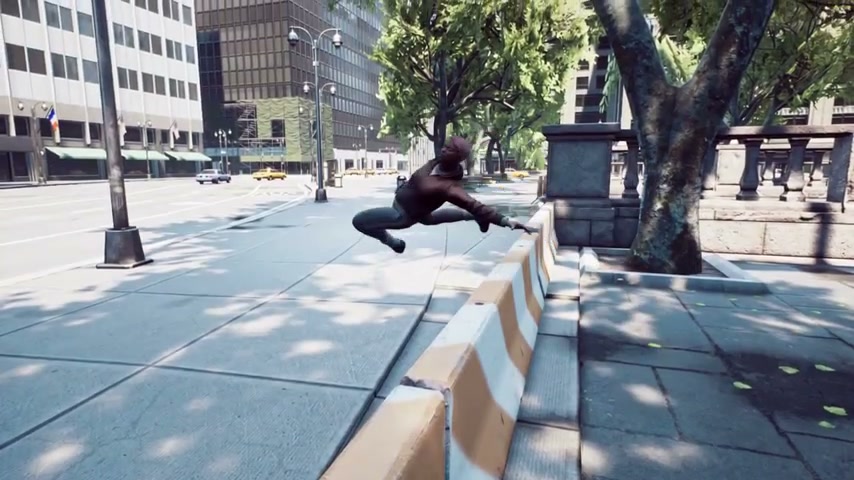}}&\raisebox{-.5\height}{\includegraphics[width=.167\linewidth]{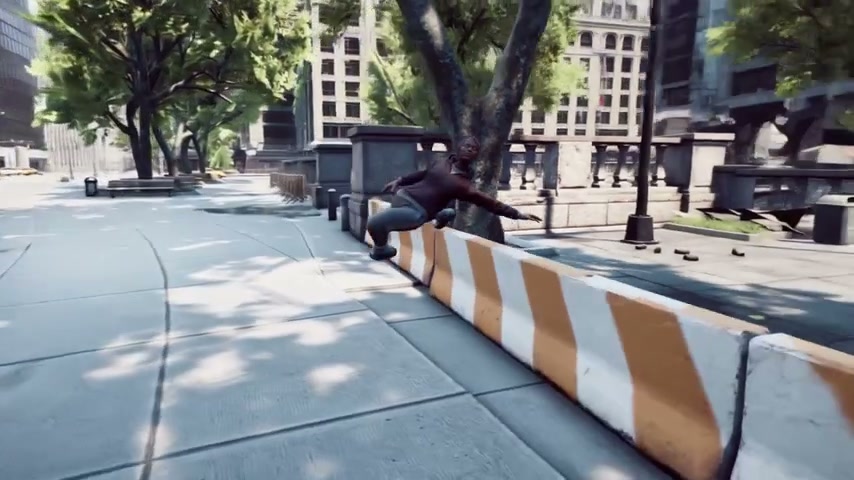}}&\raisebox{-.5\height}{\includegraphics[width=.167\linewidth]{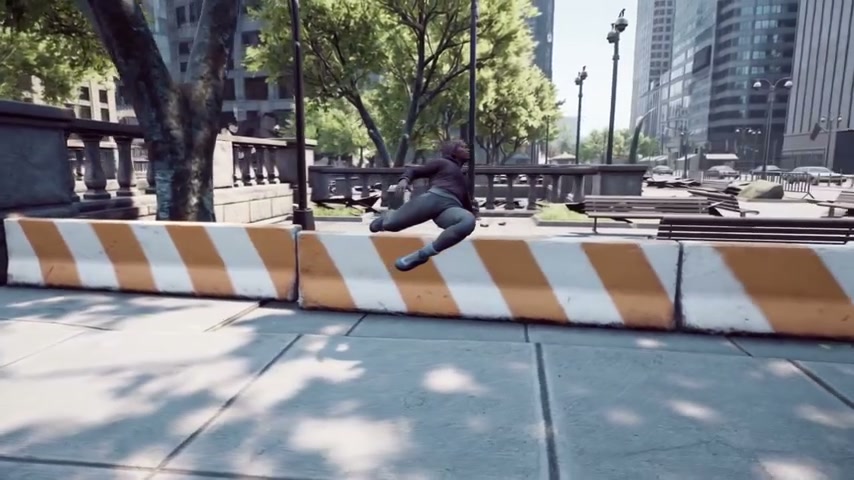}}&\raisebox{-.5\height}{\includegraphics[width=.167\linewidth]{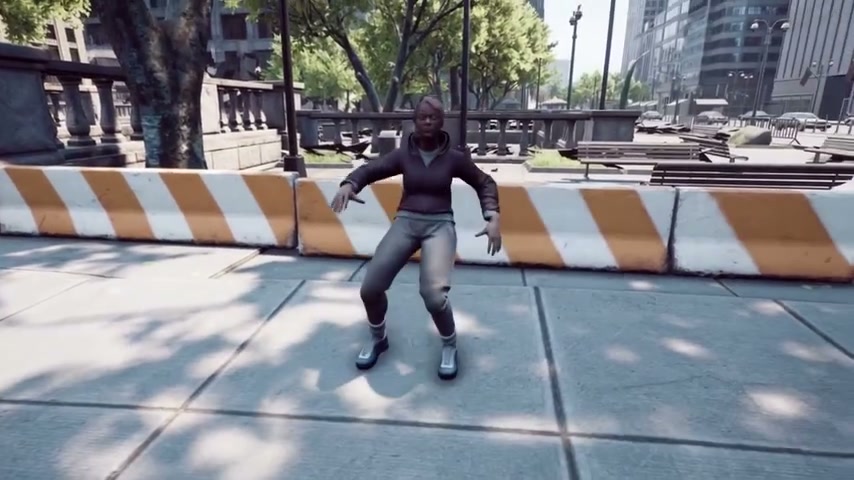}}&\raisebox{-.5\height}{\includegraphics[width=.167\linewidth]{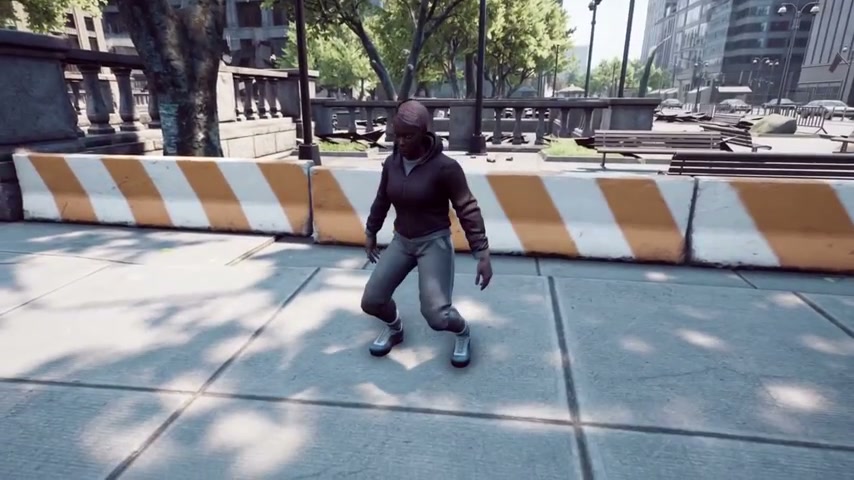}}
\end{tabular}
\endgroup
\caption{\textbf{Holding a pose as the camera moves.} With only the request and opening image (Direct), Kling~v4 misses the midair hold. Given an animation from our reference program (Ref.~guide), the same generator preserves the hold (Guided). The order in which the athlete's feet touch down remains unclear in the generated video.}
\label{fig:vault}
\end{figure}

In \cref{fig:vault}, an athlete must hold a pose in midair for three seconds as the camera circles, then land left foot first. Given only the request and opening image, all six generators tested miss the hold. With a reference animation, five capture it (\cref{sec:fixed-guide}). The animation, however, already coordinates the hold with the camera movement. \emph{How much of this benefit remains when a coding agent must plan the shot?}

We compare direct generation with the full code-to-video pipeline for each generator. Deciding what to improve requires a closer look at individual actions. Suppose an agent-guided video leaves the landing order unclear. The agent may have reversed the order in the program, the camera angle may have made two successive contacts look simultaneous, or the generator may have lost a distinction visible in the guide.

Recent benchmarks examine scene properties in rendered previews~\citep{chen2026vibeprevisbench}, compare videos with timestamped engine events~\citep{huang2026prowbench}, and study how generators use visual guides~\citep{tang2026proxygenbench}. Concurrent work evaluates both agent-built previews and the videos they guide~\citep{jiang2026previsworld}. Comparing a guide with the final video can reveal when synthesis loses a visible cue. If the order of contact is unclear in the guide itself, however, assessing the agent's plan requires evidence from the running program.

We introduce \textbf{\bench{}} to evaluate the complete code-to-video pipeline (\cref{fig:concept}). A reference recording illustrates the action or viewpoint in each scene. For each request, an editable reference program supplies a common plan for comparing generators. Replacing it with an agent's program lets us evaluate the full system on the same shot. We can also edit a single event in the reference program to test its influence on synthesis while keeping the request and camera path fixed.

Across six task families, our 284 rubric items cover framing, camera motion, and the timing and order of interactions. We define each event by its participants, observation window, and tolerances. We measure contacts, motion, and spatial relations by replaying the submitted program, then check what the camera shows at sampled times. We assess the final video against the request for \emph{task satisfaction} and against the supplied guide for \emph{fidelity}.

\Needspace{7\baselineskip}
We evaluate 12 coding agent configurations and ten video generators. Each of the six generators that support direct generation achieves higher mean task scores with untextured agent-built guides in every task family. Averaged across these generators, the agent-guided pipeline recovers about two thirds of the gain over Direct achieved with reference guides. This holds for both mean task score and the share of videos confirmed to satisfy every primary event (\cref{sec:guidance-gains}).

Even within a shot, the benefit of guidance varies by action. In a separate experiment on the vault, we restore scene motion while keeping the camera path fixed. Both generators tested recover the midair hold, yet both still fail the landing check (\cref{sec:guide-properties}). Across tasks with untextured reference guides, all ten generators score higher on content fidelity than on temporal fidelity (\cref{tab:author}).

Program replay reveals differences that the camera can obscure. For each of twelve requirements, it distinguishes a passing program from a failing one even though both renderings are inconclusive (\cref{sec:construction}). When a guide contains a visible mistake, the generator often reproduces it. Across ten single-event edits, we detect the targeted violation in 31 of 40 videos generated from edited guides and in none of the 40 controls (\cref{sec:interventions}).

\subsection*{Contributions}
\begin{enumerate}[leftmargin=1.55em,itemsep=4pt,parsep=0pt,topsep=3pt]
\item We present \textbf{\bench{}}, a benchmark for the full code-to-video pipeline. By pairing reference recordings with editable scene programs, we evaluate scene construction, synthesis under a common plan, and end-to-end generation on the same requests.
\item We develop an \textbf{event-level evaluation protocol} that traces requested actions through program execution, rendering, and video synthesis. We use program replay to distinguish execution errors from limited visibility and single-event edits to reveal when guide fidelity conflicts with task satisfaction.
\item We quantify \textbf{end-to-end gains} over direct generation across task families. In a controlled comparison with two generators, restoring scene dynamics along a fixed camera path improves primary-event scores for both.
\end{enumerate}

Code and data are released for evaluation and further research.
\section{Related Work}
\label{sec:related}

\paragraph{Programmable control of video.}
Camera paths and object trajectories specify motion directly~\citep{he2024cameractrl,wang2024motionctrl,liao2025motionagent}. Scene programs can express interactions in world coordinates and render them from different viewpoints~\citep{hu2024scenecraft,chen2026cwm,huang2026pwm}. This separation lets us vary what happens in a scene while keeping the camera path fixed.

\paragraph{Video generation benchmarks.}
Video benchmarks assess visual quality, prompt adherence, motion, and physical plausibility~\citep{liu2023fetv,huang2024vbench,sun2025t2vcompbench,zheng2025vbench2}. Tests of camera control and continuity through occlusion examine how states evolve over time~\citep{duan2025worldscore,ma2026stevo,lu2026wrbench}. TOMATO finds that models can recognize events in individual frames yet misinterpret the sequence~\citep{shangguan2025tomato}.

\paragraph{Evaluation across stages.}
VibePrevisBench checks scene properties in Blender and their visibility in rendered previews~\citep{chen2026vibeprevisbench}. PROWBench uses timestamped engine events as references for video evaluation~\citep{huang2026prowbench}. ProxyGenBench studies how generators preserve the structure of a visual guide and fill in missing detail~\citep{tang2026proxygenbench}. PrevisWorld varies the level of detail in agent-built 3D previews and evaluates preview construction, fidelity to the preview, and fulfillment of the original request~\citep{jiang2026previsworld}.

In \bench{} (\cref{tab:positioning}), the program serves two purposes. Replaying a submitted program gives us a record of contacts and motion in scene coordinates, even when the camera obscures them. Editing a reference program lets us change one event while preserving the camera path, then test whether the change carries over to the video.

\begin{table*}[!htbp]
\centering
\caption{\textbf{Evaluation across the code-to-video pipeline.} \bench{} tracks the same event through execution, rendering, and synthesis. Paired edits test whether a change to that event in the guide carries over to the video.}
\label{tab:positioning}
\footnotesize
\setlength{\tabcolsep}{2.3pt}
\renewcommand{\arraystretch}{1.23}
\newcommand{\cwstudy}[2]{\defcitealias{#1}{#2}\citetalias{#1}}
\begin{tabular*}{\linewidth}{@{\extracolsep{\fill}\hspace{4pt}}l*{10}{c}@{\hspace{4pt}}}
\toprule
& \multicolumn{3}{c}{Scene construction} & \multicolumn{3}{c}{Generated video} & \multicolumn{4}{c}{Pipeline comparisons}\\
\cmidrule(lr){2-4}\cmidrule(lr){5-7}\cmidrule(l){8-11}
Study & Build & State & Guide & Task & Fidelity & \shortstack{Action vs.\\outcome} & \shortstack{Guide\\source} & \shortstack{Cross-stage\\link} & \shortstack{Direct\\baseline} & \shortstack{Event\\edit}\\
\midrule
\cwstudy{zheng2025vbench2}{VBench-2.0} & --- & --- & --- & \cmark & --- & \xmark & --- & --- & --- & --- \\
\cwstudy{lu2026wrbench}{WRBench} & --- & --- & --- & \cmark & \cmark & \cmark & --- & --- & --- & --- \\
\midrule
\cwstudy{hu2024scenecraft}{SceneCraft} & \cmark & \cmark & \cmark & \pmark & \xmark & \xmark & Two builders & Shared scene & \cmark & \xmark \\
\cwstudy{chen2026cwm}{CWM} & \emph{q} & \xmark & \xmark & \xmark & \emph{q} & \xmark & Agent & Same shot (\emph{q}) & \xmark & \xmark \\
\midrule
\cwstudy{huang2026prowbench}{PROWBench} & --- & --- & \pmark & \cmark & \cmark & \pmark & Engine & Log $\to$ video & \xmark & \xmark \\
\cwstudy{tang2026proxygenbench}{ProxyGenBench} & --- & --- & \pmark & \pmark & \cmark & \pmark & Mixed & Proxy cue $\to$ video & \cmark & \pmark \\
\cwstudy{chen2026vibeprevisbench}{VibePrevisBench} & \cmark & \cmark & \cmark & \xmark & \emph{q} & \xmark & Agents (\emph{q}) & State $\to$ guide & \xmark & \xmark \\
\cwstudy{jiang2026previsworld}{PrevisWorld} & \cmark & \xmark & \cmark & \cmark & \cmark & \pmark & Agents & Guide $\to$ video & \cmark & \xmark \\
\midrule
\rowcolor{papercolor}[4pt][4pt]
\textbf{\bench{}} & \cmark & \cmark & \cmark & \cmark & \cmark & \cmark & \textbf{Ref. + agents} & \textbf{State $\to$ guide $\to$ video} & \cmark & \cmark \\
\bottomrule
\end{tabular*}
\par\smallskip
\parbox{\linewidth}{\raggedright
\cmark{} explicit test\quad \pmark{} partial or pooled test\quad \emph{q} qualitative evidence\quad \xmark{} no test reported\quad --- not applicable\par
Build scores scene construction. State checks properties inside the submitted scene. Guide checks its rendering. Task measures adherence to the request and Fidelity to the supplied control. Action vs.\ outcome scores actions and end states separately. Ref.\ denotes an executable reference program. Direct baselines omit scene guides and explicit trajectories. Event edit varies one event in the guide with the request fixed (\pmark{} for a timing test that leaves the edited input unspecified).}
\end{table*}
\Needspace{9\baselineskip}
\section{The \bench{} Task Suite}
\label{sec:protocol}
\begin{figure}[!htbp]
\centering
\includegraphics[width=\linewidth]{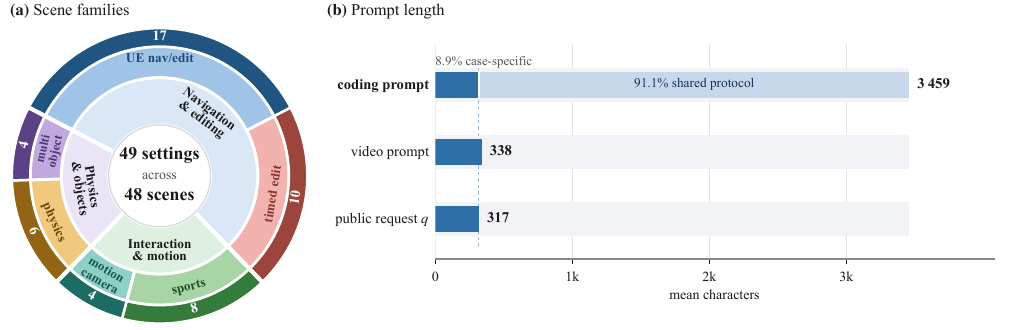}
\caption{\textbf{Scene families and prompt lengths across the 49 settings.}
\textbf{(a)} The outer ring counts settings by family. The inner ring groups related families. UE denotes Unreal Engine. \Cref{tab:inventory} reports the scoring units.
\textbf{(b)} Bars show mean prompt length in characters. The dashed line marks the public request. Shared instructions account for 91.1\% of the coding prompt.}
\label{fig:families}
\end{figure}
\subsection{Task design}
The 49 settings in \bench{} span 48 scenes and six task families (\cref{fig:families,tab:families}). Each setting pairs a scene with a request for a continuous shot of 5--15\,s. Two access-control requests require opposite responses to authorized and unauthorized cards in the same office corridor, isolating the role of the requested condition.

\begin{table}[!htbp]
\cwtable
\caption{\textbf{Task coverage by family.} Build and Task count checks for scene construction and video generation, respectively.}
\label{tab:families}
\setlength{\tabcolsep}{1.7pt}
\begin{tabular*}{\linewidth}{@{\extracolsep{\fill}}lrrrr@{}}
\toprule
& \multicolumn{3}{c}{Totals} & \multicolumn{1}{c}{Mean}\\
\cmidrule(lr){2-4}\cmidrule(l){5-5}
Family & Settings & Build & Task & Duration (s)\\
\midrule
UE navigation and editing & 17 & 77 & 92 & 11.0 \\
Timed local edits & 10 & 55 & 59 & 9.4 \\
Sports interactions & 8 & 41 & 54 & 7.0 \\
Motion and camera & 4 & 23 & 23 & 9.3 \\
Physics and support & 6 & 27 & 32 & 7.7 \\
Multi-object state & 4 & 16 & 23 & 9.1 \\
\midrule Overall & 49 & 239 & 283 & 9.3 \\
\bottomrule
\end{tabular*}
\end{table}

We selected scenes with observable targets (\cref{app:inventory}). The sprint task illustrates why temporal evidence matters. Two runners must exchange second place twice while the leader stays ahead, leaving the final ranking unchanged.

\subsection{Defining observable events}
\begin{figure*}[t]
\centering
\includegraphics[width=.93\textwidth]{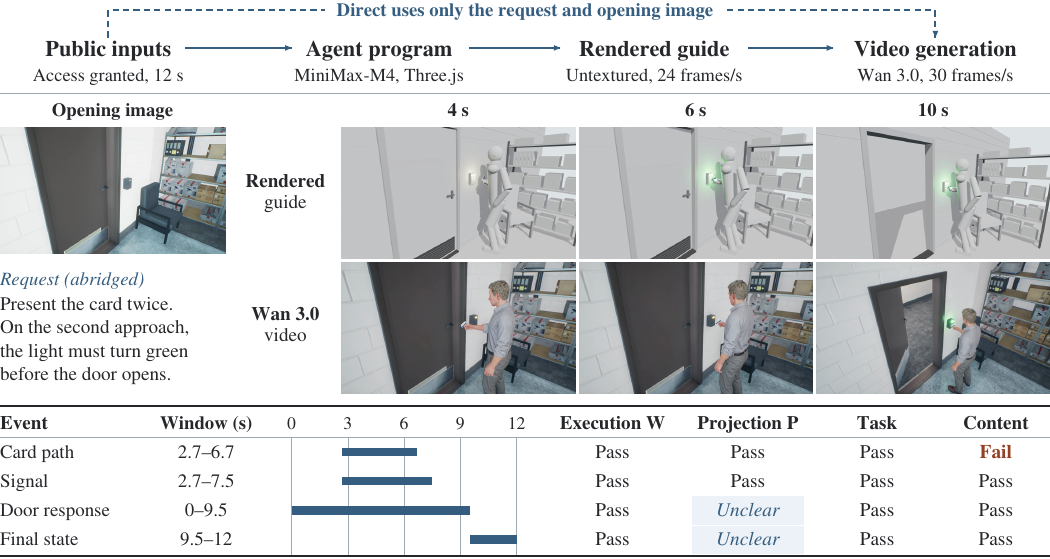}
\caption{\textbf{Event-level evaluation of an access request.} The dashed path denotes Direct generation. The card trajectory satisfies execution, projection, and video Task criteria but differs from the guide supplied to Wan. At 6\,s the signal is green only in the guide. The four displayed events illustrate how content and timing can diverge. With the opening and camera path included, $W=100$ (6/6), $P\approx83.33$ (5/6 from four passes and two unresolved), and Task $\approx81.82$ (4.5/5.5, with a failed camera path and half weight for the opening).}
\label{fig:design}
\end{figure*}

Each event specifies the entities involved, an observation window, and acceptable variation. In the access-control task, the approach angle may vary, but the door may open only after the green signal. Separate checks for the card trajectory, signal, door response, and final state detect premature opening even when the final state is correct (\cref{fig:design,tab:card}).

\paragraph{Reference recordings and executable scenes.}
A recording illustrates each scene. For each request, we build an executable reference program and render it with and without textures. We can then change a single event while preserving the camera path and the request.

\paragraph{Observable evidence.}
Changing the color of different chairs produces identical 288-frame untextured guides (\cref{fig:chair-control}). The color check is inapplicable to these guides. Occlusion can leave an applicable check unresolved.

The cross-stage analysis covers 138 primary events beyond the opening frame in 36 settings. Of these, 132 use the same observation window for video Task and guide content (\cref{tab:inventory}).

\subsection{Public inputs and evaluation tracks}
All three tracks share a natural language request and an opening image (\cref{fig:design}).

\paragraph{Scene construction.}
The coding agent receives implementation instructions for a Three.js scene with a seekable clock, registered entities, and a queryable camera. Future frames, reference code, private checks, and other submissions are withheld. Independent replay of each program produces \emph{untextured} guides rendered with neutral materials and \emph{textured} guides.

\paragraph{Video generation with a fixed guide.}
The fixed-guide track holds the underlying scene and camera plan constant across generators using an author-built reference program. Each generator receives the plan through its native interface (\cref{tab:interfaces,tab:shared-guides}).

\paragraph{End-to-end generation.}
For the same request and opening image, we compare two pipelines. \emph{Direct} generates a video without a scene guide. In the \emph{agent-guided} pipeline, a coding agent writes a scene program and the video generator uses its rendering to guide synthesis (\cref{app:inputs}).
\section{Evaluation Protocol}
\label{sec:measurement}
\subsection{Measures and evidence}
Execution checks whether the requested action occurs. Projection checks what the camera shows at sampled times. We assess the finished video against the request for task satisfaction and against the supplied guide for fidelity.

\paragraph{Execution and projection.}
We replay each submitted program and read object and camera transforms over time. The execution score $W$ tests states, geometric relations, and motion. For fast contacts, we sample between video frames when replay reproduces the archived trajectory (\cref{app:construction}). The projection score $P$ (also $P_{\rm task}$) uses sampling rules specific to each criterion. An object may be visible in most sampled frames yet hidden as it crosses a boundary (\cref{sec:construction}).

\paragraph{Task success.}
For the six generators that support Direct, GPT-6.2 Astra evaluates each video against the full rubric using the request, opening image, and 48 evenly spaced, timestamped frames within the requested duration. The guide, program, and condition labels are withheld. Targeted event assessments use denser temporal sampling to identify specific violations (\cref{sec:conflict}). \Cref{sec:human} compares human and automated judgments of event violations and gains over Direct.

\paragraph{Fidelity to the supplied guide.}
Content fidelity tests whether the video preserves the relevant objects or relations and their order or direction. Temporal fidelity allows a $1/12$\,s offset between independently located transitions. We score all transitions located in the guide and separately report synchronization for those located in both streams (\cref{app:fidelity}).

In \cref{fig:design}, the signal precedes door opening in both streams. It appears at 5.71\,s in the guide and 6.47\,s in the video. This 0.76\,s delay and the other four offsets all exceed the timing tolerance.

\paragraph{Aggregation.}
For $W$, $P$ and Task, let $I_s$ contain the applicable checks for setting $s$. A pass earns $v_i=100$, a failure 0 and an unresolved observation 50. We compute
\[
  S_s=\frac{\sum_{i\in I_s}w_i v_i}{\sum_{i\in I_s}w_i}.
\]
Each applicable check has unit weight except the opening in video Task ($1/2$). \Cref{tab:coding-extended} reports the resolved share of applicable weight and score bounds that assign unresolved checks zero or full credit. Confirmed pass rates retain them in the denominator.

\paragraph{All-event pass rate.}
This exploratory measure requires every non-opening primary event to pass (two to six per setting across 36 settings). A single confirmed failure suffices for failure. A setting with incomplete evidence and no confirmed failure remains unresolved (\cref{app:completion}).

\paragraph{Overall scores.}
Task is the primary end-to-end measure. The Overall columns in \cref{tab:coding-current,tab:author} summarize scene construction and video generation, respectively.
\[
\begin{aligned}
\mathrm{Overall}_{\rm scene} &= C = 0.50\,W + 0.30\,P_{\rm task} + 0.20\,P_{\rm look},\\
\mathrm{Overall}_{\rm video} &= 0.70\,\mathrm{Task} + 0.20\,F + 0.10\,Q.
\end{aligned}
\]
Guide appearance $P_{\rm look}$ averages opening match, detail, and appeal after mapping each 1--10 rating $x$ to $100(x-1)/9$. The video score uses fixed untextured reference guides. $F$ averages pooled content and timing scores. $Q$ combines six visual measurements per video with equal weight across settings (\cref{app:fidelity,app:visual-quality}).

\subsection{Systems and comparison sets}
\begin{table}[t]
\cwtable
\caption{\textbf{Evaluation cohorts.} The first two rows count programs. The remaining rows count distinct videos. Identical renderings account for four reused videos in the agent-guided comparison and twelve in the crossed design (\cref{app:cross}). Reference guides are untextured.}
\label{tab:design}
\setlength{\tabcolsep}{2pt}
\begin{tabular*}{\linewidth}{@{\extracolsep{\fill}}llr@{}}
\toprule
Comparison & Design & Count\\
\midrule
Construction & $12$ configurations $\times$ 49 &588\\
End-to-end & 9 agents, paired outputs &421\\
\midrule
Direct & $49\times6$ generators &294\\
Agent guides & $421\times2\times6$ &5,048\\
Reference guides & $49\times10$ generators &490\\
Crossed design & $39\times9\times2\times10$ &7,008\\
\bottomrule
\end{tabular*}
\end{table}

We evaluate 12 coding configurations on 49 settings. For nine agents, we trace videos from both guide renderings to the 421 programs used for synthesis (\cref{tab:design}). Of these, 373 match the construction runs and 48 come from an earlier GPT-6.2 Sol batch.

Six generators support Direct. Our primary comparison covers Kling~v4, Seedance~2.5, Wan~3.0, and MiniMax~H3. The extended comparison adds LynnReal-Omni and Cosmos~3 Super.

All ten generators accept visual guides. Each receives an untextured reference guide for each of the 49 settings. On 39 matched scenes, we also test all ten with both renderings from each of the nine agents (\cref{tab:interfaces}).

\begin{table*}[!t]
\centering
\caption{\textbf{Scene construction by coding agent.} The overall score $C$ combines execution (50\%), projection (30\%), and mean guide appearance (20\%). Bold and underline mark the two highest distinct scores per metric.}
\label{tab:coding-current}
\small
\setlength{\tabcolsep}{3pt}\renewcommand{\arraystretch}{1.07}
\begin{tabular*}{\linewidth}{@{\extracolsep{\fill}}l*{7}{r}@{}}
\toprule
& \multicolumn{2}{c}{Program checks} & \multicolumn{4}{c}{Guide appearance $P_{\rm look}$} & \\
\cmidrule(lr){2-3}\cmidrule(lr){4-7}
Coding agent & Execution $W$ & Projection $P_{\rm task}$ & Match & Detail & Appeal & Mean & \textbf{Overall}\\
\midrule
\makebox[1.4em][c]{\raisebox{-0.22em}{\includegraphics[height=1.15em]{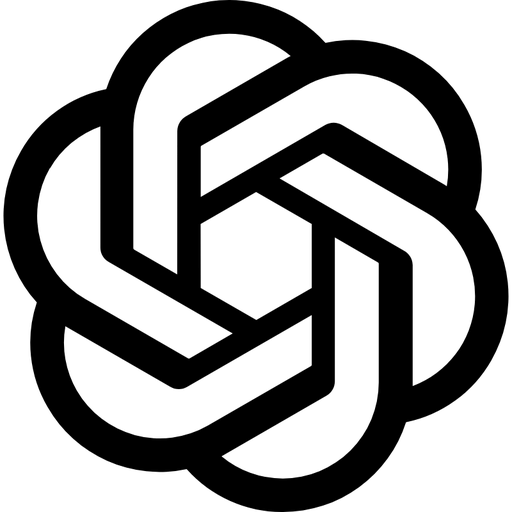}}}\hspace{.36em}GPT-6.3 Astra & \textbf{95.48} & \textbf{91.32} & \textbf{57.82} & \textbf{54.42} & 41.27 & \underline{51.17} & \textbf{85.37} \\
\makebox[1.4em][c]{\raisebox{-0.22em}{\includegraphics[height=1.15em]{cw035-gpt.png}}}\hspace{.36em}GPT-6.2 Astra & \underline{95.43} & \underline{90.59} & \underline{55.78} & 50.34 & 38.10 & 48.07 & \underline{84.51} \\
\makebox[1.4em][c]{\raisebox{-0.22em}{\includegraphics[height=1.15em]{cw035-gpt.png}}}\hspace{.36em}GPT-6.2 Sol & 90.88 & 88.33 & 55.56 & 51.47 & 39.46 & 48.83 & 81.70 \\
\makebox[1.4em][c]{\raisebox{-0.22em}{\includegraphics[height=1.15em]{cw035-gpt.png}}}\hspace{.36em}GPT-6.1 Sol & 90.03 & 85.08 & 53.51 & 48.30 & 41.27 & 47.69 & 80.08 \\
\makebox[1.4em][c]{\raisebox{-0.22em}{\includegraphics[height=1.15em]{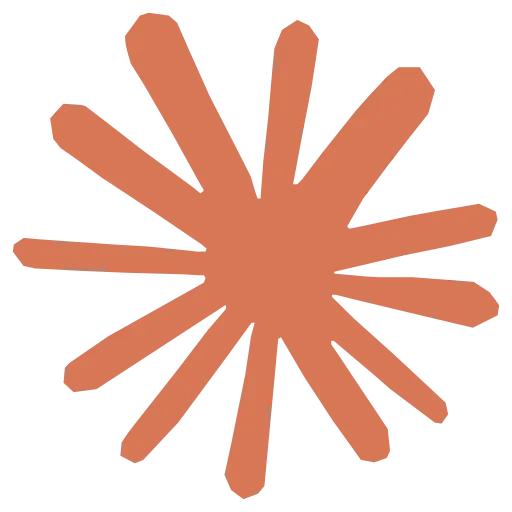}}}\hspace{.36em}Opus 5.5 & 88.15 & 85.31 & 54.20 & 46.49 & \underline{44.22} & 48.30 & 79.33 \\
\makebox[1.4em][c]{\raisebox{-0.22em}{\includegraphics[height=1.15em]{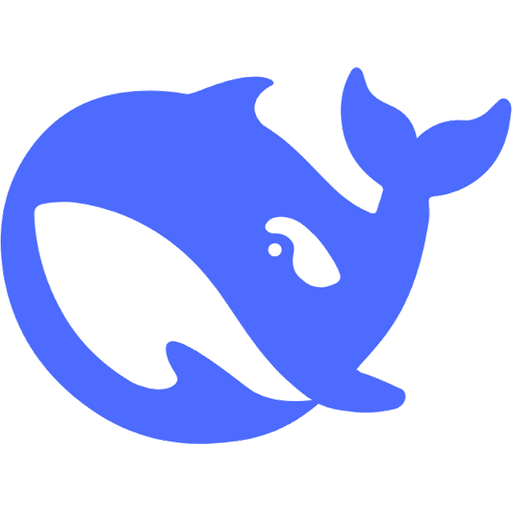}}}\hspace{.36em}DeepSeek 1214 & 85.95 & 83.14 & 55.33 & \underline{53.74} & \textbf{44.67} & \textbf{51.25} & 78.17 \\
\makebox[1.4em][c]{\raisebox{-0.22em}{\includegraphics[height=1.15em]{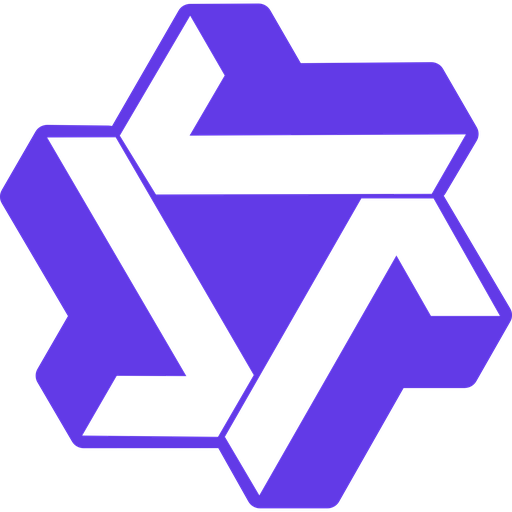}}}\hspace{.36em}Qwen4-Max & 82.45 & 78.65 & 49.43 & 40.14 & 42.18 & 43.92 & 73.60 \\
\makebox[1.4em][c]{\raisebox{-0.22em}{\includegraphics[height=1.15em]{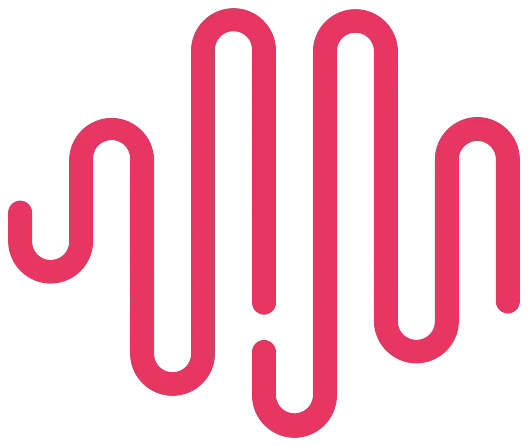}}}\hspace{.36em}MiniMax-M4 & 81.58 & 79.31 & 48.30 & 40.59 & 43.08 & 43.99 & 73.38 \\
\makebox[1.4em][c]{\raisebox{-0.22em}{\includegraphics[height=1.15em]{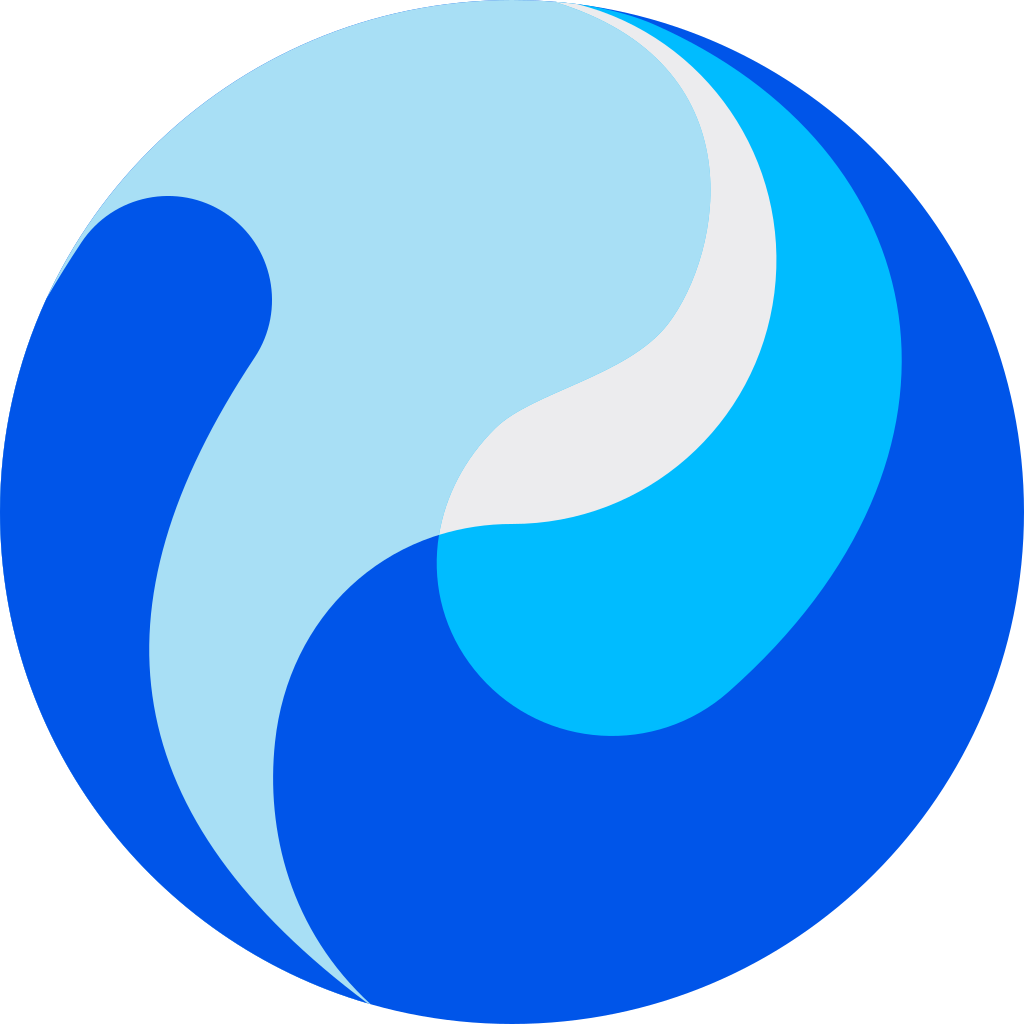}}}\hspace{.36em}HY4 & 80.43 & 77.91 & 51.70 & 43.08 & 42.86 & 45.88 & 72.76 \\
\makebox[1.4em][c]{\raisebox{-0.22em}{\includegraphics[height=1.15em]{cw033-deepseek.png}}}\hspace{.36em}DeepSeek 1017 & 72.86 & 71.33 & 46.94 & 39.91 & 39.46 & 42.10 & 66.25 \\
\makebox[1.4em][c]{\raisebox{-0.22em}{\includegraphics[height=1.15em]{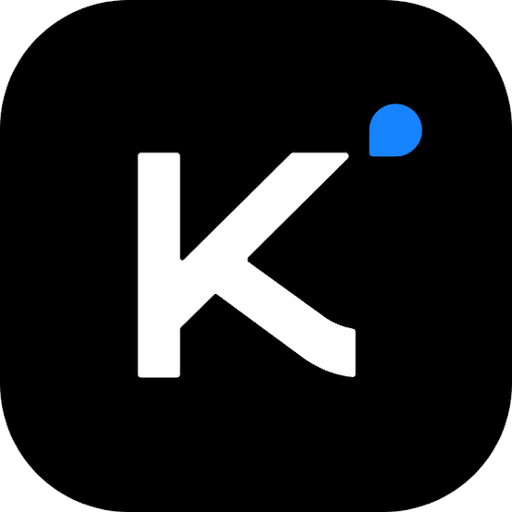}}}\hspace{.36em}Kimi K3.1 Pro & 70.75 & 67.35 & 47.62 & 44.22 & 41.50 & 44.44 & 64.47 \\
\makebox[1.4em][c]{\raisebox{-0.22em}{\includegraphics[height=1.15em]{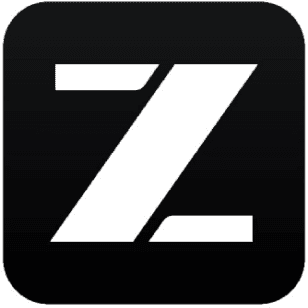}}}\hspace{.36em}GLM-5.4 & 70.38 & 68.13 & 32.43 & 29.71 & 34.69 & 32.28 & 62.08 \\
\bottomrule
\end{tabular*}
\end{table*}
\begin{figure*}[!t]
\centering
\includegraphics[width=\textwidth]{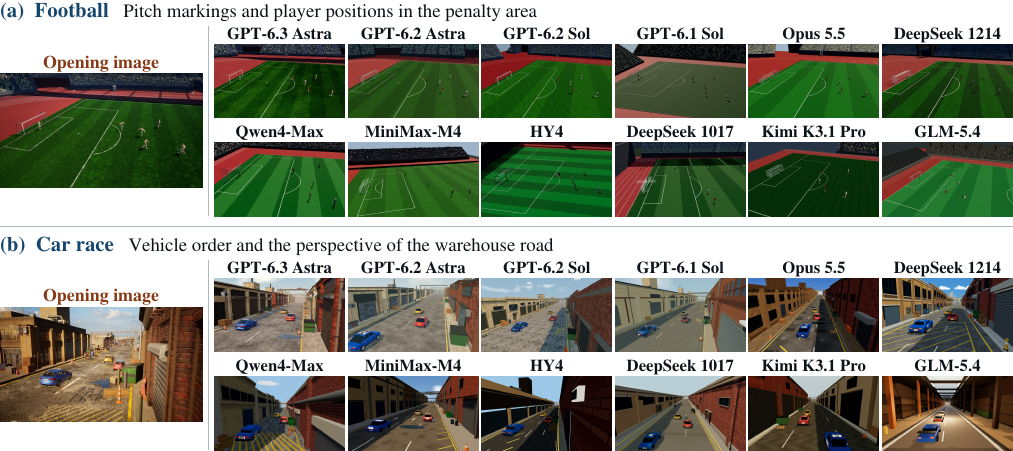}
\caption{\textbf{Scene construction across all 12 coding agents.} Each panel pairs the supplied opening image with the first textured frame rendered from each program. Agents appear in the order of \cref{tab:coding-current}, read from left to right across the two rows.}
\label{fig:agent-scenes}
\end{figure*}
\Needspace{10\baselineskip}
\subsection{Paired comparisons and uncertainty}
For each generator and rendering, we average Task over available programs within each setting and subtract that setting's Direct score. We weight the 49 settings equally, regardless of program count. For untextured guides, we report mean gains for the four primary generators and for all six that support Direct. Analyses of guide properties and error propagation are exploratory.

Unless otherwise stated, pointwise 95\% intervals use 10,000 paired bootstrap resamples of whole scenes \mbox{\citep{efron1979bootstrap}}, keeping both access requests and all uses of shared videos together. These intervals quantify variation across scenes conditional on the observed programs, videos, and judgments.
\section{Benchmark Results}
\label{sec:gains}
\subsection{How well do coding agents construct scenes?}
\label{sec:construction}
\begin{figure*}[!t]
\centering
\includegraphics[width=\textwidth]{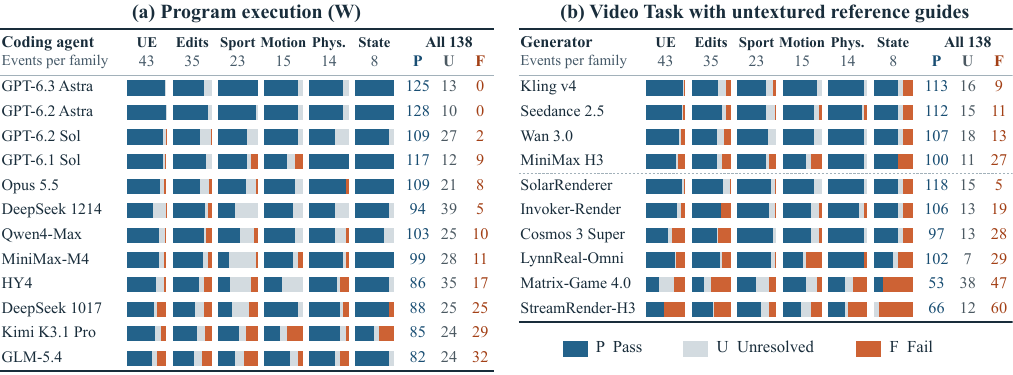}
\caption{\textbf{Event outcomes by task family.} The panels measure family-level difficulty under two distinct input conditions. The left shows execution of agent-generated programs and the right shows videos from common reference programs. Each of the 138 primary events across 36 settings has equal weight. Cross-stage transfer is measured on matched inputs in \cref{sec:conflict}.}
\label{fig:profiles}
\end{figure*}

The construction study covers 432 programs across the 36 settings with non-opening primary events. Of these, \textbf{211 (48.8\%) satisfy every event}. At least one event fails in 104 programs (24.1\%), while 117 have unresolved events without a confirmed failure (\cref{tab:completion-models,fig:profiles}). Performance varies even for the same requirement. On 69 of 138 events, some programs pass and others fail (\cref{tab:event-spread}).

\begin{table*}[!t]
\centering
\caption{\textbf{Video generation across input conditions.} Task covers Direct and two renderings of the same reference program. Fidelity, visual quality, and Overall use the untextured reference guide. Rows are ordered by untextured Task within commercial and academic groups. Bold and underline mark the two highest distinct scores across groups.}
\label{tab:author}
\cwtable
\begin{tabular*}{\linewidth}{@{\extracolsep{\fill}}l*{10}{r}@{}}
\toprule
& \multicolumn{4}{c}{\textbf{Task by input}}
& \multicolumn{3}{c}{\textbf{Guide fidelity}}
& \multicolumn{1}{c}{\textbf{Quality}}
& \multicolumn{2}{c}{\textbf{Summary}}\\
\cmidrule(lr){2-5}\cmidrule(lr){6-8}\cmidrule(lr){9-9}\cmidrule(l){10-11}
Generator & Direct & Textured & \textbf{Untextured} & 95\% CI & Content & Timing & $F$ & $Q$ & \textbf{Overall} & 95\% CI \\
\midrule
Kling v4 & 51.0 & \underline{92.1} & \underline{91.27} & $[87.4,94.8]$ & \underline{94.1} & \textbf{77.6} & \underline{85.82} & 71.73 & \underline{88.23} & $[85.0,91.1]$ \\
Seedance 2.5 & \underline{51.1} & 87.8 & 90.01 & $[85.6,94.0]$ & 93.4 & 72.4 & 82.94 & 68.24 & 86.42 & $[83.1,89.5]$ \\
Wan 3.0 & \textbf{55.0} & 88.5 & 88.60 & $[84.7,92.2]$ & 90.2 & 70.5 & 80.33 & 71.97 & 85.28 & $[82.0,88.3]$ \\
MiniMax H3 & 47.5 & 77.1 & 74.86 & $[68.4,81.2]$ & 78.8 & 25.0 & 51.89 & 70.79 & 69.86 & $[64.5,75.1]$ \\
\cwgroupdivider
SolarRenderer & N/A & \textbf{92.6} & \textbf{92.25} & $[89.0,95.2]$ & \textbf{96.7} & \textbf{77.6} & \textbf{87.15} & \underline{71.98} & \textbf{89.20} & $[86.5,91.7]$ \\
Invoker-Render & N/A & 86.6 & 82.29 & $[76.9,87.3]$ & 89.8 & 75.0 & 82.40 & 71.39 & 81.22 & $[76.4,85.6]$ \\
Cosmos 3 Super & 28.9 & 83.2 & 79.68 & $[73.3,85.8]$ & 90.8 & \underline{77.0} & 83.88 & 71.89 & 79.74 & $[74.3,84.9]$ \\
LynnReal-Omni & 46.2 & 77.7 & 77.09 & $[70.4,83.3]$ & 85.9 & 36.1 & 60.97 & \textbf{74.34} & 73.59 & $[68.0,78.8]$ \\
Matrix-Game 4.0 & N/A & 60.7 & 59.13 & $[51.7,66.7]$ & 65.9 & 49.7 & 57.82 & 68.89 & 59.85 & $[53.5,66.2]$ \\
StreamRender-H3 & N/A & 51.6 & 58.32 & $[50.3,66.2]$ & 69.8 & 39.8 & 54.78 & 70.10 & 58.79 & $[52.0,65.6]$ \\
\bottomrule
\end{tabular*}
\par\smallskip
\parbox{\linewidth}{\raggedright
Timing covers 176 transitions located in reference guides, with half credit for unresolved video timing (\cref{tab:author-counts}). Intervals resample 48 scenes (49 settings). Direct uses only the request and opening image. Textured results for Seedance and Wan cover 48 settings each.}
\end{table*}
\begin{figure*}[!t]
\centering
\includegraphics[width=\textwidth]{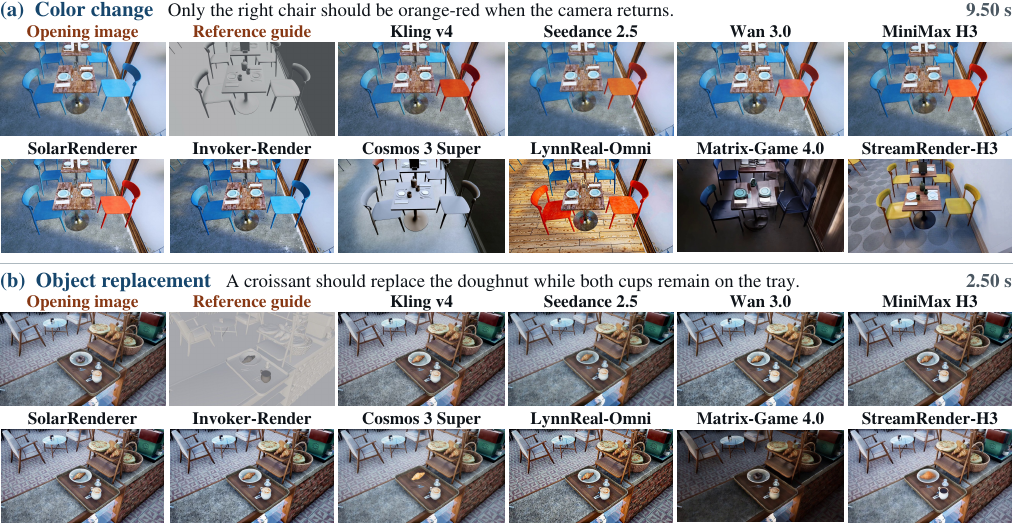}
\caption{\textbf{Selective edits under common guidance.} Each panel shows the opening image, an untextured guide from a human-authored program and the outputs of ten video generators. The guide and outputs are aligned to the indicated time.}
\label{fig:video-scenes}
\end{figure*}
\paragraph{What replay reveals.}
None of the nine rendered views makes it clear whether the cork stays on the counter as the bottle turns. Replay shows that six programs meet this requirement and one violates it. Two remain unresolved.

Projection left 324 of 1,152 program--requirement pairs with aligned windows unresolved. For \textbf{171 of these 324 pairs} (52.8\%), execution checks yielded a definite verdict, with 143 passes and 28 failures (\cref{tab:projection}). On 12 requirements, replay distinguished a passing program from a failing one even though both projection checks were inconclusive.

A projection pass can also miss a critical transition. Moving an 18-frame mask from a binder's initial hold to its exit raises the fraction of visible samples above the threshold even as it hides the exit (\cref{fig:projection-exit}).

\paragraph{Execution, projection and appearance.}
GPT-6.3 Astra leads on execution and projection (\cref{tab:coding-current}) and has the highest construction score (85.37 vs. 84.51 for GPT-6.2 Astra). GPT-6.2 Astra satisfies every primary event in 29 of 36 settings, compared with 28 for GPT-6.3 Astra. DeepSeek 1214 leads on appearance but completes all events in 13 settings.

\paragraph{Spatial layout and viewpoint.}
GPT-6.3 Astra and Kimi K3.1 Pro both place the blue car last, yet it appears on opposite sides of the frame (\cref{fig:agent-scenes}). In the soccer scene, the red track runs along the top of the opening image and the left edge of the DeepSeek 1017 rendering.

\Needspace{10\baselineskip}
\subsection{How well do generators follow a common guide?}\label{sec:fixed-guide}
With untextured reference guides, SolarRenderer and Kling v4 average 92.25 and 91.27 Task points across 49 settings (difference 0.98, 95\% CI $[-0.95,3.05]$, \cref{tab:author}), yet \textbf{each completes every primary event in 21 of 36 settings} (58.3\%, \cref{tab:completion-models}).

\paragraph{From Direct to reference guides.}
Under Direct, 31 of 138 primary events fail on all six generators. With untextured reference guides, all six pass eight of these 31 events (\cref{tab:event-spread}). In the vault (\cref{fig:vault}), all six miss the midair hold under Direct and five preserve it with the reference guide.

\paragraph{Agreement across generators.}
With a common reference guide for each task, \textbf{85 of 138 primary events} elicit a pass from at least one generator and a failure from another. The six generators that support Direct pass 60 events unanimously under reference guidance. Testing the other four reveals at least one failure on 25 of these events. Of the remaining 35, 25 pass on all ten generators and ten remain inconclusive (\cref{app:completion}).

\paragraph{Selective changes.}
At 9.50\,s, Kling v4 shows only the right chair in orange-red, Invoker-Render shows two blue chairs, and LynnReal-Omni shows two orange-red chairs (\cref{fig:video-scenes}). The guide omits color (\cref{fig:chair-control}). In the bakery, the croissant must coexist with both cups for one second before the coffee cup disappears (\cref{fig:lynn-p06,app:qualitative}).

\paragraph{Content, timing and appearance.}
MiniMax H3 scores 78.8 on content fidelity and 25.0 on timing, compared with 94.1 and 77.6 for Kling v4 (\cref{app:fidelity}). LynnReal-Omni ranks first in visual quality $Q$ and seventh on Task. Seedance 2.5 ranks tenth and third, respectively (\cref{tab:visual-components,tab:author}).

\subsection{Where do current models fail?}
\Cref{tab:failure-modes} summarizes where failures occur and how we detect them.

\paragraph{Tracking possession.}
In the three-player soccer attack (\cref{fig:qual-football}), the second pass must lead the striker into a shooting position. All twelve programs implement the early run and final goal, but only four satisfy the two-pass requirement. Five fail and three remain unresolved. GPT-6.1 Sol scores the goal but fails both checks on the passing sequence and the play that follows.

\begin{table*}[t]
\cwtable
\caption{\textbf{Failure modes and corresponding verification targets.} We introduce the binder occlusion experimentally. The remaining failures occur in the evaluated programs and videos. Categories can overlap.}
\label{tab:failure-modes}
\setlength{\tabcolsep}{1.7pt}
\renewcommand{\arraystretch}{1.11}
\begin{tabular*}{\linewidth}{@{\extracolsep{\fill}}llll@{}}
\toprule
Stage & Challenge & Observed behavior & Verification target\\
\midrule
Program & Spatial path & Camera bypasses a chair opening & Crossing within each opening\\
 & Interaction & A goal follows an incomplete pass sequence & Possession at each handoff\\
 & State trigger & Chopsticks stay in frame & Visibility when the return cue is withheld\\
 & Event order & Buildings collapse out of order & Onset in adjacent groups\\
\midrule
Guide & Occlusion & A hidden binder exit passes the check & Visibility at the transition\\
& Lost attributes & Distinct color edits give identical guides & Distinguishability of edits\\
\midrule
Video & Concurrent motion & Camera slide or smoke reversal is lost & Local motion in a moving view\\
 & Timing & Delayed blind closure & Time relative to the guide\\
 & Coupled states & Power loss fails to propagate & Synchronized lighting changes\\
 & Copied error & Premature gate closure & Clearance before closure\\
\midrule
Evaluation & Implicit timing & Delayed leaf motion receives full Task credit & Restart time and tolerance\\
\bottomrule
\end{tabular*}
\end{table*}
\begin{figure*}[!t]
\centering\small
\setlength{\tabcolsep}{1.1pt}
\begin{minipage}{.88\linewidth}\centering\footnotesize
\begin{tabular}{@{}rcccc@{}}
Time & \textbf{Author guide} & \textbf{Seedance 2.5} & \textbf{Kling v4} & \textbf{Wan 3.0}\\[1pt]
\raisebox{.053\linewidth}{7.833\,s}&\ifnum188=188\begin{tikzpicture}[baseline=0]
\node[inner sep=0pt,anchor=south west] (g) at (0,0) {\includegraphics[width=.220\linewidth]{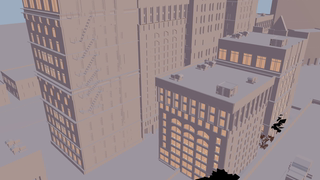}};
\begin{scope}[x={(g.south east)},y={(g.north west)}]
\foreach \x/\y/\a in {.22/.56/1,.58/.83/2,.66/.32/3}
\node[circle,fill=guideblue,text=white,draw=white,inner sep=.7pt,font=\bfseries\scriptsize] at (\x,\y){\a};
\end{scope}\end{tikzpicture}\else\includegraphics[width=.220\linewidth]{cw020-guide-188.png}\fi&\includegraphics[width=.220\linewidth]{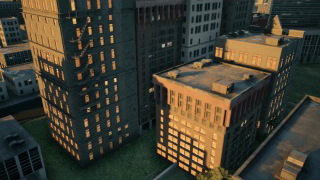}&\includegraphics[width=.220\linewidth]{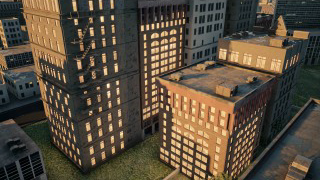}&\includegraphics[width=.220\linewidth]{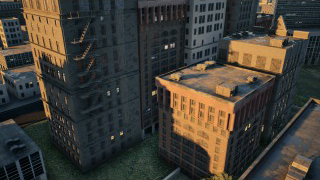}\\
\raisebox{.053\linewidth}{8.000\,s}&\ifnum192=188\begin{tikzpicture}[baseline=0]
\node[inner sep=0pt,anchor=south west] (g) at (0,0) {\includegraphics[width=.220\linewidth]{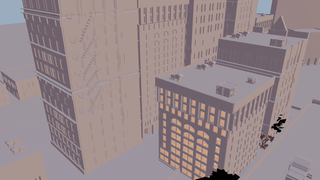}};
\begin{scope}[x={(g.south east)},y={(g.north west)}]
\foreach \x/\y/\a in {.22/.56/1,.58/.83/2,.66/.32/3}
\node[circle,fill=guideblue,text=white,draw=white,inner sep=.7pt,font=\bfseries\scriptsize] at (\x,\y){\a};
\end{scope}\end{tikzpicture}\else\includegraphics[width=.220\linewidth]{cw021-guide-192.png}\fi&\includegraphics[width=.220\linewidth]{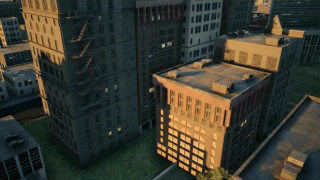}&\includegraphics[width=.220\linewidth]{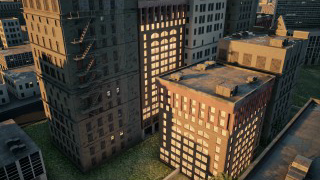}&\includegraphics[width=.220\linewidth]{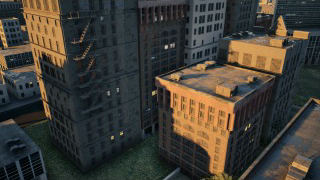}\\
\raisebox{.053\linewidth}{8.167\,s}&\ifnum196=188\begin{tikzpicture}[baseline=0]
\node[inner sep=0pt,anchor=south west] (g) at (0,0) {\includegraphics[width=.220\linewidth]{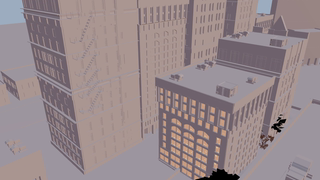}};
\begin{scope}[x={(g.south east)},y={(g.north west)}]
\foreach \x/\y/\a in {.22/.56/1,.58/.83/2,.66/.32/3}
\node[circle,fill=guideblue,text=white,draw=white,inner sep=.7pt,font=\bfseries\scriptsize] at (\x,\y){\a};
\end{scope}\end{tikzpicture}\else\includegraphics[width=.220\linewidth]{cw022-guide-196.png}\fi&\includegraphics[width=.220\linewidth]{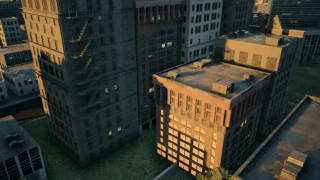}&\includegraphics[width=.220\linewidth]{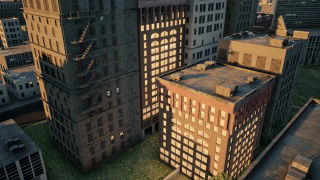}&\includegraphics[width=.220\linewidth]{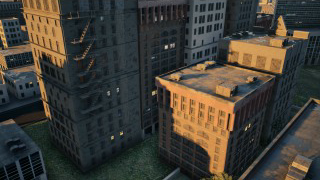}\\
Outcome & Reference & \textcolor{guideblue}{\textbf{Pass}} & \textcolor{editred}{\textbf{Fail}} & \textbf{Unresolved}\\
\end{tabular}
\end{minipage}\par
\caption{\textbf{Synchronized lighting under a shared power failure.} At 8\,s, the left (1) and rear (2) buildings must lose power together while the front building (3) remains lit. The three generators receive the same untextured reference guide. The frames illustrate the second outage within the full 2.5--9\,s assessment window (frames 188, 192, and 196 at 24\,Hz, or 235, 240, and 245 at 30\,Hz for Wan).}
\label{fig:lighting}
\end{figure*}
\paragraph{Camera motion and local smoke dynamics.}
During a rightward camera slide, smoke must retract into the right vent while the left plume persists. Kling v4, SolarRenderer, and Wan 3.0 all score 81.82 on the smoke scene. The first two omit the camera slide, while Wan shows the smoke clearing without retracting into the vent.

\paragraph{Preserving a dependency.}
The lighting task requires two buildings to lose power together while a third remains lit. Eight agent programs satisfy both execution and projection for this event. Of their 32 videos generated with untextured guides, four pass, 26 fail, and two remain unresolved. Even with a common reference guide, only one of ten videos passes, with seven failures and two unresolved cases (\cref{fig:lighting}). This comparison motivates checking the visibility of the linked transition directly.
\Needspace{7\baselineskip}
\section{End-to-End Performance and Guide Design}
\label{sec:sources}
\subsection{How much of the gain with reference guides carries over?}\label{sec:guidance-gains}
Across six generators, mean Task is 46.62 for Direct, 71.79 with untextured agent guides, and 83.6 with untextured reference guides (\cref{tab:author,tab:agent-panel}). The \textbf{25.17-point gain} with agent guides (95\% CI $[21.46,28.80]$) is about 68\% of the gain with reference guides. The agent-guided pipeline outperforms Direct for each generator in every task family (\cref{tab:family-gains}). \Cref{tab:gain} reports the primary four-generator comparison.

\begin{table*}[!htbp]
\cwtable
\caption{\textbf{Task gains over Direct in the primary comparison of four generators.} The first row uses the full Task rubric. The second averages non-opening primary events within each eligible setting. Both comparisons average generators within settings and weight settings equally. Brackets give 95\% paired scene bootstrap intervals.}
\label{tab:gain}
\small
\footnotesize
\begin{tabular*}{\linewidth}{@{\extracolsep{\fill}}lrrrrrr@{}}
\toprule
Scope & Programs & Direct & Untextured & Textured & Untextured $-$ Direct & Textured $-$ Direct\\
\midrule
All 49 settings &421&51.16&76.71&77.22&$+25.55\ [21.55,29.60]$&$+26.06\ [22.31,29.87]$\\
138 events, 36 settings &315&42.80&73.03&74.63&$+30.23\ [24.17,36.14]$&$+31.83\ [26.22,37.33]$\\
\bottomrule
\end{tabular*}
\end{table*}
\begin{table}[t]
\centering
\caption{\textbf{Task gains by generator across 49 settings.} Each generator uses the same 421 programs from nine agents. We average Task over available agents within settings, then over settings. Gain compares untextured guidance with Direct. The first four generators form the primary comparison.}
\label{tab:agent-panel}
\footnotesize\setlength{\tabcolsep}{1.6pt}
\begin{tabular*}{\linewidth}{@{\extracolsep{\fill}}lrrrr@{}}
\toprule
Generator & Direct & Untextured & Textured & Gain [95\% CI]\\
\midrule
Kling v4 & 50.99 & 81.81 & 84.60 & $+30.83\,[24.45,37.08]$ \\
Seedance 2.5 & 51.10 & 81.02 & 79.17 & $+29.93\,[23.88,36.37]$ \\
Wan 3.0 & 55.00 & 77.17 & 77.84 & $+22.17\,[16.42,27.83]$ \\
MiniMax H3 & 47.55 & 66.83 & 67.27 & $+19.28\,[13.57,25.21]$ \\
\cwgroupdivider
LynnReal-Omni & 46.16 & 69.52 & 67.45 & $+23.36\,[17.37,29.31]$ \\
Cosmos 3 Super & 28.93 & 54.39 & 57.09 & $+25.45\,[17.65,32.62]$ \\
\midrule
Primary (4) & 51.16 & 76.71 & 77.22 & $+25.55\,[21.55,29.60]$ \\
All six & 46.62 & 71.79 & 72.24 & $+25.17\,[21.46,28.80]$ \\
\bottomrule
\end{tabular*}
\end{table}
\begin{table}[t]
\cwtable
\caption{\textbf{Discrimination across systems on 138 primary events.} Mixed includes at least one pass and one failure. Other covers all remaining non-unanimous or unresolved cases. Four generators form the primary comparison and six support Direct. Reference uses untextured guides.}
\label{tab:event-spread}
\setlength{\tabcolsep}{1.5pt}
\begin{tabular*}{\linewidth}{@{\extracolsep{\fill}}lrrrr@{}}
\toprule
Systems (count) & Mixed & All pass & All fail & Other\\
\midrule
Program $W$ (12) & 69 & 26 & 0 & 43 \\
Guide $P$ (12) & 60 & 16 & 0 & 62 \\
Direct (4) & 59 & 20 & 38 & 21 \\
Reference (4) & 32 & 82 & 3 & 21 \\
Direct (6) & 80 & 5 & 31 & 22 \\
Reference (6) & 54 & 60 & 3 & 21 \\
Reference (10) & 85 & 25 & 3 & 25 \\
\bottomrule
\end{tabular*}
\end{table}
\Needspace{7\baselineskip}\paragraph{Event completion.} Across 36 settings and the same six generators, the mean all-event pass rate rises from \textbf{7.41\% to 32.55\%} with untextured agent guides and to 45.37\% with untextured reference guides (\cref{tab:completion-pipelines}). The gain of 25.15 percentage points $[17.48,32.83]$ with agent guides is about 66\% of the reference gain. With agent guides, 50.07\% of videos have a confirmed failure and 17.37\% remain unresolved.

\subsection{Which properties of a guide help generators follow the request?}\label{sec:guide-properties}
\paragraph{Scene dynamics and camera motion.}
To isolate scene dynamics from camera motion, we replay one Opus 5.5 program per setting across 36 settings. \emph{Camera-only} applies the original camera trajectory to the frozen initial scene. \emph{Full} restores programmed scene changes, including lighting and visibility, along the same trajectory. A \emph{Static} baseline repeats the opening frame. Within each generator, Static, Camera-only, and Full share the prompt, opening image, interface, and seed. GPT-6.3 Astra assesses the resulting videos (\cref{fig:guide-ablation,app:guide-scores}).

  \begin{figure}[!htbp]
  \centering
  \begin{minipage}[c]{.56\linewidth}
    \centering\includegraphics[width=\linewidth]{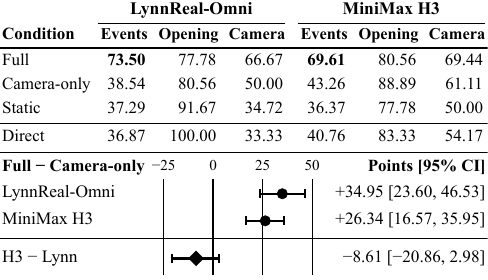}
  \end{minipage}\hfill%
  \begin{minipage}[c]{\dimexpr\linewidth-.56\linewidth-15pt\relax}
    \captionsetup{justification=raggedright,singlelinecheck=false,skip=0pt}
    \caption{\textbf{Scene dynamics under matched camera motion.} Event scores and their paired differences exclude opening and camera checks. Whiskers show 95\% paired scene bootstrap intervals. The diamond denotes the difference in gains from restoring dynamics (MiniMax H3 minus LynnReal-Omni). Direct is shown for context.}\label{fig:guide-effects}
  \end{minipage}
  \end{figure}%

Restoring scene dynamics increases mean primary-event scores by \textbf{34.95 points} $[23.60,46.53]$ for LynnReal-Omni and \textbf{26.34 points} $[16.57,35.95]$ for MiniMax H3 (\cref{fig:guide-effects}). Camera motion alone adds 1.25 and 6.90 points over Static, respectively. In the vault (\cref{fig:guide-ablation}), both generators fail the midair hold with Camera-only and pass it with Full. The landing check still fails for both generators. The between-generator difference in these gains is less precisely estimated (H3 minus Lynn, $-8.61$ points $[-20.86,2.98]$, \cref{tab:guide-groups}).

\paragraph{Texture.}
Adding texture changes mean Task by only 0.45 points across six generators (95\% CI $[-0.78,1.69]$, \cref{tab:agent-panel}). Kling v4 gains 2.79 points, while Seedance 2.5 loses 1.85. The difference in gains is $4.64$ points $[0.53,8.75]$ across 49 settings after adjustment for the six pairs in the primary comparison (\cref{app:cross}).

\begin{figure}[!ht]
\centering
\begingroup
\begin{minipage}{.328\linewidth}\centering
{\small\sffamily\bfseries\color{sectionink}Coarse}\par\vspace{2pt}%
\includegraphics[width=\linewidth]{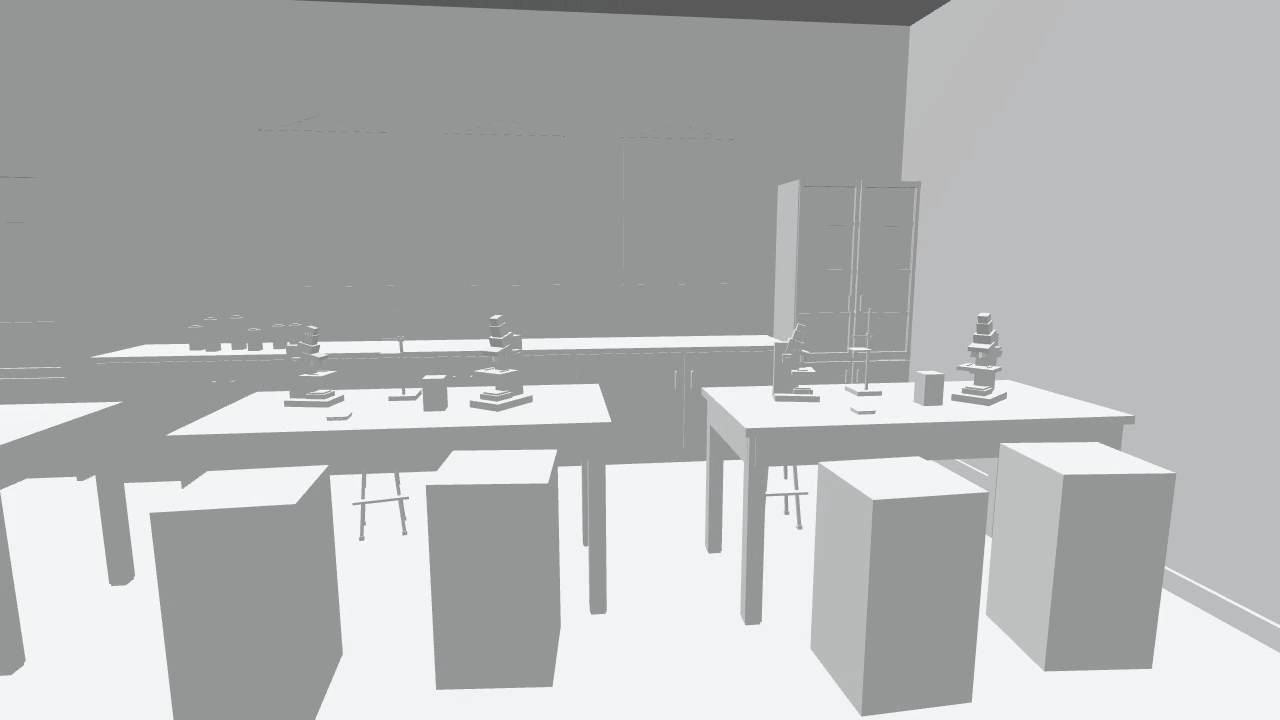}%
\end{minipage}\hfill
\begin{minipage}{.328\linewidth}\centering
{\small\sffamily\bfseries\color{sectionink}Medium}\par\vspace{2pt}%
\includegraphics[width=\linewidth]{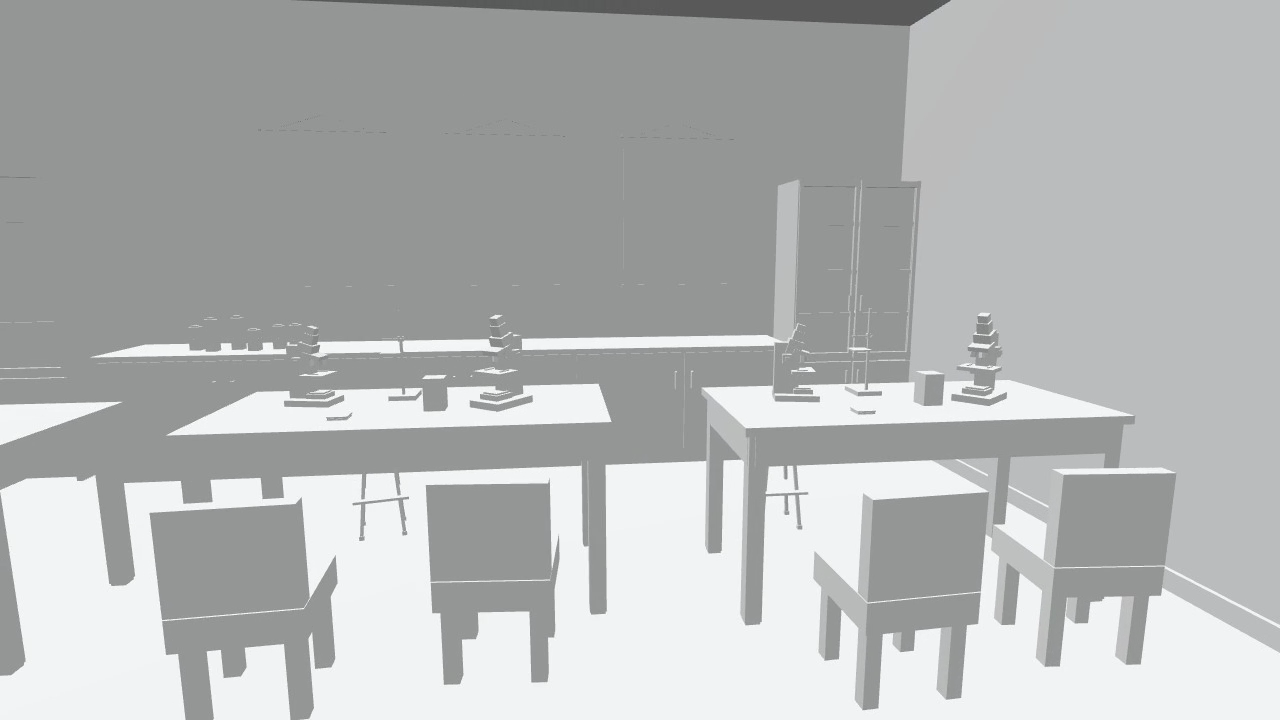}%
\end{minipage}\hfill
\begin{minipage}{.328\linewidth}\centering
{\small\sffamily\bfseries\color{sectionink}Fine}\par\vspace{2pt}%
\includegraphics[width=\linewidth]{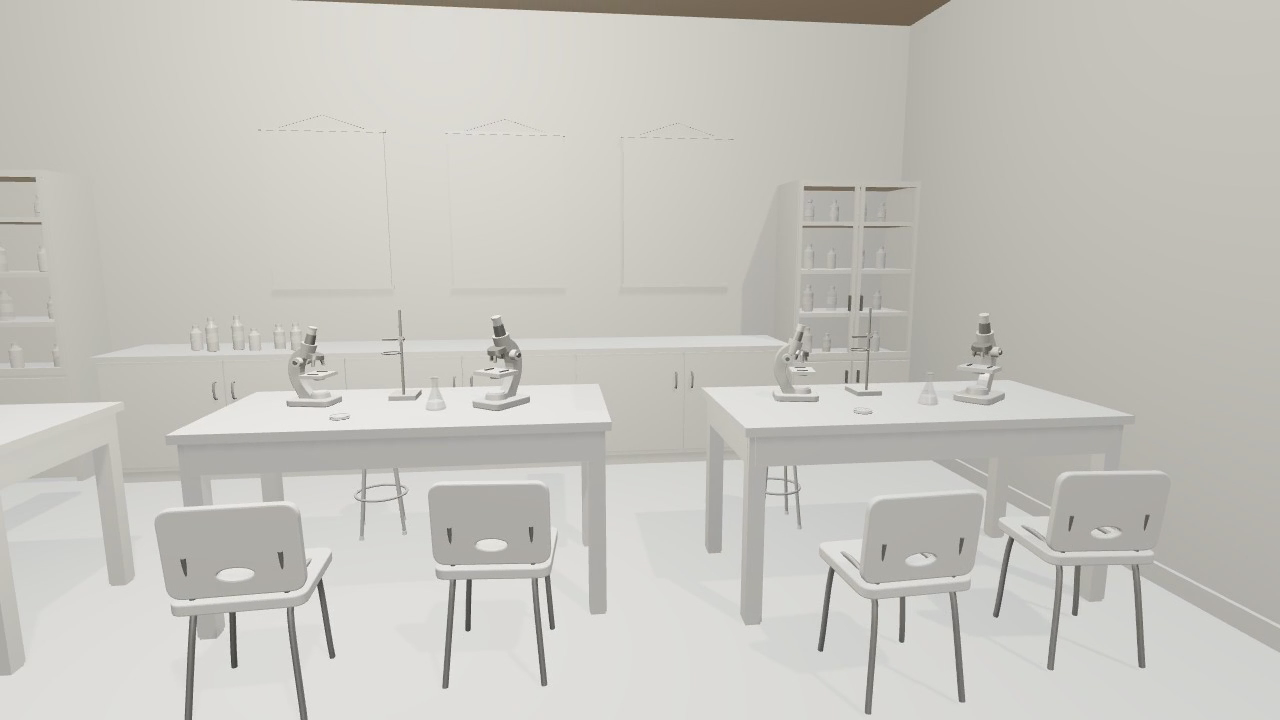}%
\end{minipage}\par\vspace{7pt}
\endgroup
\begin{minipage}[c]{.56\linewidth}
\includegraphics[width=\linewidth]{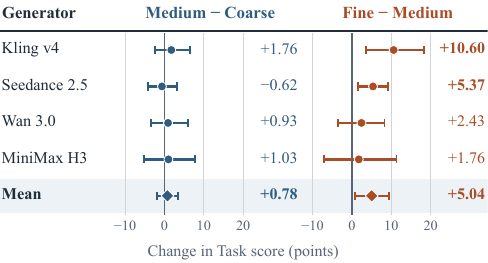}
\end{minipage}\hfill
\begin{minipage}[c]{.41\linewidth}
\captionsetup{justification=raggedright,singlelinecheck=false,skip=0pt}
\caption{\textbf{Three levels of detail in the same guide.} The top row shows the laboratory at 6\,s in a GPT-6.2 Astra program. The chair backs and legs become visible in Medium. The plot shows paired Task changes for the four commercial generators with pointwise 95\% bootstrap intervals over 12 settings. Differences use unrounded scores.}
\label{fig:geom-effect}
\end{minipage}
\end{figure}

\Needspace{10\baselineskip}
\paragraph{Geometric detail.}
We render 36 programs from three agents across 12 settings (\cref{fig:geom-effect}). With motion, camera, lighting, and materials fixed, we replace one box per object (Coarse) with up to six boxes representing its parts (Medium). Five generators score higher with Medium and five with Coarse. All ten paired 95\% intervals for the difference include zero (\cref{tab:lod-generators,tab:source-lod-academic}). For the four commercial generators, restoring the original untextured rendering (Fine) raises mean Task by 5.04 points $[0.87,9.33]$ over Medium. This exploratory comparison combines changes in geometry and appearance (\cref{app:source-lod}).

\FloatBarrier
\begin{table*}[!t]
\centering
\caption{\textbf{Sensitivity to guide source on 39 matched scenes.} Reference and Agent use untextured guides. We average over nine agents within each scene and weight scenes equally. Dashes indicate unavailable Direct baselines.}
\label{tab:matched}
\footnotesize
\setlength{\tabcolsep}{2pt}\renewcommand{\arraystretch}{1.06}
\begin{tabular*}{\linewidth}{@{\extracolsep{\fill}}l*{6}{r}@{}}
\toprule
& \multicolumn{4}{c}{Automated Task score} & \multicolumn{2}{c}{Paired difference [95\% CI]}\\
\cmidrule(lr){2-5}\cmidrule(l){6-7}
Generator & Direct & Reference & Agent & Agent (tex.) & Reference $-$ Agent & Texture gain \\
\midrule
Kling v4 & 53.72 & 91.56 & 81.15 & 84.06 & $+10.40\,[6.38,14.53]$ & $+2.90\,[0.73,5.26]$ \\
Seedance 2.5 & 50.54 & 89.51 & 80.04 & 78.32 & $+9.47\,[5.21,13.98]$ & $-1.73\,[-4.15,0.61]$ \\
Wan 3.0 & 54.85 & 88.73 & 75.15 & 76.65 & $+13.59\,[8.46,18.86]$ & $+1.50\,[-0.90,3.95]$ \\
MiniMax H3 & 48.58 & 74.58 & 64.97 & 65.92 & $+9.61\,[3.47,15.06]$ & $+0.95\,[-2.45,4.79]$ \\
\cwgroupdivider
SolarRenderer & --- & 92.56 & 68.82 & 67.87 & $+23.74\,[19.12,28.26]$ & $-0.95\,[-3.40,1.53]$ \\
Invoker-Render & --- & 82.10 & 58.62 & 60.36 & $+23.48\,[17.09,30.01]$ & $+1.74\,[-1.05,4.68]$ \\
Cosmos 3 Super & 29.62 & 79.32 & 51.44 & 54.24 & $+27.88\,[21.31,34.55]$ & $+2.80\,[-0.78,6.20]$ \\
LynnReal-Omni & 44.64 & 76.28 & 67.35 & 65.64 & $+8.93\,[3.79,13.73]$ & $-1.71\,[-4.22,0.68]$ \\
Matrix-Game 4.0 & --- & 58.74 & 46.98 & 47.88 & $+11.76\,[5.59,18.00]$ & $+0.89\,[-1.86,3.56]$ \\
StreamRender-H3 & --- & 55.48 & 45.47 & 41.04 & $+10.01\,[4.60,15.68]$ & $-4.43\,[-7.36,-1.48]$ \\
\bottomrule
\end{tabular*}
\par\smallskip
\parbox{\linewidth}{\raggedright
Texture gain is the change from untextured to textured agent guides. Intervals use 10,000 paired scene resamples. The agent columns cover 7,020 conditions and 7,008 distinct videos (\cref{app:cross}).}
\end{table*}
\Needspace{12\baselineskip}
\subsection{How sensitive are generators to guide source?}\label{sec:guide-source}
On 39 scenes shared by nine agents and ten generators, every generator scores higher on average with untextured reference guides than with untextured agent-built guides. The mean Task gap ranges from 8.93 points for LynnReal-Omni to 27.88 for Cosmos~3 Super (\cref{tab:matched}). Despite this variation, the generators largely agree on how the nine agents rank. Kendall's coefficient of concordance~\citep{kendall1939rankings} is 0.920 $[0.785,0.921]$ for untextured guides (\cref{app:agent-transfer}).

\subsection{Program selection before synthesis}
In a retrospective test with four generators and untextured guides, selecting programs by execution score raises mean Task from 76.71 under uniform sampling to 83.73 (\cref{tab:selection49}). Checks of the opening and camera path alone yield 83.11. We use private checks and average over ties.

The highest execution score is tied in 42 of 49 settings. Combining execution, projection, and appearance yields 85.52 points. Selecting agents by mean Task on other scenes yields 86.95 and favors GPT-6.2 Sol whenever multiple candidates are available (\cref{app:selection49}).
\Needspace{7\baselineskip}
\section{Tracing Errors Through the Pipeline}
\label{sec:conflict}
We first trace errors from agent-built guides to generated videos. We then edit individual events in reference programs to test how generators respond when the guide conflicts with the request.

\subsection{Naturally occurring errors in agent guides}
\begin{figure}[!b]
\centering
\newsavebox{\poseframe}
\small\setlength{\tabcolsep}{1pt}
\begin{minipage}{.78\linewidth}\centering\footnotesize
\begin{tabular*}{\linewidth}{@{\extracolsep{\fill}}cc@{\hspace{7pt}}cc@{}}
\multicolumn{2}{c}{\textcolor{editred}{\textbf{Qwen4-Max ($W$ and $P$ fail)}}}&\multicolumn{2}{c}{\textcolor{guideblue}{\textbf{GPT-6.1 Sol ($W$ and $P$ pass)}}}\\
Untextured guide & Kling v4 & Untextured guide & Kling v4\\[1pt]
\sbox{\poseframe}{\includegraphics{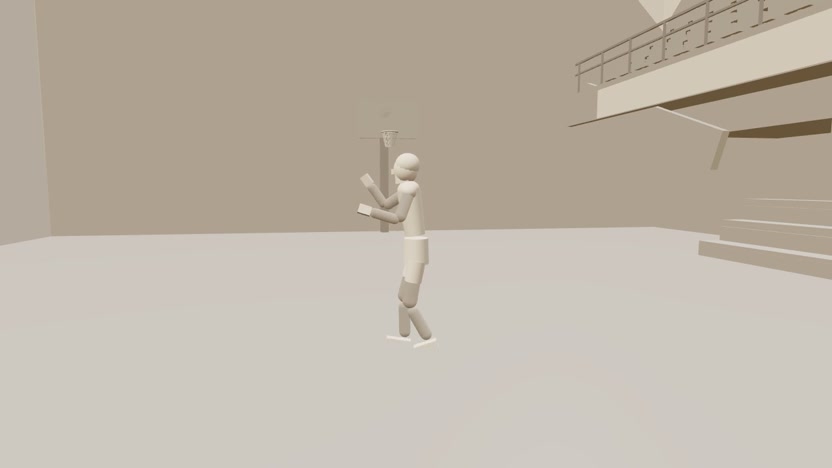}}%
\edef\cutpose{\the\dimexpr.33\wd\poseframe\relax\space\the\dimexpr.35\ht\poseframe\relax\space\the\dimexpr.37\wd\poseframe\relax\space\the\dimexpr.12\ht\poseframe\relax}%
\edef\showpose{\noexpand\includegraphics[trim=\cutpose,clip,width=.239\noexpand\linewidth]}\showpose{cw071-ff-guide-295.jpg}&%
\sbox{\poseframe}{\includegraphics{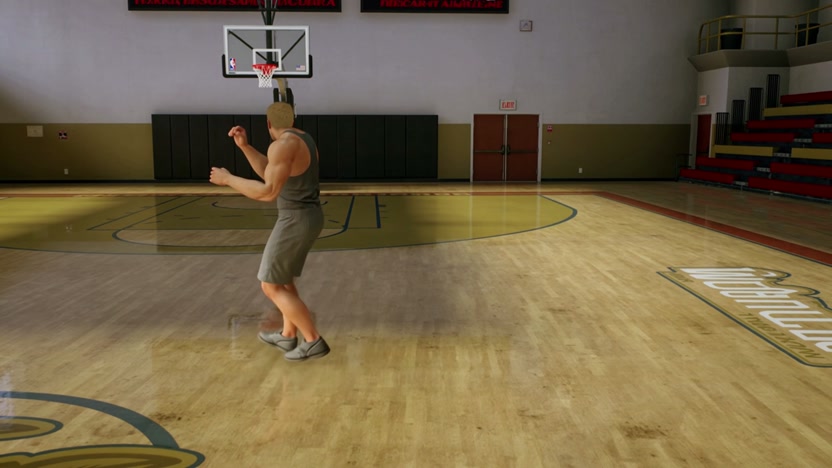}}%
\edef\cutpose{\the\dimexpr.16\wd\poseframe\relax\space\the\dimexpr.35\ht\poseframe\relax\space\the\dimexpr.54\wd\poseframe\relax\space\the\dimexpr.12\ht\poseframe\relax}%
\edef\showpose{\noexpand\includegraphics[trim=\cutpose,clip,width=.239\noexpand\linewidth]}\showpose{cw072-ff-kling-295.jpg}&%
\sbox{\poseframe}{\includegraphics{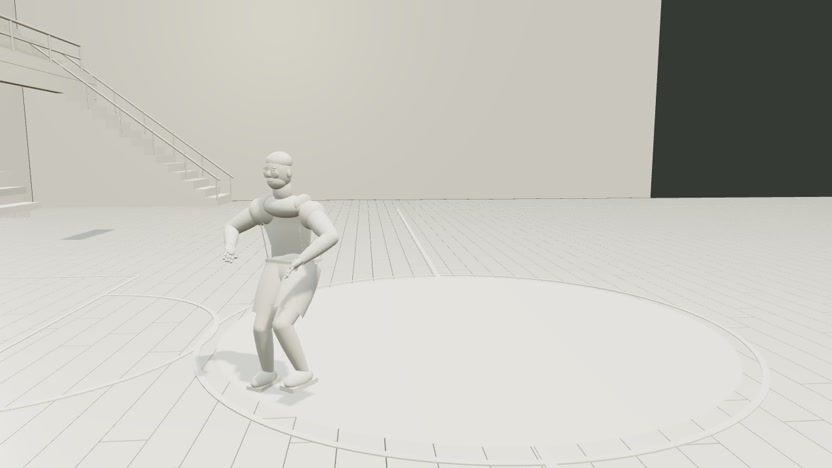}}%
\edef\cutpose{\the\dimexpr.18\wd\poseframe\relax\space\the\dimexpr.35\ht\poseframe\relax\space\the\dimexpr.52\wd\poseframe\relax\space\the\dimexpr.12\ht\poseframe\relax}%
\edef\showpose{\noexpand\includegraphics[trim=\cutpose,clip,width=.239\noexpand\linewidth]}\showpose{cw073-pp-guide-295.jpg}&%
\sbox{\poseframe}{\includegraphics{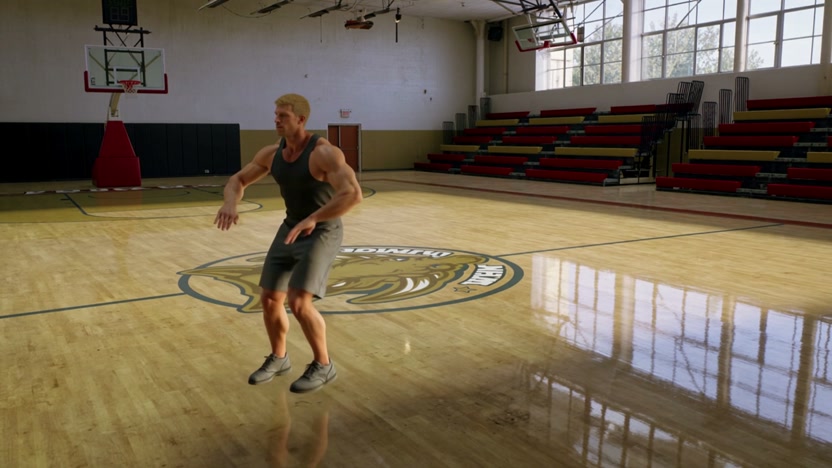}}%
\edef\cutpose{\the\dimexpr.19\wd\poseframe\relax\space\the\dimexpr.35\ht\poseframe\relax\space\the\dimexpr.51\wd\poseframe\relax\space\the\dimexpr.12\ht\poseframe\relax}%
\edef\showpose{\noexpand\includegraphics[trim=\cutpose,clip,width=.239\noexpand\linewidth]}\showpose{cw074-pp-kling-295.jpg}
\end{tabular*}
\end{minipage}\par
\caption{\textbf{Hand height during the final swing.} The headings report execution and projection judgments on the programs. Targeted evaluation identifies a raised hand in the left guide and the corresponding video. The full-rubric evaluation accepts both videos on this item. The two assessments cover the same 9--13\,s window with different questions and sampling. Crops show frame 295 at 24\,Hz (12.29\,s).}
\label{fig:shoulder}
\end{figure}
\begin{table}[t]
\cwtable
\caption{\textbf{Video outcomes conditional on execution and projection.} Within each requirement and generator, we compare joint failure of $W$ and $P$ (86 program--item pairs) with joint success (262 pairs). The second row requires both Task failure and content agreement with the guide. Rates are weighted percentages and gaps are in percentage points.}
\label{tab:ordinary}
\setlength{\tabcolsep}{2pt}
\begin{tabular*}{\linewidth}{@{\extracolsep{\fill}}lrrr@{}}
\toprule
Video outcome & Both fail & Both pass & Gap [95\% CI]\\
\midrule
Task failure &36.52&15.18&$+21.34\ [12.22,31.25]$\\
\quad with agreement &17.18&5.37&$+11.81\ [5.13,19.31]$\\
\bottomrule
\end{tabular*}
\end{table}
Across 53 requirements in 27 scenes, video Task failure is \textbf{21.34 percentage points} more frequent when execution and projection both fail than when both pass. We match programs by requirement and generator (\cref{tab:ordinary,app:natural}).

\begin{figure*}[!t]
\centering
\includegraphics[width=\textwidth]{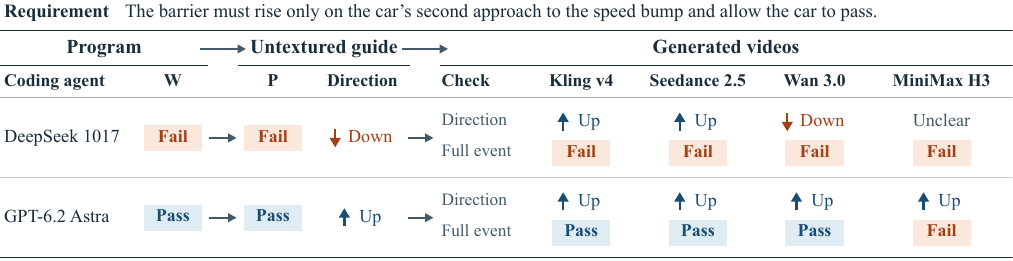}
\caption{\textbf{Direction, trigger, and clearance in the parking-barrier task.} Each row traces one program through execution ($W$), projection ($P$), the rendered guide, and four generated videos. Arrows indicate the direction of motion in the targeted assessment. The full event also requires the correct trigger and sufficient clearance.}
\label{fig:barrier}
\end{figure*}
\begin{table*}[t]
\cwtable
\caption{\textbf{Propagation of guide errors and changes in the corresponding Task criteria.} GPT-6.2 Astra classifies each video generated from an edited guide as exhibiting the specified violation (\textcolor{editred}{\textbf{X}}), requested event (R), or another outcome (O). All 40 controls receive R. For violations, the final column reports control-to-edit changes in the linked criterion under GPT-6.3 Astra (pass, fail, or unresolved). The first six rows target primary events and the final four target calibration events. The fan criterion measures deceleration, while the intervention changes direction.}
\label{tab:errors}
\footnotesize\setlength{\tabcolsep}{2pt}
\newcommand{\ex}{\textcolor{editred}{\textbf{X}}}
\begin{tabular*}{\linewidth}{@{\extracolsep{\fill}}llccccc@{}}
\toprule
Setting & Change in the guide & Kling & Seedance & Wan & MiniMax H3 & Linked criterion changes\\
\midrule
Table reset & Premature bottle and candle reset & \ex & \ex & \ex & \ex & 3 unresolved$\to$fail, 1 fail$\to$fail \\
Door & Door remains at its first stop & \ex & \ex & \ex & \ex & 4 pass$\to$fail \\
Gate & Premature gate closure & \ex & \ex & \ex & \ex & 1 pass$\to$fail, 3 unresolved$\to$fail \\
Leaves & Leaf motion resumes 1 s late & \ex & \ex & \ex & \ex & 4 pass$\to$pass \\
Lighting & No pause before relighting & \ex & \ex & O & \ex & 2 unresolved$\to$fail, 1 fail$\to$fail \\
Card reader & Amber signal on second tap & R & R & O & R & No violation \\
\midrule
Drawer & Full extension on first pull & \ex & \ex & \ex & \ex & 4 pass$\to$fail \\
Fan & Reversal after power loss & \ex & \ex & \ex & R & Deceleration only \\
Pastry & Early coffee removal & \ex & R & R & \ex & 2 pass$\to$fail \\
Cabinet & Lower door opens first & \ex & R & \ex & \ex & 3 pass$\to$fail \\
\midrule
 & Videos with the specified violation & 9/10 & 7/10 & 7/10 & 8/10 &  \\
\bottomrule
\end{tabular*}
\end{table*}
\paragraph{Recurrence of specific guide errors.}
In a dance sequence, the guide shows a hand above shoulder height during a swing that requires both hands to remain below the shoulders. The same error appears in all four videos generated from this guide, in none from a matched guide satisfying both checks, and in two under Direct (\cref{fig:shoulder}).

Among 79 joint failures matched to passes on the same requirement before video assessment, GPT-6.3 Astra identifies 20 visible conflicts spanning 15 requirements and 11 scenes. The comparison guide clearly depicts the requested event in 15 cases. A separate text review supports 13 distinctions, with 11 cases meeting both criteria (\cref{app:values}).

Averaging over the 15 requirements gives recurrence rates of 60.83\% with failing guides, 15.00\% with passing guides, and 31.67\% under Direct. The gap between the two guided conditions is \textbf{45.83 percentage points} $[23.08,66.18]$ (\cref{tab:valuechecks}).

\paragraph{Local motion and complete interactions.}
A locally correct action can still violate a broader requirement. In the four-chair traversal, all four generators follow one guide through the nearest opening, yet only one video satisfies the full path. At the parking barrier (\cref{fig:barrier}), Kling and Seedance reverse the downward motion of the faulty guide but fail the complete event. Successful opening also depends on the timing of the car's second approach and the clearance below the raised barrier.

In the primary assessment, the recurrence gap is 61.46 percentage points for the 15 cases with a clearly visible target in the comparison guide and zero for the other five (\cref{fig:natural-sensitivity}). This descriptive split illustrates how geometry and visibility can vary between programs. Intervening within a single program controls these differences more directly.

\begin{figure*}[!t]
\centering
\includegraphics[width=.85\textwidth]{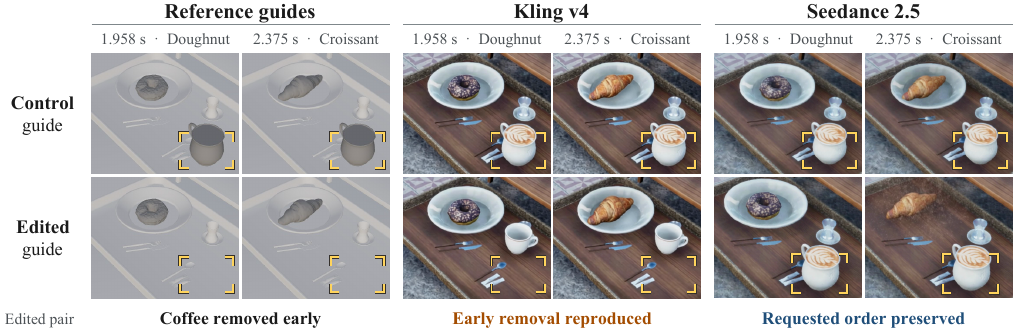}
\caption{\textbf{Event order under conflicting cues.} Both generators preserve the requested pastry change before coffee removal under the control guide. With early removal in the edited guide (yellow corners), Kling v4 reproduces the altered order. The Seedance video preserves the requested order, but the plate disappears. Each pair of crops represents one video assessed over the full sequence (\cref{sec:conflict}).}
\label{fig:gt-order}
\end{figure*}
\subsection{Single-event interventions}\label{sec:interventions}
We change one event in each of ten reference programs while holding the request, opening image, and camera path fixed. The event evaluator detects the specified violation in \textbf{31 of 40 videos} generated from edited guides and in none of the 40 controls ($+77.5$ percentage points, 95\% CI $[57.5,92.5]$). The four generators reproduce the violation in 19 of 24 videos for primary events and 12 of 16 for calibration events (\cref{tab:errors}).

\Needspace{7\baselineskip}
\paragraph{Detecting the specified violation.}
The evaluator receives a single clip and a neutral question, with the request, guide, generator, and condition withheld. The four labels distinguish the requested event, the specified violation, another outcome or absence, and insufficient evidence. We estimate the paired difference in violation rates by averaging over generators and then settings, retaining unresolved clips in the denominator (\cref{app:edits}).

\begin{figure}[!ht]
\centering
\includegraphics[width=.9\linewidth]{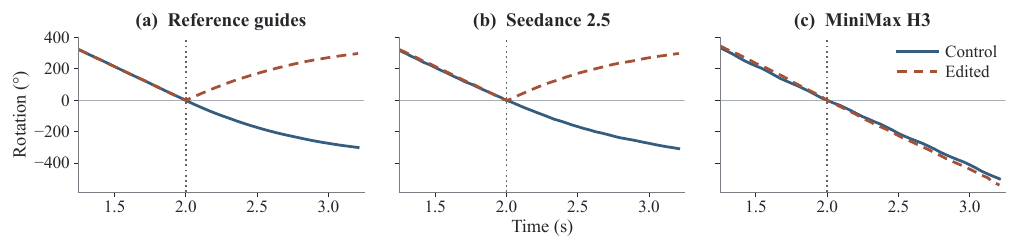}
\caption{\textbf{Rotation direction after power loss.} Angular displacement relative to the power cut at 2\,s (dotted line) is estimated from image phase (\cref{app:second}). Seedance reproduces the edited reversal, while both MiniMax H3 videos retain the original direction. The full task separately requires the fan to stop around 4\,s.}
\label{fig:gt-fan}
\end{figure}

Propagation varies by event. All four generators reproduce premature gate closure, while none reproduces the incorrect card signal. The pastry sequence and fan rotation illustrate variation across generators in event order and motion direction (\cref{fig:gt-order,fig:gt-fan}).

\paragraph{Replication with matched seeds.}
The increase persists in a separate LynnReal-Omni experiment with three matched seeds per setting. GPT-6.3 Astra detects violations in 22 of 30 edited-guide videos and five of 30 controls ($+56.67$ percentage points $[26.67,83.33]$, \cref{app:lynn-seeds}).

\clearpage
\subsection{Process errors despite correct outcomes}
In ten pairs across three settings, both final frames satisfy the end-state check, yet only the video generated from the edited guide exhibits the specified violation (\cref{tab:terminal}). Multi-frame descriptions provide complementary evidence. They support the selected end state in 37 of 40 edited-guide videos, including 30 with the specified violation and one with a different process error.
\paragraph{Sensitivity of Task to event violations.}
Across 24 pairs covering six primary events, the mean score falls by \textbf{39.58 points on the linked criterion} and 12.50 points on the full Task rubric under GPT-6.3 Astra (\cref{app:edit-task}). Of 19 edited-guide videos with the specified violation, 15 fail the linked criterion. The four that retain full credit all involve falling leaves.

All eight leaf videos score 100 on Task. The rubric checks the path of the leaves once they resume moving. Checking the onset of motion reveals a one-second delay in all four edited videos and none of the controls. Frame sampling also matters. In the fan task, GPT-6.2 Astra detects no reversals with 48 frames and three with additional frames near power loss (\cref{app:edit-task}).

\Needspace{14\baselineskip}
\subsection{Human evaluation of key findings}
\label{sec:human}

\paragraph{Event violations.}
Seven external evaluators answered the same four-option question as GPT-6.2 Astra for each of the 80 intervention videos (\cref{sec:interventions}). The share of votes for the specified violation rose from 6.8\% in the control condition to 71.4\% with edited guides. A human majority identified the violation in one of 40 controls and 29 of 40 videos generated from edited guides. GPT-6.2 Astra flagged 31 of those 40 videos and no controls (\cref{app:human-events}).

\paragraph{End-to-end gains.}
Five external evaluators scored 588 videos covering all 49 settings and the four generators in the primary comparison. We sampled one agent program per setting. With untextured guides from these programs, human evaluators measured a mean Task gain of \textbf{25.4 points} over Direct. On the same videos, GPT-6.2 Astra measured a gain of 25.6 points (\cref{tab:human}). The paired difference was $-0.2$ points (95\% CI $[-3.5,3.1]$).

\begin{table}[ht]
\cwtable
\caption{\textbf{Human and automated Task scores on the same 588 videos.} Each of 196 triples pairs Direct with the two guided videos for one setting and generator. Differences are human minus automated estimates. Brackets show 95\% intervals from paired scene resampling (\cref{app:human-paired}).}
\label{tab:human}
\small\renewcommand{\arraystretch}{1.16}
\setlength{\tabcolsep}{2pt}
\begin{tabular*}{\linewidth}{@{\extracolsep{\fill}}lrrr@{}}
\toprule
Metric & Human & Automated & Difference\\
\midrule
Direct Task & 53.0 & 51.2 & $+1.8$\\
Untextured Task & 78.4 & 76.8 & $+1.6$\\
Textured Task & 79.0 & 77.3 & $+1.7$\\
\midrule
Untextured $-$ Direct & $+25.4$ [21.1, 29.7] & $+25.6$ [21.8, 29.4] & $-0.2$ [$-3.5$, 3.1]\\
Textured $-$ Direct & $+26.0$ [21.7, 30.2] & $+26.1$ [22.5, 29.8] & $-0.1$ [$-3.4$, 3.0]\\
Textured $-$ Untextured & $+0.6$ [$-1.5$, 2.8] & $+0.5$ [$-1.3$, 2.4] & $+0.1$ [$-1.8$, 2.0]\\
\bottomrule
\end{tabular*}
\end{table}
\FloatBarrier
\Needspace{36\baselineskip}
\begingroup\setlength{\parskip}{5pt}
\section{Discussion and Future Directions}
\paragraph{Where to intervene.}
In the vault (\cref{fig:vault}), replay can distinguish a landing in the wrong order from a correct landing obscured by the camera. The agent could revise the foot motion in the first case and adjust the viewpoint within the permitted range in the second. A generator faces a related choice when a guide conflicts with the request. In the falling-leaves experiment, all four generators follow the delayed cue. Correcting the delay should leave the camera orbit and the paths of the leaves intact. Paired edits could test whether a targeted repair preserves the other actions better than resampling at the same budget.

\paragraph{What a guide contributes.}
The comparison with Direct measures the benefit of the complete pipeline. The camera experiment asks a narrower question. Once the camera path is fixed, how much does it help to animate the scene? Restoring scene dynamics improves primary-event scores by 26.34 points for MiniMax H3 and 34.95 for LynnReal-Omni (\cref{sec:guide-properties}).

A coding agent could adapt the level of detail (LOD) to the requested action, preserving fine geometry for objects involved in contact or occlusion and using simple boxes for background objects (\cref{fig:geom-effect}). Future work could test whether adaptive LOD reduces coding time and token use while preserving event completion and guide fidelity.

\paragraph{Limitations.}
\bench{} focuses on short, continuous shots with observable event dependencies. Longer sequences and multiple viewpoints would allow us to test whether object states persist across shots. The ten interventions isolate specific errors in reference programs. Errors in agent-built programs can interact, as when an incorrect movement also takes the subject out of view.

\section{Conclusion}
\bench{} follows the same requested event through program execution, rendering, and video synthesis. Replay can distinguish an incorrectly programmed action from a correct one obscured by the camera. Paired edits show that a generator can follow an erroneous guide even when the request specifies the correct action.

In every task family, the agent-guided pipeline outperformed direct generation for all six generators supporting both pipelines. It recovered about two thirds of the gain with reference guides in both mean task score and the share of videos satisfying every primary event. The gap to reference plans motivates checking motion and visibility before synthesis. For video generators, the challenge is to preserve the timing of valid actions while resolving conflicts between the guide and the request.

\par\endgroup
\FloatBarrier
\section*{Impact Statement}
Visually plausible demonstrations can conceal invalid intermediate actions. Event-level evaluation helps users identify these errors before relying on generated videos for instruction or simulation. Applications involving physical risk require separate safety assessment. We label reference and generated material and share only authorized content.
\FloatBarrier

\clearpage
\renewcommand{\bibfont}{\interlinepenalty=10000 \fontsize{9.5}{12}\selectfont}
\setlength{\bibsep}{4.1pt plus 0.5pt minus 0.9pt}

\clearpage
\appendix
\crefalias{section}{appendix}
\crefalias{subsection}{appendix}

\setcounter{topnumber}{4}
\setcounter{bottomnumber}{2}
\setcounter{totalnumber}{6}
\renewcommand{\topfraction}{0.9}
\renewcommand{\bottomfraction}{0.6}
\renewcommand{\textfraction}{0.08}
\renewcommand{\floatpagefraction}{0.75}
\pagestyle{supplement}
\small
\captionsetup{hypcap=false}
\newenvironment{cwblock}[2]{%
\par\medskip\begin{minipage}{\linewidth}
\cwtable\captionof{table}{#2}\label{#1}\setlength{\tabcolsep}{2.6pt}
}{\end{minipage}\par\medskip}
\section{Task inventory and event definitions}\label{app:inventory}
\subsection{Coverage by task family}
We selected 48 of 100 scenes for action diversity, observable targets, available reference recordings, and separation of public inputs from private evidence. The sample includes seven scenes used during protocol development (three-player soccer attack, sign rotation, flight beneath chairs, access control, coat exchange, office edits, and drawer sequence). Resampling at the scene level keeps both access requests together.

\begin{cwblock}{tab:catalogue}{Task inventory. Parentheses give the number of scored video criteria, including the opening. In the 13 starred settings, construction scores cover only the opening and camera path. All 13 have additional calibration checks. In the soccer give-and-go, players obscure the ball at critical moments. Video Task retains applicable actions.}
\small
\setlength{\tabcolsep}{4pt}
\renewcommand{\arraystretch}{1.15}
\begin{tabularx}{\linewidth}{@{}l>{\raggedright\arraybackslash}X@{}}
\toprule
Family & Setting (Task items)\\
\midrule
UE navigation and editing &
Basketball court turn (5)*, pillar circuit (6), poolside camera roll (5), cup and tray (5)*, coat exchange (5), path parallax (5)*, cars behind pillars (6), gallery crossing (5), tray delivery (5), suspended basketball shot (5), chair color change (5)*, sign rotation (7), handle replacement (5)*, parking barrier (6), access granted (6), access denied (6), receding paper target (5).\\
\addlinespace
Timed local edits &
Forklift (6), shopping cart at a gate (5), suspended dance turn (6), office edits (8), pouring wine (7), cabinet doors (6)*, sequential collapse (6), falling leaves (4), smoke reversal (6), building lights (5).\\
\addlinespace
Sports interactions &
Basketball screen (7), backdoor cut (7), racing overtake (6)*, three-player soccer attack (9), soccer give-and-go (7)*, two sprint overtakes (6), down-the-line tennis return (6)*, crosscourt tennis return (6).\\
\addlinespace
Motion and camera &
Dance and camera orbit (6), vault and landing (6), dolly zoom (6), flight beneath chairs (5).\\
\addlinespace
Physics and support &
Coasting fan (5)*, obstructed door (5), pastry and coffee (5)*, balance scale (6), billiard balls (5), tilting binder (6).\\
\addlinespace
Multi-object state &
Table setting (6), drawer sequence (6)*, flowerpots (5)*, folder transfer (6).\\
\bottomrule
\end{tabularx}
\end{cwblock}

\begin{cwblock}{tab:inventory}{Criterion sets for construction and video evaluation. Both branches include one opening and one camera path check per setting. Each indented row further restricts the video analysis.}
\small
\begin{tabularx}{\linewidth}{@{}lr>{\raggedright\arraybackslash}X@{}}
\toprule
Measure & Items & Inclusion rule\\
\midrule
Full rubric & 284 & 98 camera checks, 141 primary checks, and 45 calibration checks.\\
\midrule
Construction &239&Camera and primary checks before item-specific applicability.\\
\midrule
Video Task &283&Full rubric excluding the billiard-ball relay. The opening has half weight.\\
\quad Primary &140&The relay exclusion leaves 140 primary checks in 36 settings from 35 scenes.\\
\quad Non-opening &138&Excludes two soccer checks assessed at time zero.\\
\quad Matched windows &132&Task and guide content have the same planned observation window.\\
\bottomrule
\end{tabularx}
\end{cwblock}

\paragraph{Applicability and window alignment.}
The billiard-ball relay requires distinguishing the first moving ball from its neighbors. It enters construction, with a separate sensitivity analysis for video Task (\cref{app:readers}). Programs and renderings share a clock. A window match requires both planned endpoints to agree within $10^{-5}$\,s. Four windows differ in timing (vault, obstructed door, sequential collapse, and sprint), and two also split into subwindows (door and cars behind pillars). Compound criteria can differ in scope even with aligned endpoints.

\subsection{Annotating an event with two possible outcomes}
In the access-control scene (\cref{fig:design}), both requests require a first approach leaving a gap, a withdrawal and a closer second reach. The signal and door windows overlap to check their order (\cref{tab:card}). An unclear projection leaves $P$ unresolved, even when execution $W$ passes.

\begin{cwblock}{tab:card}{The same 12-second scene under two requests. Each row is a separate decision. Times are in seconds from the start of the shot.}
\small
\setlength{\tabcolsep}{5pt}
\renewcommand{\arraystretch}{1.16}
\begin{tabularx}{\linewidth}{@{}ll>{\raggedright\arraybackslash}X>{\raggedright\arraybackslash}X@{}}
\toprule
Check & Window & Grant entry & Deny entry\\
\midrule
Card path & $2.7$--$6.7$ & \multicolumn{2}{l@{}}{Approach, withdraw, then return closer with the same card.}\\
Signal & $2.7$--$7.5$ & Standby on the first reach. Green on the second. & Standby on the first reach. Amber on the second.\\
Door response & $0$--$9.5$ & The door starts to open only after the green signal. & The second reach triggers a refusal and the door remains closed.\\
Final state & $9.5$--$12$ & The green light and open door persist. & The amber light and closed door persist.\\
\bottomrule
\end{tabularx}
\end{cwblock}

\paragraph{Distinguishing failure from insufficient evidence.}
The protocol allows variation in wrist rotation and door acceleration. For a denied request, an unobstructed view showing neither a second reach nor a refusal establishes failure. If the second reach is occluded, the closed door establishes the final state but leaves the response unresolved.

\subsection{Guidance gains within each family}
We average programs within each setting and generator, then weight generators and settings equally. For the primary comparison, we draw 10,000 paired samples of whole scenes, keeping both access requests together. Each sampled setting receives equal weight.

\begin{cwblock}{tab:family-gains}{\textbf{Task gains by family over Direct.} Both guide types use the same programs. Panel A reports the primary comparison with pointwise 95\% intervals. Panel B reports each generator's mean gain with untextured / textured guides. Gains use unrounded scores.}
\small
\setlength{\tabcolsep}{2pt}
\footnotesize
\begin{tabular*}{\linewidth}{@{\extracolsep{\fill}}lrrrrrrr@{}}
\toprule
\multicolumn{8}{@{}l}{\textbf{A\enspace Primary comparison (four generators)}}\\
& & & \multicolumn{3}{c}{Mean Task} & \multicolumn{2}{c}{Gain over Direct}\\
\cmidrule(lr){4-6}\cmidrule(l){7-8}
Family & $n$ & Programs & Direct & Untextured & Textured & Untextured & Textured\\
\midrule
UE navigation and editing & 17 & 151 & 57.12 & 78.32 & 80.13 & $+21.20\ [14.15,28.21]$ & $+23.01\ [16.85,29.29]$ \\
Timed local edits & 10 & 87 & 48.46 & 73.70 & 73.45 & $+25.24\ [17.40,34.45]$ & $+24.99\ [17.65,33.89]$ \\
Sports interactions & 8 & 59 & 43.23 & 76.98 & 78.52 & $+33.75\ [23.05,44.48]$ & $+35.29\ [25.35,45.37]$ \\
Motion and camera & 4 & 36 & 42.49 & 72.51 & 69.14 & $+30.02\ [18.25,43.37]$ & $+26.66\ [18.59,38.19]$ \\
Physics and support & 6 & 52 & 58.50 & 79.72 & 79.65 & $+21.22\ [15.06,28.11]$ & $+21.14\ [13.44,29.74]$ \\
Multi-object state & 4 & 36 & 46.09 & 76.56 & 76.14 & $+30.47\ [24.71,38.19]$ & $+30.05\ [20.45,39.02]$ \\
\midrule All & 49 & 421 & 51.16 & 76.71 & 77.22 & $+25.55\ [21.55,29.60]$ & $+26.06\ [22.31,29.87]$ \\
\bottomrule
\end{tabular*}
\par\smallskip
\begin{tabular*}{\linewidth}{@{\extracolsep{\fill}}l*{6}{r}@{}}
\toprule
\multicolumn{7}{@{}l}{\textbf{B\enspace Mean gains by generator (untextured / textured)}}\\
\midrule
Generator & UE nav./edit & Local edits & Sports & Motion & Physics & Multi-object \\
\midrule
Kling v4 & 23.67\,/\,26.16 & 35.42\,/\,41.14 & 36.22\,/\,38.79 & 34.12\,/\,34.82 & 30.65\,/\,30.67 & 35.91\,/\,39.34 \\
Seedance 2.5 & 30.90\,/\,30.24 & 19.82\,/\,15.97 & 42.14\,/\,42.56 & 30.64\,/\,26.91 & 21.26\,/\,19.43 & 38.86\,/\,34.26 \\
Wan 3.0 & 16.65\,/\,18.63 & 28.84\,/\,27.14 & 25.28\,/\,28.23 & 26.49\,/\,21.41 & 18.03\,/\,20.34 & 24.66\,/\,24.41 \\
MiniMax H3 & 13.56\,/\,16.99 & 16.88\,/\,15.71 & 31.36\,/\,31.58 & 28.84\,/\,23.48 & 14.92\,/\,14.14 & 22.45\,/\,22.19 \\
\cwgroupdivider
LynnReal-Omni & 18.93\,/\,15.06 & 25.26\,/\,21.80 & 28.20\,/\,29.42 & 24.33\,/\,16.58 & 25.40\,/\,25.31 & 23.74\,/\,28.87 \\
Cosmos 3 Super & 21.33\,/\,23.09 & 35.81\,/\,41.09 & 19.86\,/\,21.14 & 20.82\,/\,26.49 & 23.69\,/\,24.54 & 35.58\,/\,38.52 \\
\midrule
All six & 20.84\,/\,21.70 & 27.00\,/\,27.14 & 30.51\,/\,31.95 & 27.54\,/\,24.95 & 22.33\,/\,22.41 & 30.20\,/\,31.27 \\
\bottomrule
\end{tabular*}
\end{cwblock}

All six generators improve in each family with both guide types. For untextured guides, the gains range from 13.56 points for MiniMax H3 in UE navigation and editing to 42.14 for Seedance 2.5 in sports. In the primary comparison, the gap between these families narrows from 13.89 points under Direct to 1.34 with untextured guides. Camera demands vary by family, and two families contain four scenes each.

\section{Generation interfaces and evaluation samples}\label{app:inputs}
\paragraph{Sample.}
We group videos by the public request and opening image and score only the requested duration. Reference replays follow the request even when the UE recording differs. The 842 agent-guided conditions yield 842 videos per commercial generator and 840 each for LynnReal-Omni and Cosmos 3 Super, which reuse outputs for identical guides. Forty commercial and ten LynnReal-Omni videos from untextured reference guides also serve as intervention controls. Textured reference results cover 48 settings each for Seedance and Wan, excluding the pool and parking barrier, respectively (\cref{tab:author}).

\Needspace{10\baselineskip}
\paragraph{Event measurements from replay.}
We replay one Opus 5.5 program per family. We use the binder task and, in each remaining family, the first self-contained program in identifier order with a single module, no additional commands, and a primary event. Selection was independent of scores. Measurements refer to the first primary event with a nonzero window. The final column gives the full-video MiniMax H3 Task score.
\par\medskip
\begingroup\footnotesize\setlength{\tabcolsep}{3pt}
\begin{tabular*}{\linewidth}{@{\extracolsep{\fill}}llrlr@{}}
\toprule
Family & Target event & Window (s) & Replay measurement & H3 Task\\
\midrule
Motion and camera & Alternating arms & 0--1 & Wrist height difference changes sign twice & 81.82\\
Multi-object state & File follows drawer & 0--1.9 & Both advance 0.32\,m & 72.73\\
Physics and support & Binder exit & 0--3.5 & Label projects below the frame by 3.5\,s & 90.91\\
Timed local edits & Forks enter pallet & 0.5--2.75 & Both tips reach 0.88\,m past the entry & 63.64\\
Sports interactions & Basketball cut & 0--2.5 & Distance to rim goes from 5.56 to 7.31 to 4.30\,m & 61.54\\
UE navigation and editing & Poolside parallax & 1--6 & Camera rolls $360^{\circ}$ as $Z$ falls by 9.1\,m & 77.78\\
\bottomrule
\end{tabular*}
\endgroup

\begin{cwblock}{tab:interfaces}{Generation interfaces and native frame rates. All systems support guided synthesis. Direct denotes support for a request and opening image without a video guide. Seed settings refer to paired interventions unless otherwise indicated.}
\small
\renewcommand{\arraystretch}{1.12}
\begin{tabularx}{\linewidth}{@{}llc>{\raggedright\arraybackslash}X@{}}
\toprule
System & Rate & Direct & Conditioning, preprocessing, and sampling\\
\midrule
Kling v4~\citep{kuaishou2026kling4} &24\,Hz&Yes&Sixteen untextured reference guides resized by a factor of two.\\
Seedance 2.5~\citep{bytedance2026seedance25} &24\,Hz&Yes&Hosted, seed 11 in both arms.\\
Wan 3.0~\citep{alibaba2026wan3} &30\,Hz&Yes&Hosted, optional video guide.\\
MiniMax H3~\citep{minimax2026h3} &24\,Hz&Yes&Local, image and optional video references, distinct seeds for paired interventions (\cref{app:guide-scores} for the camera experiment).\\
\midrule
LynnReal-Omni~\citep{mao2026lynnreal} &24\,Hz&Yes&$1344\times768$. Opening-keyframe generation and video editing with an aligned guide. Four steps, BF16, seed 11, with two additional seeds in \cref{app:lynn-seeds}.\\
Cosmos 3 Super~\citep{nvidia2026cosmos3} &24\,Hz&Yes&$1280\times720$. Canny edges extracted from the guide.\\
Invoker-Render~\citep{wang2026invoker} &24\,Hz&No&$1344\times768$. Guide-conditioned rendering.\\
SolarRenderer~\citep{fang2026solarrenderer} &24\,Hz&No&$1344\times768$. Graybox adapter with separate English prompts for untextured and textured inputs. Identical guides share the untextured prompt.\\
Matrix-Game 4.0~\citep{zhang2026matrixgame4} &24\,Hz&No&$864\times480$. Racing preset with prompt shortening and diagnostic outputs detailed in \cref{app:cross}.\\
StreamRender-H3~\citep{lu2026streamrender,li2026solengine} &24\,Hz&No&$1344\times768$. RGB video conditioning.\\
\bottomrule
\end{tabularx}
\end{cwblock}

\paragraph{MiniMax H3 generation.}
MiniMax H3 uses 50 forward passes over 51 schedule points. The opening image serves as a reference without fixing the first generated frame. GPT-6.2 Astra expands the public request into six English sections for Direct. Guided runs use fixed motion, order, and camera instructions across agents, renderings, and edits. Four prompts were specified manually. For a requested duration of $t$ seconds, the smallest frame count of the form $17k+5$ covering $24\lceil t\rceil$ frames determines the padding required by the encoder. Padding repeats the last reference frame.

\paragraph{Replay consistency.}
Metal and software rendering reproduce the archived scene and camera states at all 1,220 sampled times. In the pool scene, the camera path matches, but parallax remains unresolved in $W$ and $P$.

\Needspace{11\baselineskip}
\section{Scene construction and downstream guide sources}\label{app:construction}
\begin{table}[!ht]
\centering\footnotesize\setlength{\tabcolsep}{2pt}
\caption{\textbf{Construction scores, coverage, and bounds.} We weight settings equally. Coverage (Cov.) gives the percentage of applicable weight with a resolved judgment. Bounds assign unresolved checks zero or full credit.}
\label{tab:coding-extended}
\begin{tabular*}{\linewidth}{@{\extracolsep{\fill}}lrrrrrrrr@{}}
\toprule
&\multicolumn{3}{c}{Execution}&\multicolumn{3}{c}{Projection}&\multicolumn{2}{c}{Construction}\\
\cmidrule(lr){2-4}\cmidrule(lr){5-7}\cmidrule(l){8-9}
Configuration & $W$ & Cov.\ (\%) & Bounds & $P_{\rm task}$ & Cov.\ (\%) & Bounds & $C$ & Bounds\\
\midrule
\makebox[1.4em][c]{\raisebox{-0.22em}{\includegraphics[height=1.15em]{cw035-gpt.png}}}\hspace{.36em}GPT-6.3 Astra (high) & 95.48 & 90.95 & 90.95--100.00 & 91.32 & 83.31 & 82.97--99.66 & \textbf{85.37} & 80.60--90.13 \\
\makebox[1.4em][c]{\raisebox{-0.22em}{\includegraphics[height=1.15em]{cw035-gpt.png}}}\hspace{.36em}GPT-6.2 Astra (high) & 95.43 & 92.36 & 91.61--99.25 & 90.59 & 82.68 & 81.93--99.25 & \textbf{84.51} & 80.00--89.02 \\
\makebox[1.4em][c]{\raisebox{-0.22em}{\includegraphics[height=1.15em]{cw035-gpt.png}}}\hspace{.36em}GPT-6.2 Sol (high) & 90.88 & 83.94 & 82.85--98.91 & 88.33 & 77.47 & 77.06--99.59 & \textbf{81.70} & 74.31--89.10 \\
\makebox[1.4em][c]{\raisebox{-0.22em}{\includegraphics[height=1.15em]{cw035-gpt.png}}}\hspace{.36em}GPT-6.1 Sol & 90.03 & 87.54 & 83.80--96.26 & 85.08 & 76.71 & 73.43--96.72 & \textbf{80.08} & 73.47--86.69 \\
\makebox[1.4em][c]{\raisebox{-0.22em}{\includegraphics[height=1.15em]{cw032-anthropic.png}}}\hspace{.36em}Opus 5.5 & 88.15 & 85.53 & 80.91--95.38 & 85.31 & 76.28 & 73.45--97.17 & \textbf{79.33} & 72.15--86.50 \\
\makebox[1.4em][c]{\raisebox{-0.22em}{\includegraphics[height=1.15em]{cw033-deepseek.png}}}\hspace{.36em}DeepSeek 1214 (max) & 85.95 & 77.59 & 74.75--97.16 & 83.14 & 70.46 & 68.37--97.91 & \textbf{78.17} & 68.13--88.20 \\
\makebox[1.4em][c]{\raisebox{-0.22em}{\includegraphics[height=1.15em]{cw039-qwen.png}}}\hspace{.36em}Qwen4-Max & 82.45 & 78.44 & 71.67--93.23 & 78.65 & 68.52 & 62.91--94.39 & \textbf{73.60} & 63.49--83.71 \\
\makebox[1.4em][c]{\raisebox{-0.22em}{\includegraphics[height=1.15em]{cw038-minimax.png}}}\hspace{.36em}MiniMax-M4 & 81.58 & 80.00 & 71.58--91.58 & 79.31 & 69.92 & 64.27--94.35 & \textbf{73.38} & 63.87--82.89 \\
\makebox[1.4em][c]{\raisebox{-0.22em}{\includegraphics[height=1.15em]{cw036-hy4.png}}}\hspace{.36em}HY4 & 80.43 & 75.50 & 68.18--92.68 & 77.91 & 68.44 & 62.13--93.70 & \textbf{72.76} & 61.90--83.62 \\
\makebox[1.4em][c]{\raisebox{-0.22em}{\includegraphics[height=1.15em]{cw033-deepseek.png}}}\hspace{.36em}DeepSeek 1017 & 72.86 & 77.47 & 61.60--84.13 & 71.33 & 67.23 & 54.94--87.71 & \textbf{66.25} & 55.70--76.80 \\
\makebox[1.4em][c]{\raisebox{-0.22em}{\includegraphics[height=1.15em]{cw037-kimi.png}}}\hspace{.36em}Kimi K3.1 Pro & 70.75 & 82.65 & 62.08--79.43 & 67.35 & 69.40 & 52.05--82.65 & \textbf{64.47} & 55.54--73.40 \\
\makebox[1.4em][c]{\raisebox{-0.22em}{\includegraphics[height=1.15em]{cw034-glm.png}}}\hspace{.36em}GLM-5.4 & 70.38 & 80.38 & 60.57--80.18 & 68.13 & 68.76 & 52.51--83.75 & \textbf{62.08} & 52.49--71.67 \\
\bottomrule
\end{tabular*}
\end{table}
\paragraph{Guide appearance.}
GPT-6.2 Astra assessed 588 rendered guides using the opening image and three consecutive frames every half second (0--2, 12--14, \ldots{} at 24\,Hz). Agent identity, task, code, and execution verdicts were withheld. The 6/10 anchors correspond to a matching layout with proportion or material errors (match), distinguishable parts and materials (detail), and a clear subject despite imperfect lighting and materials (appeal). These are automated appearance scores, distinct from human preference judgments. Differences in the evaluation setup limit fine-grained comparisons between the two leading configurations.

\paragraph{Weights and coverage.}
Execution and projection share evidence on some criteria. The descriptive composite $C=0.50W+0.30P+0.20P_{\rm look}$ gives this evidence weight in both components.

\paragraph{Projection criteria.}
For seven projection criteria, visible landmarks establish the viewpoint but leave the event itself uncertain. We assign an unresolved judgment uniformly across agents for these criteria (two garage-column checks, one path opening, and four smoke checks).

\begin{cwblock}{tab:film}{Automated Task by guide source. Observed means average four generators and then the $n$ settings with both renderings. Missing settings receive 50 at the midpoint and 0 or 100 at the bounds. Unresolved judgments retain half credit.}
\begin{tabular*}{\linewidth}{@{\extracolsep{\fill}}lrrrrrrr@{}}
\toprule
&&\multicolumn{3}{c}{Untextured}&\multicolumn{3}{c}{Textured}\\
\cmidrule(lr){3-5}\cmidrule(l){6-8}
Agent&$n/49$&Observed&Mid&Bounds&Observed&Mid&Bounds\\
\midrule

GPT-6.2 Sol & 48/49 & 86.68 & 85.93 & [84.91, 86.95] & 82.35 & 81.69 & [80.67, 82.71] \\
GPT-6.2 Astra & 48/49 & 85.64 & 84.91 & [83.89, 85.93] & 83.59 & 82.91 & [81.88, 83.93] \\
GPT-6.1 Sol & 48/49 & 78.75 & 78.16 & [77.14, 79.18] & 79.29 & 78.69 & [77.67, 79.71] \\
Opus 5.5 & 49/49 & 83.24 & 83.24 & [83.24, 83.24] & 82.41 & 82.41 & [82.41, 82.41] \\
Qwen4-Max & 47/49 & 72.07 & 71.17 & [69.12, 73.21] & 74.34 & 73.34 & [71.30, 75.38] \\
MiniMax-M4 & 43/49 & 75.98 & 72.79 & [66.67, 78.92] & 79.85 & 76.19 & [70.07, 82.32] \\
Kimi K3.1 Pro & 48/49 & 66.26 & 65.93 & [64.91, 66.95] & 68.06 & 67.69 & [66.67, 68.71] \\
GLM-5.4 & 48/49 & 66.23 & 65.89 & [64.87, 66.92] & 68.47 & 68.09 & [67.07, 69.11] \\
DeepSeek 1017 & 42/49 & 70.16 & 67.28 & [60.14, 74.43] & 72.43 & 69.22 & [62.08, 76.37] \\
\bottomrule
\end{tabular*}
\end{cwblock}

\subsection{Interpretation of execution and projection scores}
\paragraph{Identification and sampling.}
Entity identification combines scene hierarchy, geometry, and neighboring objects. Geometric constraints disambiguate name matches, and ambiguous roles remain unresolved. For relays, goals, and strikes, 480\,Hz replay enables contact assessment between video frames. In 23 of 25 programs, transforms and visibility matched all archived 24\,Hz samples within $1.01\times10^{-6}$ in matrix entries. The remaining two retain their original samples. Contact requires a previously moving ball within 2\,mm at onset or at the preceding sample, excluding simultaneous starts without contact evidence.

\paragraph{Camera weight.}
The opening and camera path together account for just over half the weight in both execution and projection because 13 settings have no other construction checks.

\paragraph{Visibility in sampled frames.}
Of 942 primary execution passes in the guide archive, 914 have corresponding questions and 508 have frame assessments matched by source, setting, and item. The evaluator received up to nine evenly spaced full frames and crops without access to program or video judgments. Ten assessments used one frame.

Among 791 joint passes, including cases with differing windows, 448 received frame assessments. Sparse-frame inspection flagged visibility or identity ambiguities in 92 of the 448 assessed pairs (20.5\%). These flags identify events for closer temporal inspection. Of 89 hidden cases, 19 involve exits, including 18 intended exits, deletions, or off-camera changes. These require evidence of the crossing or of the state on return. Including partial and unresolved observations increases the flagged share to 52.9\%. Across both definitions, allowing all assignments for the 343 unassessed cases yields bounds of 11.6--73.3\% for all joint passes. Dense replay supports direct inspection of transitions missed by sparse samples.

\par\medskip\begin{minipage}{\linewidth}
\centering
\setlength{\tabcolsep}{0pt}
\footnotesize
\begin{tabular*}{\linewidth}{@{\extracolsep{\fill}}ccccc@{}}
\multicolumn{2}{c}{\textbf{Engine}} &
\multicolumn{2}{c}{\textbf{Textured guide}} & \textbf{Untextured guide}\\
\cmidrule(lr){1-2}\cmidrule(lr){3-4}\cmidrule(lr){5-5}
\includegraphics[width=.191\linewidth]{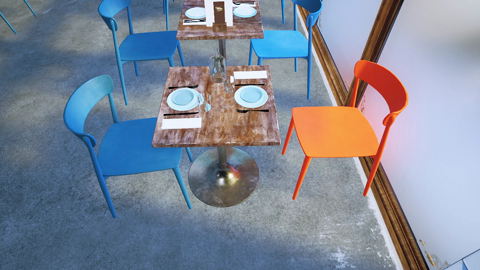} & \includegraphics[width=.191\linewidth]{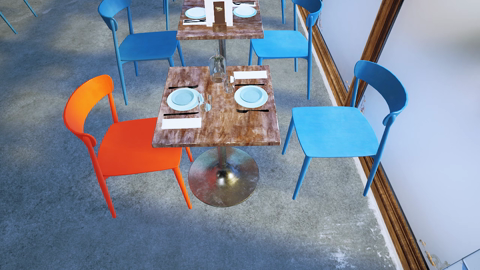} &
\includegraphics[width=.191\linewidth]{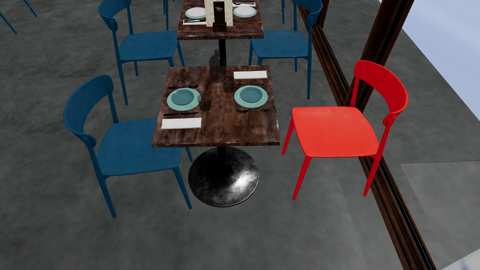} & \includegraphics[width=.191\linewidth]{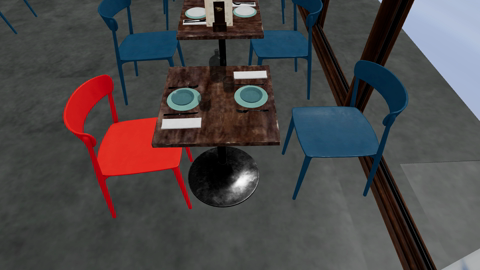} &
\includegraphics[width=.191\linewidth]{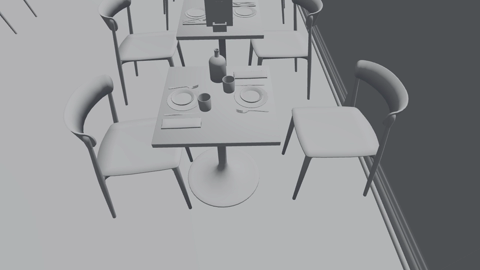}\\
Control & Edited & Control & Edited & Both conditions
\end{tabular*}
\captionof{figure}{\textbf{Color as a missing cue.} At frame 259 (24\,fps), the right chair has changed color in the control and the left chair in the edit. Textured guides preserve the distinction. Both conditions yield the same untextured guide.}
\label{fig:chair-control}
\end{minipage}\par\medskip
\paragraph{Sensitivity to clauses.}
The gate criterion measures motion onset, while the request relates closure to cart clearance. The intervention specifically tests closure while the cart is stopped, and timing fidelity compares the video with the guide. In the leaf task, orbit angle contributes to both camera and leaf-stasis criteria. Treating both affected events as unresolved changes Task by at most 0.46 points.

\subsection{Temporal coverage of projection checks}\label{app:projection}
Of 88 projection failures on 132 requirements with aligned windows, 86 coincide with execution failures, one with a pass and one with an unresolved check. Two further failures lie outside these windows (\cref{app:natural}).

\begin{cwblock}{tab:projection}{Execution and projection on 1,152 program--requirement pairs from 315 of the 421 paired programs. Each pair counts once across generators.}
\begin{tabular*}{\linewidth}{@{\extracolsep{\fill}}lrrrrr@{}}
\toprule
&\multicolumn{4}{c}{Projection $P$}&\\
\cmidrule(lr){2-5}
Execution $W$ & Pass & Fail & Unresolved & Inapplicable & Total\\
\midrule
Pass & 734 & 1 & 143 & 0 & 878 \\
Fail & 2 & 86 & 28 & 0 & 116 \\
Unresolved & 4 & 1 & 153 & 0 & 158 \\
\bottomrule
\end{tabular*}
\end{cwblock}

\paragraph{A binder leaving the frame.}
In the Opus 5.5 replay, a named root identifies the third binder's 16 meshes. Removing names and keys leaves the binding ambiguous. Execution checks the initial hold, slot clearance (frame 45), and exit (frame 71). Projection additionally samples visibility every third frame from 0 to 84 at 24\,Hz. Given an execution pass, at least 60\% qualifying samples establish coverage. Lower coverage leaves $P$ unresolved. This criterion measures sampled visibility without calibration to human perception.

\paragraph{Occlusion timing.}
A full-height mask covering columns 320--799 removes six qualifying samples during the initial hold (17/29 remain) and five during exit (18/29 remain). The second mask hides the binder throughout frames 54--71, but frame 69 was already below threshold. Masking frames 19--84 leaves 7/29 samples. Both this extended mask and loss of the target binding yield an unresolved verdict (\cref{fig:projection-exit}).

\paragraph{Pixel visibility and geometric exit.}
The binder touches the bottom row at frame 69. Its highest projected bound falls below the final pixel center at frame 70 ($719.80>719.5$), one frame before the bounding boxes clear the geometric boundary at 720. The late mask hides the last visible crossing cue. Seedance passes the exit criterion with and without guidance. The full Task scores (63.64 and 90.91 under GPT-6.3 Astra) also reflect differences in the preceding dip and lean.

\paragraph{Diagnostic masks at contact and signal onset.}
These tests modify only RGB and object-ID observations used by the sampling rules. State, camera, execution judgments, and the inputs to generators and human evaluators remain unchanged. In a GPT-6.3 Astra soccer program, a nine-frame mask over four contacts leaves six of eight ball probes valid and preserves the projection pass. A mask of equal duration away from contact invalidates six probes directly and the remaining two through the median color criterion. Both masks retain 30/34 ID samples per player.

In a denied-entry program, hiding the first six amber frames (137--142) preserves the pass because frames 143 and 149 remain visible. Hiding frames 143--148 removes one qualifying sample and leaves projection unresolved. Both masks retain 27/42 card samples.

\par\medskip\begin{minipage}{\linewidth}
\centering
\includegraphics[width=\linewidth]{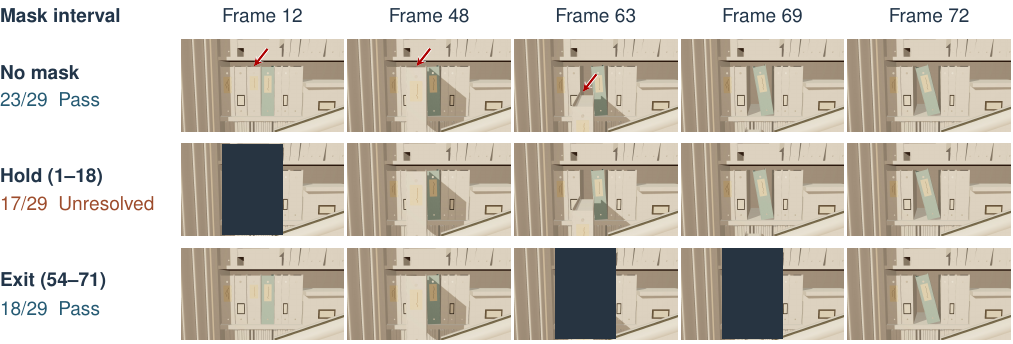}
\captionof{figure}{\textbf{The projection check can pass with the entire exit hidden.} Arrows mark the binder in a separate rendering of the same replay. Each strip masks six object-ID samples over 18 frames. Fractions count samples meeting the visibility criteria.}
\label{fig:projection-exit}
\end{minipage}\par\medskip

Across 67 overlapping 18-frame masks starting after frame zero, all 16 covering frame 69 preserve the pass. The other 51 yield unresolved judgments.

\section{Sensitivity to automated evaluation and input conditions}\label{app:readers}
\paragraph{Sensitivity to reassessment.}
Estimates of the gain over Direct depend on the evaluation protocol. When GPT-6.2 Astra reassesses a subset of the videos, the mean gain changes by at most 1.12 points across the three guided conditions (\cref{tab:repeat-scores}).

\begin{cwblock}{tab:repeat-scores}{Task scores and gains over Direct on a fixed set of 784 videos. The second estimate combines new judgments for a subset of the videos with the original judgments for the remainder. The last column gives the change in the Direct score or in the gain over Direct, computed before rounding.}
\begin{tabular*}{\linewidth}{@{\extracolsep{\fill}}lrrrrr@{}}
\toprule
Input&Original&Revised&Original gain [95\% CI]&Revised gain [95\% CI]&Change\\
\midrule
Direct & 51.16 & 51.87 & --- & --- & $+0.71$ \\
Opus untextured & 83.24 & 83.42 & $+32.09$ [27.28, 36.96] & $+31.55$ [26.53, 36.54] & $-0.53$ \\
Opus textured & 82.41 & 82.89 & $+31.25$ [26.74, 35.82] & $+31.02$ [26.38, 35.76] & $-0.23$ \\
Reference untextured & 86.78 & 86.37 & $+35.62$ [31.36, 39.74] & $+34.50$ [30.38, 38.61] & $-1.12$ \\
\bottomrule
\end{tabular*}
\end{cwblock}

\begin{cwblock}{tab:reader-matrix}{Event outcomes under Direct and untextured guides from Opus~5.5. We assess 138 primary events for each of four generators using 48 evenly spaced frames per video.}
\small
\begin{tabular*}{.66\linewidth}{@{\extracolsep{\fill}}lrrrr@{}}
\toprule
&\multicolumn{4}{c}{Untextured Opus guidance}\\
Direct &Pass&Fail&Unresolved&Total\\
\midrule
Pass&186&18&4&208\\
Fail&199&62&35&296\\
Unresolved&24&7&17&48\\
\midrule
All&409&87&56&552\\
\bottomrule
\end{tabular*}
\end{cwblock}
\paragraph{Event-level changes.}
With untextured Opus guides, 199 of 296 Direct failures become passes and 18 of 208 passes become failures. In a separate check on 28 pairs of reference recordings, the evaluator accepts the original and rejects the alteration on 37 of 45 targets. Two targets pass in both conditions, two fail in both, and four have at least one unresolved judgment.

\paragraph{Sensitivity of guidance gains.}
For the 13 pairs lacking a playable program when we generated videos, the construction study uses later submissions. Nine fall in the 36 settings with non-opening primary events, leaving 315 of 324 pairs in \cref{tab:gain}. Restoring the billiard relay changes either Opus gain by at most 0.07 points.
\begin{center}\small
\footnotesize
\begin{tabular*}{\linewidth}{@{\extracolsep{\fill}}lrr@{}}\toprule
Sensitivity analysis & Untextured gain & Textured gain\\\midrule
Unresolved items assigned 100 for Direct and 0 for guided generation &18.89&19.21\\
Zero for 20 of 441 pairs (13 missing programs, 7 missing video sets) &21.61&22.16\\
39 complete scenes (access control restricted to the authorized card) &23.40&24.31\\
Exclusion of five abbreviated requests, retaining H3 expansion &26.10&26.74\\\bottomrule
\end{tabular*}\end{center}

\Needspace{10\baselineskip}
\subsection{Cross-model agreement on full Task judgments}\label{app:taskaudit}
We compare GPT-6.2 Astra and GPT-6.3 Astra on the same 147 videos. For each of the 49 settings, we select one commercial generator and one eligible program independently of their scores. We compare Direct, untextured and textured inputs. GPT-6.3 Astra receives the rubric, opening image, and 48 timestamped frames. We withhold the guide, condition, model identity, and previous judgments.

\begin{cwblock}{tab:task-repeat}{Full-rubric comparison on identical videos. Means and pointwise 95\% intervals use 10,000 scene resamples. The right column gives the paired difference. The second block covers 138 non-opening primary requirements in 36 settings from 35 scenes.}
\begin{tabular*}{\linewidth}{@{\extracolsep{\fill}}lrrr@{}}
\toprule
Measure & GPT-6.2 Astra & GPT-6.3 Astra & Change (6.3 $-$ 6.2)\\
\midrule
\multicolumn{4}{@{}l}{\textbf{Full Task, 49 settings}}\\
Direct & $48.59\ [42.56,54.65]$ & $48.73\ [43.24,54.17]$ & $+0.15\ [-2.05,2.16]$\\
Untextured & $77.27\ [70.42,83.84]$ & $76.80\ [69.86,83.25]$ & $-0.47\ [-3.04,2.26]$\\
Textured & $79.64\ [72.98,85.69]$ & $77.47\ [71.15,83.39]$ & $-2.17\ [-4.36,-0.26]$\\
Untextured $-$ Direct & $+28.68\ [21.07,36.17]$ & $+28.07\ [20.70,35.28]$ & $-0.61\ [-3.65,2.66]$\\
Textured $-$ Direct & $+31.05\ [23.26,38.82]$ & $+28.73\ [20.82,36.49]$ & $-2.32\ [-5.04,0.47]$\\
Textured $-$ Untextured & $+2.37\ [-2.73,8.01]$ & $+0.66\ [-3.90,5.70]$ & $-1.71\ [-5.53,1.56]$\\
\midrule
\multicolumn{4}{@{}l}{\textbf{Non-opening events, 36 settings}}\\
Direct & $41.99\ [32.64,51.29]$ & $41.78\ [32.33,51.16]$ & $-0.21\ [-3.21,2.19]$\\
Untextured & $71.44\ [61.42,80.98]$ & $70.93\ [60.90,80.25]$ & $-0.51\ [-4.10,2.85]$\\
Textured & $75.16\ [65.23,84.32]$ & $70.93\ [61.78,79.46]$ & $-4.24\ [-8.24,-0.63]$\\
Untextured $-$ Direct & $+29.44\ [19.41,39.55]$ & $+29.14\ [19.42,39.05]$ & $-0.30\ [-3.90,3.57]$\\
Textured $-$ Direct & $+33.17\ [22.76,43.70]$ & $+29.14\ [18.36,40.10]$ & $-4.03\ [-8.15,0.17]$\\
Textured $-$ Untextured & $+3.73\ [-3.40,11.48]$ & $+0.00\ [-6.67,7.10]$ & $-3.73\ [-9.14,1.37]$\\
\bottomrule
\end{tabular*}
\end{cwblock}
\begin{cwblock}{tab:task-labels}{Joint judgments on 849 items. Column groups indicate GPT-6.2 Astra decisions and subcolumns indicate GPT-6.3 Astra decisions. The ranges below hold shared passes and failures fixed and vary all other items independently from 0 to 100.}
\small
\begin{tabular*}{\linewidth}{@{\extracolsep{\fill}}lrrrrrrrrrr@{}}
\toprule
&&\multicolumn{3}{c}{Pass}&\multicolumn{3}{c}{Fail}&\multicolumn{3}{c}{Unresolved}\\
\cmidrule(lr){3-5}\cmidrule(lr){6-8}\cmidrule(l){9-11}
Input&Items&Pass&Fail&Unres.&Pass&Fail&Unres.&Pass&Fail&Unres.\\
\midrule
Direct & 283 & 136 & 2 & 1 & 4 & 122 & 3 & 0 & 2 & 13\\
Untextured & 283 & 204 & 5 & 2 & 4 & 48 & 2 & 2 & 2 & 14\\
Textured & 283 & 205 & 5 & 4 & 1 & 48 & 3 & 0 & 1 & 16\\
\midrule
All & 849 & 545 & 12 & 7 & 9 & 218 & 8 & 2 & 5 & 43\\
\bottomrule
\end{tabular*}
\par\smallskip
\begin{tabular*}{\linewidth}{@{\extracolsep{\fill}}lrrr@{}}
\toprule
Input or contrast & GPT-6.2 Astra & GPT-6.3 Astra & Conditional range\\
\midrule
Untextured $-$ Direct & $+28.68$ & $+28.07$ & $[17.69, 38.24]$\\
Textured $-$ Direct & $+31.05$ & $+28.73$ & $[19.07, 40.00]$\\
Textured $-$ Untextured & $+2.37$ & $+0.66$ & $[-9.87, 13.00]$\\
\bottomrule
\end{tabular*}
\end{cwblock}

\paragraph{Agreement within a model family.}
The two versions agree on 94.9\% of items $[93.3,96.5]$, with Cohen's $\kappa=0.895$ $[0.863,0.925]$. Each identifies 235 failures, including 218 in common (symmetric agreement 92.8\%). Assigning unresolved GPT-6.3 Astra items against guidance leaves gains of 21.52 and 21.24 points for untextured and textured guides.

\subsection{Score bounds under shared judgments}\label{app:bounds}
Fixing 545 shared passes and 218 shared failures gives lower and upper scores $L$ and $H$. With the opening at half weight, $L$ credits only shared passes and $H$ credits all items except shared failures. The means of $L_A-H_B$ and $H_A-L_B$ bound $A-B$ (\cref{tab:task-labels}). The lower endpoint for untextured guidance relative to Direct is 17.69 points $[9.45,25.95]$.

\paragraph{Scope of the comparison.} These bounds concern the full Task rubric. A targeted question can cover just one part of a compound item. In the exploratory sample in \cref{app:second}, mapping the event labels from GPT-6.3 Astra to Task outcomes reproduces 45 of 60 full-rubric judgments. For the intervention videos, human and automated evaluators answer the same targeted question (\cref{app:human-events}).

\Needspace{10\baselineskip}
\section{Guide fidelity, event control and visual diagnostics}\label{app:fidelity}

\paragraph{Reference guides.}
GPT-6.2 Astra evaluated the 490 videos generated with untextured reference guides. Across 194 commercial pairs, the mean Task change with texture is $+0.20$ points $[-2.14,2.74]$ under matched evaluation conditions and $-0.41$ $[-2.53,1.71]$ using the original assessments of untextured inputs. Each generator receives equal weight after averaging over its matched settings. The reference renderings can differ in geometry as well as materials.

\begin{cwblock}{tab:author-counts}{Fidelity to reference guides. Of 246 content checks, 244 or 245 apply per generator. Of 222 candidate transitions in the guides, 176 have identifiable timestamps, seven are absent, and 39 are unclear. Timing counts in each row cover the same 176 transitions.}
\small
\begin{tabular*}{\linewidth}{@{\extracolsep{\fill}}lrr@{}}
\toprule
Generator &Content pass / fail / unclear &Timing early / within / late / absent / unclear\\
\midrule
Kling v4 & 221/5/19 & 10/131/22/2/11 \\
Seedance 2.5 & 218/6/20 & 7/122/32/4/11 \\
Wan 3.0 & 210/13/22 & 19/117/21/5/14 \\
MiniMax H3 & 183/42/20 & 22/39/98/7/10 \\
SolarRenderer & 229/0/16 & 10/134/26/1/5 \\
Invoker-Render & 209/14/22 & 12/127/13/14/10 \\
Cosmos 3 Super & 214/15/15 & 10/132/15/12/7 \\
LynnReal-Omni & 200/25/19 & 24/61/84/2/5 \\
Matrix-Game 4.0 & 140/62/43 & 9/77/25/44/21 \\
StreamRender-H3 & 156/59/30 & 48/66/36/18/8 \\
\bottomrule
\end{tabular*}
\end{cwblock}

\paragraph{Content.}
For each segment, the evaluator checks object presence or relations and event order or direction. Failure in either dimension establishes segment failure, even if the other is uncertain. Both dimensions must pass for segment success. At the item level, different outcomes across segments yield an unresolved judgment, including a mixture of passing and failing segments. Reference-guide content scores pool applicable checks with half credit for unresolved items. Agent-guide results report confirmed item passes and the fraction of videos passing all applicable items.

\paragraph{Locating a transition.}
Independent assessment of the guide and video uses consecutive $4\times4$ grids of native frames with zero-based indices. The timestamp is the first frame satisfying the event anchor, with the preceding frame and one or two subsequent frames establishing onset and persistence. In \cref{fig:design}, the anchor is a sustained signal change from standby on the second approach, excluding glare. A clear view without the event establishes absence. Occlusion or an ambiguous transition yields an unresolved judgment.

\paragraph{Two timing denominators.}
For guide frame $g$ at 24\,Hz and video frame $f$ at $r$\,Hz, a match on a 120\,Hz clock requires $|120f/r-5g|\leq10$ ticks ($1/12$\,s). \emph{Timing} covers all 176 transitions located in reference guides. A match receives one, an unclear video transition receives half, and other outcomes receive zero. For MiniMax H3 this gives $(39+10/2)/176=25.0\%$. \emph{Sync} conditions on transitions located in both streams, yielding $39/(22+39+98)=24.5\%$. Timings for adapted guides are analyzed separately.

\paragraph{Weighting.}
Because faithful reproduction can preserve an upstream error, the weighted Overall score applies only to fixed untextured reference guidance. Each scene resample recomputes mean Task, both pooled fidelity fractions, and mean $Q$.

\begin{cwblock}{tab:shared-guides}{Reference-guide comparisons on the identical-file subset and the full sample. All ten generators receive identical source files in 33 settings before preprocessing. Kling receives resized inputs in the other 16. Both columns of results use the same quality scales. Bold and underline mark the two highest distinct scores per metric.}
\small
\begin{tabular*}{\linewidth}{@{\extracolsep{\fill}}l*{6}{r}@{}}
\toprule
& \multicolumn{4}{c}{Identical guide files (33 settings)} & \multicolumn{2}{c}{Full panel (49 settings)}\\
\cmidrule(lr){2-5}\cmidrule(l){6-7}
Generator & Task & $F$ & $Q$ & Overall & Task & Overall\\
\midrule
Kling v4 & \underline{91.35} & \underline{85.45} & 72.99 & \underline{88.33} & \underline{91.27} & \underline{88.23} \\
Seedance 2.5 & 89.72 & 81.48 & 69.83 & 86.08 & 90.01 & 86.42 \\
Wan 3.0 & 87.53 & 78.81 & \underline{73.36} & 84.37 & 88.60 & 85.28 \\
MiniMax H3 & 74.46 & 51.87 & 72.41 & 69.74 & 74.86 & 69.86 \\
\cwgroupdivider
SolarRenderer & \textbf{91.86} & \textbf{87.89} & 73.13 & \textbf{89.19} & \textbf{92.25} & \textbf{89.20} \\
Invoker-Render & 80.84 & 81.39 & 72.74 & 80.14 & 82.29 & 81.22 \\
Cosmos 3 Super & 78.44 & 81.86 & 73.22 & 78.60 & 79.68 & 79.74 \\
LynnReal-Omni & 78.30 & 61.27 & \textbf{75.01} & 74.56 & 77.09 & 73.59 \\
Matrix-Game 4.0 & 55.91 & 53.93 & 70.32 & 56.95 & 59.13 & 59.85 \\
StreamRender-H3 & 54.28 & 50.78 & 71.70 & 55.32 & 58.32 & 58.79 \\
\bottomrule
\end{tabular*}
\end{cwblock}

\paragraph{Sensitivity to sample composition and weights.}
The SolarRenderer minus Kling difference in Overall is 0.86 points on shared files and 0.98 on all settings. Both resizing and scene composition vary between these samples. On the full sample the observed ordering is unchanged for fidelity weights from 0 to 50\% and quality weights from 0 to 10\%, with the remaining weight assigned to Task. This follows from the linearity of pairwise score differences and their consistent signs at the four corners of the weight range.

\subsection{Fidelity to agent-generated guides}
\begin{cwblock}{tab:agent-fidelity}{Content and timing relative to each program's actual guide (421 programs). $N$ counts applicable items. Obj.\ and Ord.\ are marginal pass percentages. Joint requires both dimensions and Video requires all applicable items. Of $G$ transitions located in the guide, $B$ are also located in the video. Missing timestamps reduce coverage. Only the $B$ matched observations enter mean and median absolute errors (ms) and Sync (\% within $1/12$\,s).}
\begin{tabular*}{\linewidth}{@{\extracolsep{\fill}}llrrrrrrrrrr@{}}
\toprule
Generator&Guide&Videos&$N$&Obj.&Ord.&Joint&Video&$B/G$&Mean&Median&Sync\\
\midrule

Kling v4 & Untextured & 421 & 2,066 & 73.5 & 86.4 & 70.8 & 30.2 & 1384/1528 & 145.0 & 41.7 & 70.5 \\
 & Textured & 421 & 2,090 & 75.2 & 87.9 & 72.3 & 31.4 & 1441/1575 & 146.0 & 41.7 & 72.4 \\
Seedance 2.5 & Untextured & 421 & 2,070 & 79.8 & 89.5 & 77.1 & 38.5 & 1397/1528 & 233.5 & 83.3 & 58.9 \\
 & Textured & 421 & 2,089 & 74.2 & 86.3 & 71.0 & 28.7 & 1414/1575 & 296.6 & 83.3 & 52.2 \\
Wan 3.0 & Untextured & 421 & 2,070 & 82.5 & 88.6 & 80.0 & 49.6 & 1375/1528 & 180.2 & 50.0 & 66.5 \\
 & Textured & 421 & 2,090 & 79.0 & 86.6 & 76.0 & 40.6 & 1405/1575 & 148.9 & 50.0 & 69.6 \\
MiniMax H3 & Untextured & 421 & 2,073 & 68.4 & 78.8 & 64.4 & 26.4 & 1347/1528 & 615.7 & 375.0 & 22.6 \\
 & Textured & 421 & 2,092 & 70.3 & 79.4 & 66.7 & 29.0 & 1410/1575 & 629.6 & 333.3 & 29.4 \\
\bottomrule
\end{tabular*}
\end{cwblock}
For untextured guides, 73.1\% of 8,279 applicable items pass both content dimensions and 36.2\% of 1,684 videos pass all items. For textured guides the corresponding rates are 71.5\% of 8,361 and 32.4\% of 1,684. Video timestamps are available for 5,503 of 6,112 transitions in untextured guides and 5,670 of 6,300 in textured guides.

\begin{cwblock}{tab:quality}{Technical measurements for the settings in \cref{tab:gain}. We average agents within settings and weight settings equally. P90 is the mean of the within-video BRISQUE 90th percentiles. Block measures blockiness and is excluded from $D$. Resid.\ denotes motion-compensated residual. Still and flow coverage are percentages.}
\begin{tabular*}{\linewidth}{@{\extracolsep{\fill}}llrrrrrrrr@{}}
\toprule
Generator&Input&Videos&BRISQUE&P90&Blur&Block&Resid.&Still&Coverage\\
\midrule

Kling v4 & Direct & 49 & 37.146 & 41.104 & 5.620 & 1.994 & 0.286 & 5.167 & 97.543 \\
 & Untextured & 421 & 38.133 & 41.654 & 5.492 & 2.054 & 0.368 & 16.032 & 97.032 \\
 & Textured & 421 & 37.900 & 41.359 & 5.452 & 2.063 & 0.364 & 16.940 & 96.975 \\
Seedance 2.5 & Direct & 49 & 35.577 & 39.046 & 6.195 & 1.463 & 0.339 & 2.489 & 97.148 \\
 & Untextured & 421 & 35.360 & 39.295 & 6.196 & 1.481 & 0.296 & 4.702 & 97.160 \\
 & Textured & 421 & 35.513 & 39.368 & 6.136 & 1.492 & 0.287 & 7.103 & 97.075 \\
Wan 3.0 & Direct & 49 & 36.734 & 40.157 & 5.603 & 1.371 & 0.354 & 0.000 & 97.756 \\
 & Untextured & 421 & 34.352 & 38.231 & 5.588 & 1.357 & 0.203 & 0.000 & 97.618 \\
 & Textured & 421 & 35.787 & 39.888 & 5.483 & 1.441 & 0.253 & 0.000 & 97.246 \\
MiniMax H3 & Direct & 49 & 36.633 & 40.694 & 5.976 & 1.772 & 0.455 & 1.784 & 96.481 \\
 & Untextured & 421 & 34.969 & 39.468 & 5.749 & 1.769 & 0.324 & 3.652 & 96.840 \\
 & Textured & 421 & 38.448 & 43.340 & 5.408 & 1.947 & 0.330 & 6.157 & 96.447 \\
\bottomrule
\end{tabular*}
\end{cwblock}

Requested pauses increase still time, and smoothing can reduce residuals. \Cref{tab:quality} therefore reports raw measurements for agent-guided and Direct videos. The delivery analysis in \cref{app:delivery} uses untextured reference guidance. In all guided comparisons, fidelity refers to the generator's actual input. A separate UE recording plays no role in the fidelity score.

\subsection{Visual quality on the original videos}\label{app:visual-quality}
\paragraph{Six measurements per video.}
For each video generated with an untextured reference guide (\cref{tab:author}), we compute the mean frame prediction $M$ from MUSIQ-SPAQ and the technical and aesthetic predictions $T$ and $A$ from DOVER++ (\cref{app:visual-summary}). Three additional measurements capture BRISQUE $B$, blur $L$, and motion-compensated residual $R$ at the source resolution and frame rate. All six use the same evaluation window. The last three respond to compression, smoothing, and motion even when the depicted events stay the same.

\begin{cwblock}{tab:quality-raw}{Raw measurements in original units. Each generator row averages 49 settings. Arrows show the favorable direction. The median and IQR use all 490 videos before averaging by generator.}
\small
\begin{tabular*}{\linewidth}{@{\extracolsep{\fill}}l*{6}{r}@{}}
\toprule
& \multicolumn{1}{c}{MUSIQ-SPAQ} & \multicolumn{2}{c}{DOVER++} & \multicolumn{3}{c}{Technical measurements}\\
\cmidrule(lr){2-2}\cmidrule(lr){3-4}\cmidrule(l){5-7}
Generator & $M\uparrow$ & Tech.\ $T\uparrow$ & Aesth.\ $A\uparrow$ & BRISQUE $B\downarrow$ & Blur $L\downarrow$ & Residual $R\downarrow$\\
\midrule
Kling v4 & 69.95 & $-$0.02371 & 0.03663 & 38.25 & 5.506 & 0.3995 \\
Seedance 2.5 & 64.85 & $-$0.03557 & 0.03002 & 34.70 & 6.130 & 0.2875 \\
Wan 3.0 & 70.14 & $-$0.02580 & 0.03717 & 32.27 & 5.513 & 0.2533 \\
MiniMax H3 & 69.98 & $-$0.03431 & 0.03249 & 33.48 & 5.682 & 0.3734 \\
\cwgroupdivider
SolarRenderer & 71.92 & $-$0.03368 & 0.03660 & 32.09 & 5.459 & 0.6004 \\
Invoker-Render & 70.79 & $-$0.03185 & 0.03590 & 35.17 & 5.819 & 0.5071 \\
Cosmos 3 Super & 69.97 & $-$0.02345 & 0.03671 & 30.21 & 5.541 & 0.5145 \\
LynnReal-Omni & 74.99 & $-$0.02438 & 0.04132 & 34.79 & 4.789 & 0.9810 \\
Matrix-Game 4.0 & 65.96 & $-$0.03827 & 0.03167 & 32.56 & 5.678 & 0.5750 \\
StreamRender-H3 & 69.04 & $-$0.03706 & 0.03245 & 35.40 & 5.838 & 0.4051 \\
\midrule
Median & 72.31274 & $-$0.0284917 & 0.0349424 & 35.12030 & 5.618950 & 0.19318950 \\
IQR & 9.40172 & 0.0219227 & 0.0144502 & 12.83888 & 1.211975 & 0.47495375 \\
\bottomrule
\end{tabular*}
\end{cwblock}

\paragraph{Fixed scales.}
For each measurement $x_j$, let $m_j$ and $r_j$ be its median and interquartile range (IQR) over the 490 videos. We keep $M$ in its original units and map the other five measurements to its scale. With $d_j=+1$ for $T,A$ and $-1$ for $B,L,R$, we compute
\[
 S_j=m_M+r_M\tanh\!\left(d_j\,\frac{x_j-m_j}{r_j}\right),\qquad
 Q_{\rm video}=0.40M+0.20S_T+0.20S_A+\frac{0.20}{3}(S_B+S_L+S_R).
\]
The visual quality score $Q$ averages $Q_{\rm video}$ equally over settings. The bounded transform limits the influence of extreme values. The prespecified weights allocate 40\% each to frame and video predictors and 20\% to technical measurements. The resulting automated index is distinct from a viewer-calibrated preference score.

\begin{cwblock}{tab:visual-components}{Components of $Q$ in \cref{tab:author}, averaged after transformation. Bold and underline mark the two highest distinct means across groups. Intervals resample 48 scenes with fixed reference statistics.}
\begin{tabular*}{\linewidth}{@{\extracolsep{\fill}}l*{8}{r}@{}}
\toprule
& \multicolumn{1}{c}{Frame (40\%)} & \multicolumn{2}{c}{Video (40\%)} & \multicolumn{3}{c}{Technical measures (20\%)} & \multicolumn{2}{c}{Visual quality}\\
\cmidrule(lr){2-2}\cmidrule(lr){3-4}\cmidrule(lr){5-7}\cmidrule(l){8-9}
Generator & $M$ & $S_T$ & $S_A$ & $S_B$ & $S_L$ & $S_R$ & \textbf{$Q$} & 95\% CI\\
\midrule
Kling v4 & 69.95 & \underline{73.96} & 73.14 & 70.55 & 73.16 & 71.16 & 71.73 & $[70.51,72.83]$ \\
Seedance 2.5 & 64.85 & 70.38 & 69.85 & 72.26 & 69.58 & \underline{71.96} & 68.24 & $[66.81,69.56]$ \\
Wan 3.0 & 70.14 & 73.31 & \underline{73.31} & \underline{73.67} & 72.86 & \textbf{72.24} & 71.97 & $[70.87,72.96]$ \\
MiniMax H3 & 69.98 & 70.83 & 71.08 & 73.10 & 71.87 & 71.36 & 70.79 & $[69.63,71.87]$ \\
\cwgroupdivider
SolarRenderer & \underline{71.92} & 70.89 & 72.86 & 73.62 & \underline{73.21} & 70.12 & \underline{71.98} & $[71.04,72.90]$ \\
Invoker-Render & 70.79 & 71.51 & 72.64 & 72.07 & 71.41 & 70.25 & 71.39 & $[70.31,72.44]$ \\
Cosmos 3 Super & 69.97 & \textbf{73.98} & 73.07 & \textbf{74.34} & 72.70 & 70.38 & 71.89 & $[70.71,73.02]$ \\
LynnReal-Omni & \textbf{74.99} & 73.79 & \textbf{75.38} & 72.31 & \textbf{76.93} & 68.40 & \textbf{74.34} & $[73.70,74.95]$ \\
Matrix-Game 4.0 & 65.96 & 69.98 & 70.87 & 73.54 & 72.16 & 69.36 & 68.89 & $[67.49,70.33]$ \\
StreamRender-H3 & 69.04 & 70.18 & 71.05 & 71.73 & 71.04 & 70.79 & 70.10 & $[68.90,71.25]$ \\
\bottomrule
\end{tabular*}
\end{cwblock}

Paired differences computed before rounding are $2.35$ points $[1.64,3.11]$ for LynnReal-Omni relative to SolarRenderer and $0.02$ $[-0.53,0.52]$ for SolarRenderer relative to Wan.

\paragraph{Dependence on the reference set.}
Freezing the reference medians and interquartile ranges for new generators, subsets, and bootstrap samples keeps each existing score invariant to later changes in the comparison set. Re-estimating the initial scales after excluding each generator in turn changes any of the ten means by at most 0.23 points.
\subsection{Sensitivity of technical measurements to video delivery}\label{app:delivery}
The delivery diagnostic $D$ measures pairwise performance within each setting. We encode the 490 videos from untextured reference guides at 1 and 2\,Mbps (two-pass H.264, $768\times432$, 24\,Hz). For BRISQUE~\citep{mittal2012brisque}, blur, and motion-compensated residual, the fraction of the nine other videos with a higher value gives the pairwise score, with half credit for ties. $D$ averages these scores across metrics and bitrates. The choice of metrics follows the compression analysis in \cref{app:compression}. Only the original measurements enter $Q$.

\begin{cwblock}{tab:delivery-components}{Delivery win rates averaged over 1 and 2\,Mbps. Change is delivered minus native $D$ in percentage points. Bold and underline mark the two highest distinct scores. Win rates have zero weight in $Q$ and Overall.}
\small
\begin{tabular*}{\linewidth}{@{\extracolsep{\fill}}l*{6}{r}@{}}
\toprule
&\multicolumn{3}{c}{Delivery win rates (\%)}&\multicolumn{3}{c}{Technical mean $D$}\\
\cmidrule(lr){2-4}\cmidrule(l){5-7}
Generator & BRISQUE & Blur & Residual & Delivery & Native & Change\\
\midrule
Kling v4 & \underline{68.25} & 62.47 & 66.44 & \underline{65.72} & 50.42 & $+15.31$ \\
Seedance 2.5 & 46.15 & 17.57 & \textbf{85.83} & 49.85 & 46.18 & $+3.67$ \\
Wan 3.0 & \textbf{82.20} & 49.55 & \underline{75.51} & \textbf{69.09} & \textbf{69.61} & $-0.53$ \\
MiniMax H3 & 51.36 & 46.71 & 73.47 & 57.18 & \underline{56.92} & $+0.26$ \\
\cwgroupdivider
SolarRenderer & 37.76 & \underline{82.43} & 36.05 & 52.08 & 53.82 & $-1.74$ \\
Invoker-Render & 36.39 & 45.35 & 35.03 & 38.93 & 36.13 & $+2.80$ \\
Cosmos 3 Super & 56.12 & 44.90 & 46.26 & 49.09 & 54.20 & $-5.10$ \\
LynnReal-Omni & 61.45 & \textbf{98.53} & 8.96 & 56.31 & 49.36 & $+6.95$ \\
Matrix-Game 4.0 & 29.59 & 26.98 & 25.85 & 27.48 & 45.05 & $-17.57$ \\
StreamRender-H3 & 30.73 & 25.51 & 46.60 & 34.28 & 38.32 & $-4.04$ \\
\bottomrule
\end{tabular*}
\end{cwblock}

Doubling the bitrate reduces blur in 440 videos and increases residuals in 448. At both rates, LynnReal-Omni exhibits less blur and a larger residual than Seedance in every setting. Delivery also changes resolution and sampling. Replacing the native technical measurements in $Q$ with their delivery counterparts shifts generator means by at most 0.31 points averaged over rates, with at most 0.14 points between rates. \Cref{app:visual-summary} examines learned predictors separately.
\subsection{Sensitivity to compression}\label{app:compression}
This analysis varies delivery bitrate for all ten videos per setting. A separate upstream compression test re-encodes 196 original Kling, Seedance, Wan, and LynnReal-Omni videos at 2 and 6\,Mbps at native resolution and frame rate before delivery. Each perturbation changes one file, with all ten videos rescored and results averaged over delivery rates.

\begin{cwblock}{tab:compression}{Sensitivity to higher bitrate. A flip is a change in which video scores higher. Flip rates exclude pairs tied at either rate. Score changes include every video and use higher minus lower bitrate in points. Intervals use 10,000 paired resamples of 48 scenes.}
\small
\begin{tabular*}{\linewidth}{@{\extracolsep{\fill}}lrrrrr@{}}
\toprule
& \multicolumn{2}{c}{Delivery (1 vs.\ 2 Mbps)} & \multicolumn{3}{c}{Upstream (2 vs.\ 6 Mbps)} \\
\cmidrule(lr){2-3}\cmidrule(lr){4-6}
Measure & Flips (\%) & Mean $|\Delta|$ & Flips (\%) & Mean $|\Delta|$ & Mean $\Delta$ [95\% CI] \\
\midrule
BRISQUE & 10.43 & 8.80 & 5.03 & 7.26 & $+6.63 \, [4.58, 8.94]$ \\
Blur & 0.95 & 0.95 & 1.90 & 2.51 & $+2.51 \, [1.36, 3.93]$ \\
Block & 23.16 & 18.75 & 8.65 & 11.01 & $+9.93 \, [8.15, 11.72]$ \\
Residual & 0.77 & 0.77 & 1.09 & 1.56 & $-1.56 \, [-2.13, -1.05]$ \\
\midrule
All four & 9.94 & 5.32 & 7.89 & 4.71 & $+4.38 \, [3.47, 5.41]$ \\
Three ($D$) & 4.72 & 3.25 & 5.03 & 3.17 & $+2.53 \, [1.59, 3.60]$ \\
Blur + Residual & 0.30 & 0.86 & 0.88 & 1.64 & $+0.47 \, [-0.10, 1.12]$ \\
\bottomrule
\end{tabular*}
\end{cwblock}
Removing blockiness reduces the delivery flip rate by 5.22 percentage points $[2.93,7.53]$ and the upstream rate by 2.86 $[1.20,4.42]$. Among 1,854 delivery pairs untied under both scores, reversals fall from 157 to 73. Higher upstream bitrate still raises $D$ by 2.53 points.

Blur and residual changes partly offset each other. Their upstream mean changes by 0.47 points with a mean absolute change of 1.64. The estimated Wan minus Kling difference changes sign when BRISQUE is included, from $-1.93$ points $[-8.56,4.90]$ to $+3.36$ $[-1.63,8.45]$. Both intervals span zero. The delivery diagnostic is separate from Task, fidelity, and Overall.
\subsection{Effects of spatial and temporal resampling}\label{app:quality-controls}
\newcommand{\cwScaleEffect}{$5.79\,[4.75,6.96]$}
\newcommand{\cwOneEffect}{$-0.05\,[-0.46,0.36]$}
\newcommand{\cwTwoEffect}{$-0.16\,[-0.44,0.13]$}
A post hoc analysis compares 147 videos generated by Seedance, Kling, and Wan under untextured reference guidance ($1280\times720$, 49 settings in 48 scenes). The three systems received identical guide files on 33 settings. Kling received resized guides on the remaining 16.

\begin{cwblock}{tab:resize-controls}{Mean raw measurements for Seedance (S), Kling (K) and Wan (W). Lower is better. The count columns give the number of settings out of 49 in which the first system has the lower value. Each delivery encode starts from the original.}
\small
\begin{tabular*}{\linewidth}{@{\extracolsep{\fill}}lrrrrrrrr@{}}
\toprule
&\multicolumn{4}{c}{BRISQUE $\downarrow$}&\multicolumn{4}{c}{Motion-compensated residual $\downarrow$}\\
\cmidrule(lr){2-5}\cmidrule(lr){6-9}
Processing & S & K & W & $S<K$ & S & K & W & $S<W$\\
\midrule
Original & 34.70 & 38.25 & 32.27 & 40 & 0.287 & 0.400 & 0.253 & 19 \\
Resize only & 33.64 & 31.41 & 29.63 & 10 & 0.256 & 0.355 & 0.218 & 18 \\
Resize and 24 fps & 33.64 & 31.41 & 29.63 & 10 & 0.256 & 0.355 & 0.287 & 36 \\
Delivery at 1 Mbps & 34.16 & 31.98 & 31.06 & 7 & 0.240 & 0.336 & 0.266 & 35 \\
Delivery at 2 Mbps & 32.72 & 30.64 & 28.80 & 8 & 0.245 & 0.344 & 0.272 & 35 \\
\bottomrule
\end{tabular*}
\end{cwblock}

\paragraph{Spatial resampling.}
Area resizing to $768\times432$ at the original 24\,Hz and with unchanged color metadata reverses the Seedance minus Kling BRISQUE difference from $-3.56$ to $+2.23$ before further lossy compression. The change is \cwScaleEffect{} (paired 95\% scene interval). Thirty comparisons reverse in the same direction. H.264 adds \cwOneEffect{} at 1 Mbps and \cwTwoEffect{} at 2 Mbps. On the 33 settings with identical guides, the number with lower BRISQUE for Seedance falls from 26 to five after resizing alone.

\paragraph{Temporal resampling.}
Converting Wan from 30 to 24\,Hz changes which adjacent frames the residual compares. At fixed resolution, Seedance has lower residual than Wan in 18 settings before this change and 36 after it (12 and 23 with identical guides), even before lossy compression.

\paragraph{Contributions to the delivery-score difference.}
The Kling minus Seedance difference in $D$ increases from 4.23 points on original files to 15.87 after delivery. Blur, BRISQUE, and residuals contribute $+14.97$, $+7.37$, and $-6.46$ points, respectively (rounded separately). Excluding blur reduces the difference to 1.36 points for Kling relative to Seedance, compared with 12.87 for Wan relative to Seedance.

\paragraph{Agreement with learned measures.}
Each predictor and delivery $D$ give distinct scores on 2,156 of 2,205 within-setting pairs. The order agrees in 1,210 pairs for MUSIQ-SPAQ, 1,315 for DOVER++ technical, and 1,232 for aesthetics. The two highest means differ by 3.07 for MUSIQ-SPAQ (LynnReal-Omni minus SolarRenderer, $[1.83,4.39]$), 0.0041 for aesthetics (LynnReal-Omni minus Wan, $[0.0025,0.0057]$), and 0.027 for the technical predictor scaled by 100 (Cosmos minus Kling, $[-0.181,0.222]$). Each predictor has the same highest-scoring system on the 33 settings with identical guide files.
\subsection{Preprocessing sensitivity of learned visual predictors}\label{app:visual-summary}
\paragraph{Measurements on the original videos.}
For MUSIQ-SPAQ~\citep{ke2021musiq} we resize frames to a 512-pixel long edge following WorldRender~\citep{luo2026worldrender}, preserving aspect ratio to the nearest pixel. We sample nearest the center of each of $\lceil d\rceil$ equal bins in a $d$-second window. Averaging the 4,610 frames within video first gives every setting equal weight.

We report the DOVER++ outputs~\citep{wu2023dover} separately as in HumanCtrl-Bench~\citep{li2026humanctrl}. The technical branch samples three 32-frame clips at stride two, the aesthetic branch 32 frames across the window, using native clocks and a shared seed within settings. A negative technical prediction is a raw output without a pass threshold.

\begin{cwblock}{tab:frame-probe}{MUSIQ-SPAQ on one fixed frame per video. We use the middle sample from each of the 147 videos in \cref{tab:resize-controls}, taking the earlier one for an even count. The last column gives the paired mean difference and its 95\% scene interval. These single-frame means differ from the full-video means in \cref{tab:quality-raw}.}
\small
\begin{tabular*}{\linewidth}{@{\extracolsep{\fill}}lrrrr@{}}
\toprule
Input to predictor & Seedance & Kling & Wan & Seedance minus Kling\\
\midrule
$512\times288$ & 64.11 & 70.29 & 69.42 & $-6.18\,[-8.22,-4.55]$ \\
$1280\times720$ & 56.94 & 63.12 & 62.64 & $-6.18\,[-7.56,-4.70]$ \\
$512\times288$, BT.709 & 64.83 & 70.29 & 69.95 & $-5.46\,[-7.49,-3.86]$ \\
$512\times288$, filter 0 & 64.09 & 70.34 & 69.57 & $-6.25\,[-8.28,-4.62]$ \\
$512\times288$, filter 1 & 69.95 & 74.05 & 74.10 & $-4.10\,[-6.48,-2.30]$ \\
\bottomrule
\end{tabular*}
\end{cwblock}

\paragraph{Resolution and color.}
In a post hoc analysis, switching from $512\times288$ to the native $1280\times720$ lowers the Seedance and Kling means by about seven points each. Their difference changes by only $0.006$ points $[-1.77,1.96]$, compared with the BRISQUE reversal in \cref{tab:resize-controls}. Only Kling specifies a BT.709 matrix. Applying it to all three systems narrows the gap by $0.72$ points $[0.51,0.93]$. The intended conversion is unspecified for the untagged sources.

\paragraph{Sharpening the same frames.}
A $5\times5$ unsharp mask applied to luma after resizing changes edge contrast while preserving the sampled actions. Strength zero controls for pixel format conversion along the same filter path. Strength one increases MUSIQ-SPAQ predictions by 5.86 for Seedance, 3.71 for Kling, and 4.53 for Wan. The Seedance gap narrows by $2.15$ points $[1.09,3.19]$ relative to Kling and $1.33$ $[0.19,2.39]$ relative to Wan. These changes quantify predictor sensitivity to sharpening, independent of any assessment of viewer preference.

\begin{cwblock}{tab:video-probe}{DOVER++ sharpening check on 18 videos from three systems across six settings. We sharpen luma at native resolution before model preprocessing, using the same frame indices and sampling seed for each original and its filtered copy.}
\small
\begin{tabular*}{\linewidth}{@{\extracolsep{\fill}}lrrrrrr@{}}
\toprule
&\multicolumn{3}{c}{Technical $\times100$}&\multicolumn{3}{c}{Aesthetic}\\
\cmidrule(lr){2-4}\cmidrule(l){5-7}
Input & Seedance & Kling & Wan & Seedance & Kling & Wan\\
\midrule
Original & $-4.348$ & $-3.313$ & $-3.882$ & 0.02933 & 0.03638 & 0.03305 \\
Sharpened & $-3.918$ & $-3.209$ & $-3.483$ & 0.03549 & 0.04295 & 0.03997 \\
\bottomrule
\end{tabular*}
\end{cwblock}

In the 18-video sharpening experiment, the Kling minus Seedance gap narrows on the scaled technical branch (1.035 to 0.709) and changes little on the aesthetic branch (0.00705 to 0.00746). The full comparison in \cref{tab:quality-raw} uses unsharpened inputs.

\paragraph{Contribution to Overall.} The Kling minus Seedance difference in $Q$ is $3.49$ points $[2.96,4.05]$ before rounding, with 2.04 points from MUSIQ-SPAQ, 1.37 from DOVER++, and 0.07 from technical measures. Visual quality thus accounts for 0.35 of the 1.80 points $[-0.77,4.40]$ separating their Overall scores.
\section{Generator comparisons on common scenes}\label{app:cross}

\paragraph{Changing the source of a guide.}
Let $L_{sg}$ denote the Task score of generator $g$ on scene $s$ with an untextured reference guide minus its mean over nine untextured agent-generated guides. The change in the score of $g$ relative to $h$ is the average of $L_{sh}-L_{sg}$ over 39 scenes. For 19 of 45 pairs, simultaneous intervals for the change exclude zero. Each of these pairs includes Cosmos, SolarRenderer, or Invoker-Render. All six intervals for commercial pairs include zero. The Kling minus SolarRenderer gap changes from $-1.00$ $[-3.67,1.43]$ to $+12.34$ $[7.80,17.04]$ (pointwise 95\% intervals). The reference interval includes zero, so these results establish a change in the gap without identifying a clear winner on reference guides.

\paragraph{Simultaneous intervals.}
Each scene contributes 45 pairwise changes. For contrast $j$, let $\hat\Delta_j$ and $s_j$ be the sample mean and its standard error across scenes. Each of 49,999 whole-scene bootstrap samples (seed 20261219) yields a maximum standardized deviation $\max_j|\hat\Delta_j^*-\hat\Delta_j|/s_j$ using the original standard errors. Its 95th percentile $c$ (3.092 in the main sample) defines approximate simultaneous intervals $\hat\Delta_j\pm c s_j$ within each analysis of untextured guides. The pointwise comparisons in \cref{tab:matched} use 10,000 scene resamples.

\begin{cwblock}{tab:shiftchecks}{Retrospective checks on the change in the Kling minus SolarRenderer gap. The last column counts intervals excluding zero among 45 pairs. The final row uses GPT-6.2 Astra's first Task scores for the same reference-guided videos from the four commercial generators.}
\small
\begin{tabular*}{\linewidth}{@{\extracolsep{\fill}}lrrrr@{}}
\toprule
Analysis & Scenes & Shift & Simultaneous 95\% CI & Pairs\\
\midrule
All scenes &39&$+13.34$&$[4.98,21.70]$&19\\
39 excluding the classroom diagnostic &38&$+12.91$&$[4.42,21.39]$&18\\
39 excluding the racing diagnostic &38&$+13.59$&$[5.05,22.12]$&18\\
39 excluding both diagnostics &37&$+13.15$&$[4.46,21.83]$&18\\
37 excluding short Matrix prompts and reused RGB inputs &33&$+11.98$&$[3.00,20.95]$&16\\
39 excluding Kling resizes &28&$+14.57$&$[4.34,24.80]$&13\\
39 excluding all listed cases, short requests and shared guides &19&$+11.78$&$[-0.50,24.05]$&11\\
19 excluding H3 prompt and padding exceptions &17&$+11.20$&$[-1.29,23.69]$&15\\
All scenes, initial automated Task scores &39&$+14.07$&$[5.45,22.69]$&18\\
\bottomrule
\end{tabular*}
\end{cwblock}

The classroom and racing diagnostics use the Matrix racing preset for Kimi and the reference program, respectively. Further restrictions exclude prompt, preprocessing, and reuse exceptions, changing both sample size and task composition. For the 19- and 17-scene subsets, the simultaneous intervals for the change in the Kling minus SolarRenderer gap both include zero (\cref{tab:shiftchecks}).

\paragraph{Texture sensitivity.}
On 49 settings, texture improves Kling by $2.79$ points $[0.93,4.83]$. The Kling minus Seedance difference in texture gains is $4.64$ points $[0.53,8.75]$ after adjustment for six commercial pairs, versus $4.63$ $[-0.10,9.35]$ on the 39 complete scenes.

\Needspace{10\baselineskip}
\subsection{Agent--generator interactions}
\begin{cwblock}{tab:agent-cross}{Mean automated Task on 39 shared scenes. MiniMax denotes MiniMax H3 and Stream denotes StreamRender-H3 with RGB input. Max.\ change measures the largest absolute shift under leave-one-agent-out analysis. Identical renderings in two cases yield 12 reused outputs across six academic generators.}
\setlength{\tabcolsep}{1.4pt}
\begin{tabular*}{\linewidth}{@{\extracolsep{\fill}}l*{10}{r}@{}}
\toprule
Agent&Kling&Seedance&Wan&MiniMax&Lynn&Cosmos&Invoker&Solar&Matrix&Stream\\
\midrule
\multicolumn{11}{@{}l}{\textbf{Untextured guides}}\\
GPT-6.2 Sol & 91.12 & 88.44 & 87.62 & 75.96 & 74.35 & 74.21 & 79.54 & 92.42 & 57.86 & 52.71 \\
GPT-6.2 Astra & 91.01 & 92.37 & 85.39 & 71.68 & 76.54 & 73.85 & 78.79 & 92.47 & 62.08 & 52.68 \\
GPT-6.1 Sol & 86.79 & 81.63 & 74.68 & 67.10 & 69.41 & 52.83 & 70.73 & 70.90 & 49.41 & 46.36 \\
Opus 5.5 & 88.15 & 86.27 & 84.14 & 72.93 & 75.55 & 68.41 & 69.43 & 86.32 & 52.22 & 50.19 \\
Qwen4-Max & 78.83 & 74.68 & 70.77 & 59.02 & 64.26 & 42.45 & 46.07 & 60.86 & 40.93 & 42.28 \\
MiniMax-M4 & 80.51 & 76.61 & 75.69 & 62.86 & 67.85 & 41.70 & 49.66 & 60.82 & 40.26 & 44.90 \\
Kimi K3.1 Pro & 70.18 & 71.51 & 63.27 & 59.72 & 58.61 & 36.23 & 41.66 & 52.95 & 39.41 & 43.18 \\
GLM-5.4 & 67.40 & 73.06 & 63.70 & 53.33 & 55.60 & 34.26 & 46.04 & 47.58 & 36.03 & 37.76 \\
DeepSeek 1017 & 76.40 & 75.80 & 71.08 & 62.13 & 63.96 & 39.03 & 45.63 & 55.01 & 44.65 & 39.18 \\
\midrule
All nine & 81.15 & 80.04 & 75.15 & 64.97 & 67.35 & 51.44 & 58.62 & 68.82 & 46.98 & 45.47 \\
Without Opus & 80.28 & 79.26 & 74.02 & 63.98 & 66.32 & 49.32 & 57.26 & 66.63 & 46.33 & 44.88 \\
Max.\ change & 1.72 & 1.54 & 1.56 & 1.45 & 1.47 & 2.85 & 2.62 & 2.96 & 1.89 & 0.96 \\
\midrule
\multicolumn{11}{@{}l}{\textbf{Textured guides}}\\
GPT-6.2 Sol & 90.80 & 82.70 & 83.95 & 69.97 & 71.97 & 76.80 & 82.09 & 87.41 & 62.47 & 48.36 \\
GPT-6.2 Astra & 93.13 & 85.13 & 82.40 & 72.15 & 71.37 & 72.14 & 80.84 & 91.08 & 64.83 & 45.54 \\
GPT-6.1 Sol & 88.28 & 79.51 & 75.02 & 71.16 & 71.95 & 60.11 & 66.54 & 69.92 & 49.19 & 39.78 \\
Opus 5.5 & 90.09 & 84.77 & 84.62 & 70.89 & 71.13 & 67.62 & 74.32 & 85.33 & 55.04 & 43.68 \\
Qwen4-Max & 85.50 & 76.31 & 76.40 & 54.80 & 62.02 & 45.50 & 54.07 & 62.06 & 42.20 & 40.21 \\
MiniMax-M4 & 83.77 & 82.62 & 80.33 & 69.79 & 69.91 & 47.97 & 57.27 & 61.07 & 41.84 & 38.14 \\
Kimi K3.1 Pro & 76.93 & 66.15 & 66.67 & 58.96 & 55.65 & 37.73 & 40.64 & 52.66 & 37.60 & 38.09 \\
GLM-5.4 & 68.61 & 71.93 & 70.44 & 57.41 & 57.03 & 36.67 & 40.64 & 49.28 & 35.77 & 37.28 \\
DeepSeek 1017 & 79.40 & 75.72 & 70.00 & 68.16 & 59.73 & 43.59 & 46.81 & 52.02 & 41.94 & 38.25 \\
\midrule
All nine & 84.06 & 78.32 & 76.65 & 65.92 & 65.64 & 54.24 & 60.36 & 67.87 & 47.88 & 41.04 \\
Without Opus & 83.30 & 77.51 & 75.65 & 65.30 & 64.95 & 52.56 & 58.61 & 65.69 & 46.98 & 40.71 \\
Max.\ change & 1.93 & 1.52 & 1.25 & 1.39 & 1.25 & 2.82 & 2.72 & 2.90 & 2.12 & 0.92 \\
\bottomrule
\end{tabular*}
\end{cwblock}
\Cref{tab:agent-cross} reports each agent and generator combination. GLM produces identical untextured and textured guides for the flowerpot task, as does Qwen for the lighting task. The four commercial generators provide separate videos for these conditions. With reuse in the academic comparison, $39\times9\times2\times10$ conditions correspond to 7,008 distinct videos.

\begin{cwblock}{tab:agent-effects}{RMS effects in points with approximate pointwise 95\% intervals. The middle block excludes the sign rotation scene. The five-generator subset comprises Kling v4, Seedance 2.5, Wan 3.0, MiniMax H3, and LynnReal-Omni. $U$ estimates squared interaction in points squared. Holm adjustment applies to the two rendering tests within each block.}
\setlength{\tabcolsep}{1.3pt}
\begin{tabular*}{\linewidth}{@{\extracolsep{\fill}}llrrrrrr@{}}
\toprule
Gen./scenes & Guide & Agent & Generator & Interaction & $U$ & $p$ & Holm $p$\\
\midrule
10 / 39 & Untextured & $9.57\;[7.40,11.74]$ & $12.37\;[9.64,15.11]$ & $4.49\;[1.56,7.43]$ & $14.65$ & $<0.001$ & $<0.001$ \\
 & Textured & $8.64\;[6.73,10.55]$ & $12.98\;[10.06,15.89]$ & $5.12\;[2.17,8.08]$ & $20.54$ & $<0.001$ & $<0.001$ \\
\midrule
10 / 38 & Untextured & $9.56\;[7.36,11.77]$ & $12.32\;[9.52,15.12]$ & $4.41\;[1.42,7.40]$ & $13.69$ & $<0.001$ & $<0.001$ \\
 & Textured & $8.60\;[6.66,10.54]$ & $12.93\;[9.96,15.90]$ & $5.10\;[2.08,8.13]$ & $20.11$ & $<0.001$ & $<0.001$ \\
\midrule
5 / 39 & Untextured & $7.39\;[4.79,10.00]$ & $6.55\;[4.36,8.74]$ & $1.72\;[0.00,4.56]$ & $-1.79$ & $0.940$ & $0.940$ \\
 & Textured & $6.01\;[3.66,8.37]$ & $7.24\;[4.63,9.85]$ & $2.58\;[0.00,5.45]$ & $1.78$ & $0.085$ & $0.170$ \\
\bottomrule
\end{tabular*}
\end{cwblock}
For a given scene and rendering, the interaction residual is $R_{ag}=Y_{ag}-Y_{a\cdot}-Y_{\cdot g}+Y_{\cdot\cdot}$. We average each component over scenes and compute its root mean square (RMS) across cells. The interval radius is the 95th percentile of bootstrap RMS changes over 49,999 scene draws, with the lower limit truncated at zero. The test uses centered scene residuals and 49,999 random sign draws, with each scene's sign shared across cells and renderings. Both procedures scale deviations by $\sqrt{n/(n-1)}$. Averaging products of the same residual across distinct scenes and then cells yields $U$, which can be negative in finite samples. Uniformly assigning zero or full credit to unresolved items gives interaction RMS values of 4.59 or 4.53 for untextured inputs and 5.01 or 5.35 for textured inputs.
\Needspace{7\baselineskip}
\subsection{Agreement across generators on coding agent rankings}
\label{app:agent-transfer}
For each generator and rendering, we rank nine coding agents by mean Task over the 39 shared scenes. Kendall's coefficient of concordance uses average ranks with tie correction and joint resampling of scenes (10,000 draws). Concordance is $0.920$ $[0.785,0.921]$ for untextured guides and $0.873$ $[0.652,0.874]$ for textured guides (paired change $-0.046$ $[-0.201,0.009]$ before rounding). Agreement on the ordering of agents can coexist with substantial variation in the magnitude of their effects.

\begin{center}
\begin{minipage}{\linewidth}
\centering
\includegraphics[width=\linewidth]{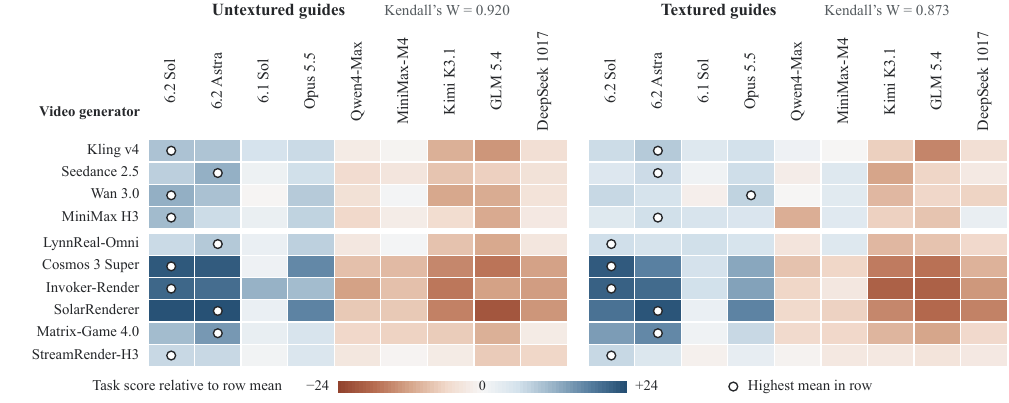}
\captionof{figure}{\textbf{Relative Task performance by guide source.} Each cell gives the difference from the generator's row mean for the same rendering condition. Circles mark row maxima. Row centering retains source effects shared across generators. The interaction analysis in \cref{tab:agent-effects} removes those effects.}
\label{fig:agent-transfer}
\end{minipage}
\end{center}

\begin{cwblock}{tab:rank-transfer}{Association between construction scores and downstream Task performance. Spearman's $\rho$ compares ranks of nine agents by Task on 39 scenes and by construction on 49 settings, assigning zero to unavailable programs in the composite. Tests enumerate all $9!$ label permutations with Holm correction over 20 two-sided comparisons. Range denotes the difference between the highest and lowest observed means. Each final column gives GPT-6.2 Astra minus GLM-5.4 with a pointwise 95\% scene interval.}
\begin{tabular*}{\linewidth}{@{\extracolsep{\fill}}l*{8}{r}@{}}
\toprule
& \multicolumn{4}{c}{Untextured guides} & \multicolumn{4}{c}{Textured guides}\\
\cmidrule(lr){2-5}\cmidrule(l){6-9}
Generator & $\rho$ & $p_{\rm adj}$ & Range & Astra$-$GLM [95\% CI] & $\rho$ & $p_{\rm adj}$ & Range & Astra$-$GLM [95\% CI]\\
\midrule
Kling v4 & $0.92$ & $0.022$ & 23.7 & $+23.6\,[15.8,31.2]$ & $0.92$ & $0.022$ & 24.5 & $+24.5\,[16.8,32.5]$ \\
Seedance 2.5 & $0.82$ & $0.075$ & 20.9 & $+19.3\,[11.6,27.4]$ & $0.78$ & $0.086$ & 19.0 & $+13.2\,[5.7,20.7]$ \\
Wan 3.0 & $0.78$ & $0.086$ & 24.4 & $+21.7\,[12.6,31.0]$ & $0.75$ & $0.086$ & 18.0 & $+12.0\,[3.6,20.8]$ \\
MiniMax H3 & $0.78$ & $0.086$ & 22.6 & $+18.3\,[8.4,28.9]$ & $0.68$ & $0.086$ & 17.4 & $+14.7\,[5.2,24.7]$ \\
\midrule
LynnReal-Omni & $0.85$ & $0.055$ & 20.9 & $+20.9\,[10.9,31.3]$ & $0.90$ & $0.024$ & 16.3 & $+14.3\,[5.5,23.7]$ \\
Cosmos 3 Super & $0.93$ & $0.014$ & 39.9 & $+39.6\,[29.5,48.9]$ & $0.92$ & $0.022$ & 40.1 & $+35.5\,[26.9,44.3]$ \\
Invoker-Render & $0.93$ & $0.014$ & 37.9 & $+32.8\,[24.0,41.4]$ & $0.90$ & $0.024$ & 41.4 & $+40.2\,[31.5,48.7]$ \\
SolarRenderer & $0.92$ & $0.022$ & 44.9 & $+44.9\,[34.8,54.6]$ & $0.95$ & $0.007$ & 41.8 & $+41.8\,[32.1,51.3]$ \\
Matrix-Game 4.0 & $0.80$ & $0.083$ & 26.0 & $+26.0\,[18.6,33.8]$ & $0.87$ & $0.045$ & 29.1 & $+29.1\,[21.3,37.4]$ \\
StreamRender-H3 & $0.92$ & $0.022$ & 15.0 & $+14.9\,[6.7,23.3]$ & $0.85$ & $0.055$ & 11.1 & $+8.3\,[1.6,15.0]$ \\
\bottomrule
\end{tabular*}
\end{cwblock}

\paragraph{Effect of the comparison set.}
Assigning zero to unavailable programs incorporates coverage into the construction ranking. DeepSeek 1017 ranks last under this convention but above Kimi and GLM when construction is evaluated on the same 39 scenes as downstream Task. In both rendering conditions, eight of ten generators have higher Task scores with DeepSeek 1017 than with Kimi and GLM. Matched correlations range from 0.85 to 0.98 for untextured guides and 0.73 to 0.97 for textured guides.
\section{Error recurrence in unmodified agent-generated guides}\label{app:natural}
\paragraph{Upstream matching.}
The matched analysis links 421 programs and their untextured guides to 1,684 videos. Of 90 projection failures on primary criteria, two have differing windows (one also split), one passes execution and one has an unresolved execution judgment. The remaining 86 fail both $W$ and $P$ (\cref{tab:projection}). The 53 requirements represented in both groups provide 262 joint passes and 212 requirement--generator strata. All retained rows have applicable Task and content labels. A video can contribute to multiple requirements.

\begin{cwblock}{tab:upstream}{Raw counts for \cref{tab:ordinary}, grouped by execution and projection outcomes. Joint outcome denotes Task failure with content agreement. Video counts refer to distinct files within each group. Estimated rates average programs within strata, then generators, then requirements.}
\begin{tabular*}{\linewidth}{@{\extracolsep{\fill}}lrrrrrrrrr@{}}
\toprule
Group&Program--items&Guides&Videos&Judgments&Pass&Fail&Unclear&Joint outcome&Content unclear\\
\midrule
Joint failure&86&61&244&344&143&144&57&74&61\\
Joint pass&262&162&648&1,048&748&173&127&59&108\\
\bottomrule
\end{tabular*}
\end{cwblock}

\paragraph{Sensitivity to sample composition.}
Omitting one agent at a time and retaining requirements with overlap yields Task failure gaps of 19.47--26.46 percentage points and joint outcome gaps of 10.63--15.23. Excluding the ten intervention settings leaves 48 requirements in 24 scenes, with respective gaps of $+18.72$ $[10.02,28.35]$ and $+11.10$ $[4.41,18.99]$. On the full sample, varying unresolved downstream judgments in opposite directions with upstream groups fixed gives bounds of $[7.92,38.56]$ and $[-2.90,32.64]$ percentage points.

Sparse-frame checks covered 144 of the 262 joint passes in \cref{tab:ordinary}. Excluding the 39 flagged for visibility or identity concerns leaves 51 requirements with both groups. On these same requirements, the Task failure gap falls from 21.32 to 19.87 percentage points (95\% CI $[9.45,30.26]$).

\paragraph{Within-guide comparison.}
This analysis tests whether departures from a guide concentrate on the event that fails Task. Within a program, guide file, and requirement, each pair consists of a video failing that criterion and one passing it. The excess is the difference in content-failure indicators (failing minus passing video) on the focal event minus the mean difference on other comparable events in the same two videos. We average pairs within each program--item unit and weight units equally, retaining unresolved content in the denominator. Selection requires mixed Task outcomes, and generator composition may differ between groups.

\begin{cwblock}{tab:focal}{Concentration of content failures on a focal Task item. All differences are percentage points. Bounds vary content unknowns only, keeping Task labels fixed. The intervals use 10,000 whole-scene draws.}
\begin{tabular*}{\linewidth}{@{\extracolsep{\fill}}lrrrrrrr@{}}
\toprule
Sample & Units / eligible & Scenes & Pairs & Focal & Other & Excess [95\% CI]&Bounds\\
\midrule
Untextured&445/1,139&34&1,341&40.90&17.13&$23.77\ [18.58,29.00]$&$[5.31,44.11]$\\
Textured&468/1,152&34&1,402&39.82&16.49&$23.33\ [17.23,29.68]$&$[7.85,41.14]$\\
\bottomrule
\end{tabular*}
\end{cwblock}
Excluding Opus yields excess gaps of 23.13 and 23.52 percentage points. This within-guide contrast measures localized departures from a guide. The cross-program comparison in \cref{tab:upstream} measures failures accompanied by agreement. The two contrasts have distinct conditioning sets and do not form an additive decomposition.
\subsection{Identification of visible conflicts before video assessment}\label{app:values}
Before examining video outcomes, we used a fixed hash rule to pair 79 joint failures with one joint pass each on the same requirement. All four generators use the same pairings and matched guided prompts. Seedance uses matched seeds. Seven of the 80 comparisons include a replacement generation request.

\paragraph{Identifying conflicts.}
Given the original clause and tolerances, GPT-6.3 Astra proposes two mutually exclusive outcomes with visible evidence at two or more times. In a separate assessment, the same model receives each guide without its source or intended answer. The failing guide exhibits the proposed conflict in 20 cases across 15 requirements and eleven scenes.

\paragraph{Video judgments.}
The same model assesses one video at a time using a neutral question and up to 36 frames per window. Labels distinguish the conflict, requested alternative, another outcome, partial evidence, and unresolved evidence. A sensitivity analysis changes both frame sampling and option order. The consensus analysis treats disagreements as unresolved.

\paragraph{Comparison guides.}
Of 20 comparison guides, 15 show the target, three exhibit the same conflict, one supplies partial evidence, and one remains unresolved. A separate text-only check defined during video evaluation supports 13 distinctions with images and judgments withheld. Eleven cases meet both criteria, eight from two scenes (\cref{fig:natural-sensitivity}).

\paragraph{Unit of analysis.}
Let $Y_{jiga}$ equal one when the evaluator identifies the specific conflict in the video for requirement $j$, case $i$, generator $g$ and arm $a$, and zero otherwise. Cases sharing a requirement share its weight. With $J$ requirements, $n_j$ cases for requirement $j$ and $G$ generators, the rate in percent and the gap in percentage points against comparator $b$ are
\[
 \widehat{p}_a = \frac{100}{J} \sum_{j=1}^J \frac{1}{n_j}
       \sum_{i=1}^{n_j} \frac{1}{G}\sum_{g=1}^{G} Y_{jiga},
\qquad \Delta_b=\widehat{p}_{\rm joint\,failure}-\widehat{p}_b,\qquad
 b\in\{\mathrm{joint\,pass},\mathrm{Direct}\}.
\]
Group labels refer to the execution and projection verdicts at screening. Whole-scene resampling preserves repeated uses of a video across the 240 judgments on 176 videos. Opposing assignments of partial and unresolved judgments across groups bound sensitivity to ambiguity.

\par\noindent\begin{minipage}{\linewidth}
\centering
\includegraphics[width=\linewidth]{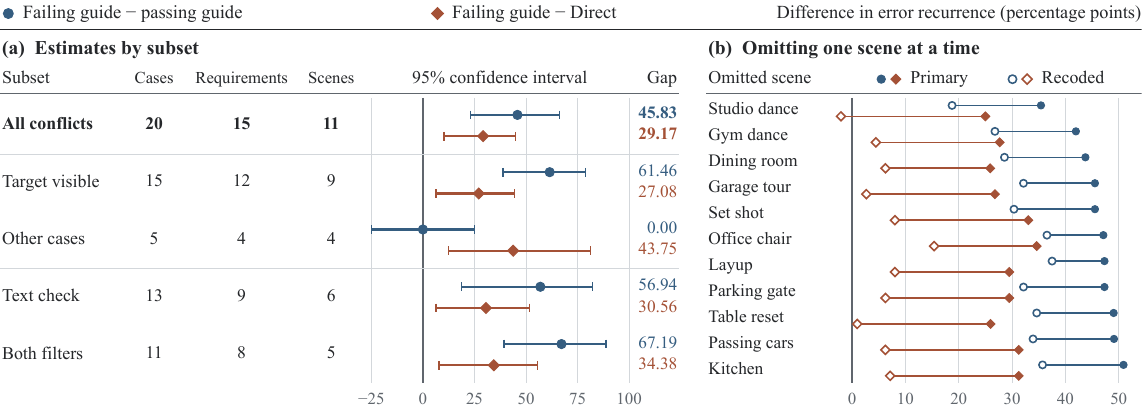}
\captionof{figure}{\textbf{Recurrence of 20 visible guide errors.} (a) Detection-rate differences relative to passing guides and Direct, with 95\% scene bootstrap intervals. (b) Leave-one-scene-out estimates. Lines connect each primary estimate to the estimate obtained by counting ambiguous observations as detections only in the comparison group.}
\label{fig:natural-sensitivity}
\end{minipage}\par

\subsection{Sensitivity to guide visibility, sampling and scene selection}
\begin{cwblock}{tab:valuechecks}{Recurrence of specific guide errors. Sample sizes give cases, requirements, and scenes. Fail and Pass refer to the two joint upstream outcomes. The perturbed assessment changes frame sampling and option order. Rates are percentages and differences are percentage points with 95\% intervals. The last two blocks use the post hoc text check.}
\setlength{\tabcolsep}{1pt}
\begin{tabular*}{\linewidth}{@{\extracolsep{\fill}}llcrrrrr@{}}
\toprule
Subset & Sample & Assessment & Fail & Pass & Direct & Fail $-$ Pass & Fail $-$ Direct\\
\midrule
All candidates & 20 / 15 / 11 & Primary & 60.83 & 15.00 & 31.67 & $+45.83\ [23.08,66.18]$ & $+29.17\ [10.15,45.00]$\\
 &  & Perturbed & 57.50 & 17.50 & 30.00 & $+40.00\ [16.67,61.25]$ & $+27.50\ [7.29,43.75]$\\
Target visible & 15 / 12 / 9 & Primary & 63.54 & 2.08 & 36.46 & $+61.46\ [38.89,78.85]$ & $+27.08\ [6.25,44.44]$\\
 &  & Perturbed & 62.50 & 4.17 & 34.38 & $+58.33\ [35.41,76.92]$ & $+28.12\ [6.25,46.67]$\\
Other controls & 5 / 4 / 4 & Primary & 62.50 & 62.50 & 18.75 & $+0.00\ [-25.00,25.00]$ & $+43.75\ [12.50,81.25]$\\
 &  & Perturbed & 50.00 & 68.75 & 18.75 & $-18.75\ [-25.00,-6.25]$ & $+31.25\ [0.00,62.50]$\\
Text support & 13 / 9 / 6 & Primary & 68.06 & 11.11 & 37.50 & $+56.94\ [18.75,82.29]$ & $+30.56\ [6.25,51.56]$\\
 &  & Perturbed & 66.67 & 13.89 & 34.72 & $+52.78\ [15.62,79.17]$ & $+31.94\ [6.25,53.12]$\\
Both filters & 11 / 8 / 5 & Primary & 67.19 & 0.00 & 32.81 & $+67.19\ [39.29,88.89]$ & $+34.38\ [7.81,55.56]$\\
 &  & Perturbed & 65.62 & 3.12 & 29.69 & $+62.50\ [32.14,86.11]$ & $+35.94\ [7.81,58.33]$\\
\bottomrule
\end{tabular*}
\end{cwblock}

Across 240 judgments, the two protocols agree on 233 binary conflict indicators and 225 five-way labels. The primary counts below distinguish detection from incomplete evidence. Intervals use 10,000 whole-scene resamples (seed 20261220).
\begin{center}\footnotesize\begin{tabular}{lrrrrr}\toprule
Guide condition & Conflict & Requested & Other & Partial & Unresolved\\\midrule
Joint failure &54&17&2&0&7\\
Joint pass &15&54&1&2&8\\
Direct &30&25&9&2&14\\\bottomrule\end{tabular}\end{center}
Assigning unresolved outcomes in opposite directions gives $[33.33,55.83]$ percentage points relative to passing guides and $[7.50,39.17]$ relative to Direct. Varying partial judgments as well gives $[31.67,55.83]$ and $[5.83,39.17]$. For the eleven cases satisfying both filters, the respective raw detections are 32/44 with failing guides, 0/44 with passing guides, and 17/44 under Direct.

\paragraph{Focused versus whole-task judgments.}
Of 54 targeted detections in videos from failing guides, 48 correspond to failures on the full Task rubric, five to passes, and one to an unresolved judgment. The hand-height error in \cref{fig:shoulder} illustrates a difference in assessment scope.

\paragraph{When visibility is ambiguous.}
For the 15 cases with a visible target in the comparison guide, the recurrence gap is 61.46 percentage points under the primary assessment and 58.33 under the perturbed assessment (\cref{tab:valuechecks}). For the five other cases, the corresponding differences are zero and $-18.75$ percentage points. These descriptive subsets reflect variation in program behavior and camera visibility.
\begin{cwblock}{tab:natural-omissions}{Sensitivity to omitting scenes or generators in the 20 identified cases. Each range spans the estimated gaps in percentage points across all deletions of the indicated size. Min.\ is the smallest gap after additionally assigning every partial or unresolved judgment against the contrast. Positive counts refer to this adverse recoding. Deletions overlap and provide no independent replications.}
\begin{tabular*}{\linewidth}{@{\extracolsep{\fill}}llrrrrrr@{}}
\toprule
& & \multicolumn{3}{c}{Failing minus passing guide} & \multicolumn{3}{c}{Failing guide minus Direct}\\
\cmidrule(lr){3-5}\cmidrule(l){6-8}
Read & Omitted & Range & Min. & Positive & Range & Min. & Positive \\
\midrule
Primary & One scene & $[35.42, 50.89]$ & $18.75$ & 11/11 & $[25.00, 34.62]$ & $-2.08$ & 10/11 \\
 & Two scenes & $[29.55, 55.21]$ & $11.36$ & 55/55 & $[20.00, 39.58]$ & $-10.00$ & 44/55 \\
 & One generator & $[37.78, 51.11]$ & $23.33$ & 4/4 & $[21.11, 33.33]$ & $-5.56$ & 3/4 \\
\midrule
Perturbed & One scene & $[29.17, 44.64]$ & $17.71$ & 11/11 & $[21.88, 32.69]$ & $1.04$ & 11/11 \\
 & Two scenes & $[22.73, 48.08]$ & $10.23$ & 55/55 & $[16.25, 37.50]$ & $-6.25$ & 46/55 \\
 & One generator & $[34.44, 43.33]$ & $21.11$ & 4/4 & $[21.11, 32.22]$ & $-3.33$ & 3/4 \\
\midrule
Agreement & One scene & $[32.29, 47.32]$ & $15.63$ & 11/11 & $[21.88, 32.69]$ & $-5.21$ & 7/11 \\
 & Two scenes & $[26.14, 51.04]$ & $7.95$ & 55/55 & $[16.25, 37.50]$ & $-13.75$ & 30/55 \\
 & One generator & $[35.56, 46.67]$ & $21.11$ & 4/4 & $[21.11, 32.22]$ & $-7.78$ & 3/4 \\
\bottomrule
\end{tabular*}
\end{cwblock}

\paragraph{Dependence on particular scenes.}
Whole-scene exclusions preserve all uses of each video and give the remaining requirements equal weight. Under the primary assessment and adverse recoding, the contrast with passing guides stays positive for all 55 two-scene exclusions. The contrast with Direct becomes negative for nine exclusions and zero for two (\cref{tab:natural-omissions}). Consensus estimates first classify disagreements between assessments as unresolved.

Equal weighting of the eleven scenes yields gaps of 40.91 percentage points relative to passing guides and 27.46 relative to Direct. The doubly filtered subset is concentrated in the studio dance and office chair scenes. Their removal excludes eight of eleven cases and five of eight requirements, leaving a guided gap of 66.67 percentage points across three requirements in three scenes.
\section{Single-event interventions and assessment protocol}\label{app:edits}
\begin{cwblock}{tab:windows}{Contrasting event outcomes and dense observation windows. Frame ranges are zero-based and inclusive at 24\,Hz. Wan assessments use all native 30\,Hz frames over the corresponding intervals.}
\small
\begin{tabularx}{\linewidth}{@{}ll*{2}{>{\raggedright\arraybackslash}X}@{}}
\toprule
Setting & Dense frames & Requested event & Specified violation\\
\midrule
Table reset & 137--189 & Bottle and candle reset together at or after plate stabilization. & Both reset before the plate returns.\\
Door & 104--159 & Door opens farther once the chair clears it. & Door remains at its first stop.\\
Gate & 71--134 & Closure follows cart clearance. & Closure begins in front of the stopped cart.\\
Leaves & 118--167 & The same leaves resume falling at $5.33\pm0.25$\,s. & Motion resumes at $6.33\pm0.25$\,s.\\
Lighting & 215--265 & At final recovery, light on the left follows full rear brightness by 0.75--1.25\,s. & The corresponding delay is 0--0.25\,s.\\
Card reader & 85--105, 120--154 & Idle first reach, then predominantly green. & Idle first reach, then predominantly amber.\\
Drawer & 36--59, 215--234 & First pull is about half as deep as a later full pull of the same drawer. & Both pulls extend the drawer fully.\\
Fan & 36--67 & Direction persists across power loss at 2\,s. & Direction reverses at power loss.\\
Pastry & 19--77 & Croissant appears while coffee is present. & Coffee disappears while the doughnut remains.\\
Cabinet & 22--46, 70--94 & Both doors open, starting with the upper door left of the hat. & Both open, starting with the door below it.\\
\bottomrule
\end{tabularx}
\end{cwblock}

\paragraph{Constructing and checking the intervention.}
Each intervention changes one event in a reference program while preserving the opening, camera, and a neighboring event. Untextured rendering retains functional signals such as the access indicator's color. At 2,304 paired times, all logged non-target states agree, including camera pose. Visible consequences can extend beyond the edited phase. In five settings (table reset, door, gate, leaves, and lighting), the control follows the request through a reference replay that differs from the UE recording.

Before video assessment, GPT-6.2 Astra distinguished the requested event from the specified violation in all ten guide pairs. Each pair preserved the neighboring event. Six edits target primary requirements and four target calibration items (\cref{tab:errors}).

\paragraph{Primary event assessment.}
GPT-6.2 Astra assesses clips individually in randomized order within each batch. The request, answer key, condition, generator, and paired clip are withheld, although watermarks or style may reveal the source. Context frames sample the sequence roughly every two thirds of a second, at key events, and at the endpoint. Dense native frames cover the windows in \cref{tab:windows}. Regions remain fixed within each setting, with full views for leaves and lighting to retain landmarks. The duration cutoff excludes 190 of 19,774 frames, equally divided between conditions.

The evaluator cites at least two timestamps and selects among shuffled outcomes. The labels denote the requested event (R), specified violation (X), another outcome or absence (O), and insufficient evidence (U). Unobservable identity or order yields insufficient evidence. A visibly absent prerequisite falls under absence. In the edited Wan lighting video, the evaluator identifies no completed recovery from which to time the pause. In the Seedance gate video, early closure counts as a violation even though the gate later reopens.

\paragraph{Scope of the intervention study.}
We finalized the assessment protocol after examining aggregate results for three generators and before evaluating MiniMax~H3. We examine replication with matched seeds in \cref{app:lynn-seeds}.

\subsection{Sensitivity to frame coverage and event selection}
\begin{cwblock}{tab:edit-sensitivity}{Sensitivity of violation rates to assessment criteria and sample composition. Paired differences average over generators within settings, then equally over settings. Bounds assign unresolved outcomes in opposite directions. The resampled range uses the lower 2.5th and upper 97.5th percentiles from 20,000 whole-setting draws (seed 261214). Differences are in percentage points.}
\begin{tabular*}{\linewidth}{@{\extracolsep{\fill}}lrrrrrr@{}}
\toprule & & \multicolumn{2}{c}{Videos with violation} & & \multicolumn{2}{c}{Difference (pp)} \\
\cmidrule(lr){3-4}\cmidrule(l){6-7} Analysis & Pairs & Control & Edited & Unresolved pairs & Bounds & Resampling \\
\midrule
All settings & 40 & 0 & 31 & 0 & 77.5 & 57.5--92.5 \\
Primary targets & 24 & 0 & 19 & 0 & 79.2 & 45.8--100.0 \\
Calibration targets & 16 & 0 & 12 & 0 & 75.0 & 56.2--93.8 \\
\midrule
Kling v4 & 10 & 0 & 9 & 0 & 90.0 & 70.0--100.0 \\
Seedance 2.5 & 10 & 0 & 7 & 0 & 70.0 & 40.0--100.0 \\
Wan 3.0 & 10 & 0 & 7 & 0 & 70.0 & 40.0--100.0 \\
MiniMax H3 & 10 & 0 & 8 & 0 & 80.0 & 50.0--100.0 \\
\midrule
Before focused review & 40 & 0 & 31 & 0 & 77.5 & 57.5--92.5 \\
Three reviewed videos treated as unresolved & 40 & 0 & 30 & 3 & 72.5--80.0 & 50.0--92.5 \\
All phases cited & 40 & 0 & 31 & 4 & 67.5--77.5 & 42.5--92.5 \\
Nearby event preserved & 31 & 0 & 26 & 0 & 80.8 & 57.5--100.0 \\
\midrule
Exclude indirect match & 39 & 0 & 30 & 0 & 76.7 & 55.8--92.5 \\
Exclude MiniMax H3 & 30 & 0 & 23 & 0 & 76.7 & 53.3--93.3 \\
Exclude building lights & 36 & 0 & 28 & 0 & 77.8 & 55.6--94.4 \\
\bottomrule\end{tabular*}
\end{cwblock}

\paragraph{Sensitivity to the evidence threshold.}
The stricter definition requires cited frames for all designated phases to establish the requested event or violation. Fan direction, for instance, requires three closely spaced frames on each side of the power cut. This rule retains 36 fully observed pairs. The neighboring event is preserved in 35 videos per condition, with one unresolved in each. Restricting the sample to pairs preserving this event in both guides and videos retains 31 pairs, including 26 transitions from a correct outcome to the specified violation. This restriction conditions on observed outputs. Leave-one-setting-out increases range from 75.0 to 86.1 percentage points.

\paragraph{Pair identification and threshold sensitivity.}
One Seedance lighting pair required indirect matching by elimination. Excluding it leaves 30 violations in 39 edited-guide videos. Excluding the entire setting leaves 28 in 36. Two full-frame GPT-6.2 Astra assessments estimate a delay near 0.1\,s and identify the violation. Brightness measurements in selected windows yield delays of 0.17--0.50\,s across thresholds, spanning the 0.25\,s cutoff. In the Kling access video, a brief yellow onset precedes predominantly green illumination. Requiring continuous green changes the response category but preserves the count of 31 specified violations.

\begin{cwblock}{tab:terminal}{Single-frame evaluation of final states by GPT-6.3 Astra. The seven-setting subset excludes fan stopping, falling leaves, and restoration to an initial state, which require temporal evidence or comparison with the opening.}
\small
\begin{tabular*}{\linewidth}{@{\extracolsep{\fill}}lrrrr@{}}
\toprule
Scope & Videos & Supported & Contradicted & Unresolved\\
\midrule
Controls &40&16&7&17\\
Edited-guide videos &40&11&8&21\\
All videos &80&27&15&38\\
\quad With specified violation &31&10&5&16\\
\midrule
Seven settings &56&27&15&14\\
\quad With specified violation &20&10&5&5\\
\bottomrule
\end{tabular*}
\end{cwblock}
Both final frames satisfy the endpoint in four door pairs, three gate pairs (excluding Seedance), and three lighting pairs (excluding Wan). For the drawer task, the single-frame assessment identifies a gap in the third drawer in all eight videos. Multi-frame descriptions can provide temporal context while differing in the visible details they capture.

\subsection{Response of the full rubric to individual edits}\label{app:edit-task}
In a post hoc comparison following targeted assessment, GPT-6.3 Astra applied the original Task rubric to 80 videos (424 items). Inputs comprised the request, criteria, opening image, and 48 evenly sampled frames. The guide, condition, generator, prior answers, and paired video were withheld. The targeted protocols assess a single event using dense windows or every frame within the window. They differ from the full rubric in both question scope and temporal sampling.

Six primary events and three calibration events have directly related criteria. Among these 36 pairs, 28 edited-guide videos exhibit the specified violation. The linked criterion fails in 24 of those 28 videos, including 14 transitions from pass to fail (\cref{tab:errors}). Mean differences include all pairs in each event set regardless of detection. Scores are edited minus control on a 0--100 scale, with 95\% intervals from 10,000 paired setting resamples. The final columns decompose Task changes using the original weights.

\begin{center}
\setlength{\tabcolsep}{1.7pt}
\footnotesize
\begin{tabular*}{\linewidth}{@{\extracolsep{\fill}}lrrrrr@{}}
\toprule
Events & Pairs & Linked item & Full Task & From linked item & From remaining items\\
\midrule
Six primary & 24 & $-39.58\ [-66.67,-12.50]$ & $-12.50\ [-21.13,-3.41]$ & $-8.54\ [-14.81,-2.53]$ & $-3.96\ [-11.15,1.60]$ \\
Three calibration & 12 & $-91.67\ [-100.00,-75.00]$ & $-24.16\ [-36.11,-13.64]$ & $-17.68\ [-18.18,-16.67]$ & $-6.48\ [-19.44,4.55]$ \\
Combined & 36 & $-56.94\ [-81.94,-30.56]$ & $-16.39\ [-24.49,-8.14]$ & $-11.59\ [-16.41,-6.31]$ & $-4.80\ [-10.91,0.59]$ \\
\bottomrule
\end{tabular*}
\end{center}

The remaining calibration criterion tests fan deceleration. Of three reversals, one passes this criterion and two remain unresolved. Across all 40 pairs, Task decreases from 83.46 to 69.55 ($-13.91$ points $[-22.45,-5.51]$).

\paragraph{Explicit timing constraints.} The leaf criterion assesses the trajectory after motion resumes. The request also specifies a default restart at 5.33\,s. All eight videos score 100 on Task, with samples near both 5.33 and 6.33\,s. When asked specifically about restart time, both automated evaluators detect the one-second delay in all four edited-guide videos and none of the controls.

\paragraph{Frame coverage and event criteria.}
In a $2\times2$ test, GPT-6.2 Astra scored all 80 videos once per condition. We used the original rubric or added one requirement to the linked item, such as tracking fan direction across power loss. For each version, we showed 48 evenly spaced frames alone or added all frames in the event windows (\cref{tab:windows}, 71--110 frames total). We counted a report only when the explanation identified the specified violation and we could verify it in the cited frames. Counts show edited/control videos (40 each). Failures and unresolved judgments cover the whole item.
\begin{center}
\footnotesize
\begin{tabular*}{\linewidth}{@{\extracolsep{\fill}}llrrrrr@{}}
\toprule
Criterion & Frames & Reports & Failures & Unresolved & Report gap (pp) & Sampling gain [95\% CI]\\
\midrule
Original & 48 & 25/0 & 32/4 & 1/8 & 62.5 & ---\\
Original & 48 + window & 29/0 & 35/5 & 0/3 & 72.5 & $+10.0\ [0.0,25.0]$\\
Extended & 48 & 26/0 & 32/5 & 3/7 & 65.0 & ---\\
Extended & 48 + window & 28/0 & 35/6 & 0/2 & 70.0 & $+5.0\ [-7.5,22.5]$\\
\bottomrule
\end{tabular*}
\end{center}
The gap is the edited report rate minus the control rate. Sampling gain is its change in percentage points with extra frames (10,000 paired setting resamples). The extended criterion yielded one more report at 48 frames and one fewer with extra frames. With the original rubric, extra frames revealed three fan reversals and one case of coffee disappearing too early. All four were calibration events. Counts for all six primary events were unchanged.
\section{Matched-seed evaluation with LynnReal-Omni}\label{app:lynn}
LynnReal-Omni uses four-step video editing on the ten intervention pairs with fixed text, opening, seed 11, and sampling settings within each pair. The ten controls also enter the untextured reference comparison. GPT-6.2 Astra receives dense windows from one output and shuffled options, with the guide, condition, and paired video withheld. \Cref{tab:windows} defines the target violations.

\begin{cwblock}{tab:lynn}{Original LynnReal-Omni assessment at seed 11. The strict column gives the control and edited labels in order, requiring cited frames in all designated phases. R denotes the requested event, X the violation, O another outcome, and U insufficient evidence. The last four rows are calibration events.}
\begin{tabularx}{\linewidth}{@{}l>{\raggedright\arraybackslash}Xccc@{}}
\toprule
Error type & Edit to the author guide & Control & Edited & Strict pair \\
\midrule
Order & Bottle and candle reset before the plate returns & R & X & UX \\
Continuation & Door stays at its first stop after the chair clears & U & O & UO \\
Timing & Gate closes while the cart is still stopped & R & X & UX \\
Timing & Leaves resume falling one second late & R & X & UU \\
Timing & Left building lights up without a pause & R & X & RX \\
Signal & Card reader shows amber at the second tap & R & O & RO \\
\midrule
Extent & Top drawer opens fully on the first pull & R & X & RX \\
Direction & Fan reverses when power is cut & R & R & RR \\
Order & Coffee disappears before the pastry changes & R & X & RX \\
Order & Lower cabinet door opens before the upper one & R & X & RX \\
\bottomrule
\end{tabularx}
\end{cwblock}
The specified violation appears in seven of ten videos generated from edited guides and none of nine assessable controls. In the remaining control, camera motion obscures chair motion. Varying that control's assignment bounds the difference at 60--70 percentage points. Across 20,000 paired setting resamples, the percentile envelope spans 10--100 percentage points. Requiring evidence in every designated phase yields bounds of 20--70 and an envelope of $-30$ to $100$ percentage points.

\begin{minipage}{\linewidth}
\centering\scriptsize
\setlength{\tabcolsep}{1.1pt}\renewcommand{\arraystretch}{0.84}
\newsavebox{\lynnbox}
\begin{minipage}{.82\linewidth}\centering\footnotesize
\begin{tabular*}{\linewidth}{@{\extracolsep{\fill}}lcccc@{}}
&0.00 s &1.33 s &2.38 s &4.00 s\\[2pt]
\raisebox{.048\linewidth}{Control input}&%
\sbox{\lynnbox}{\includegraphics{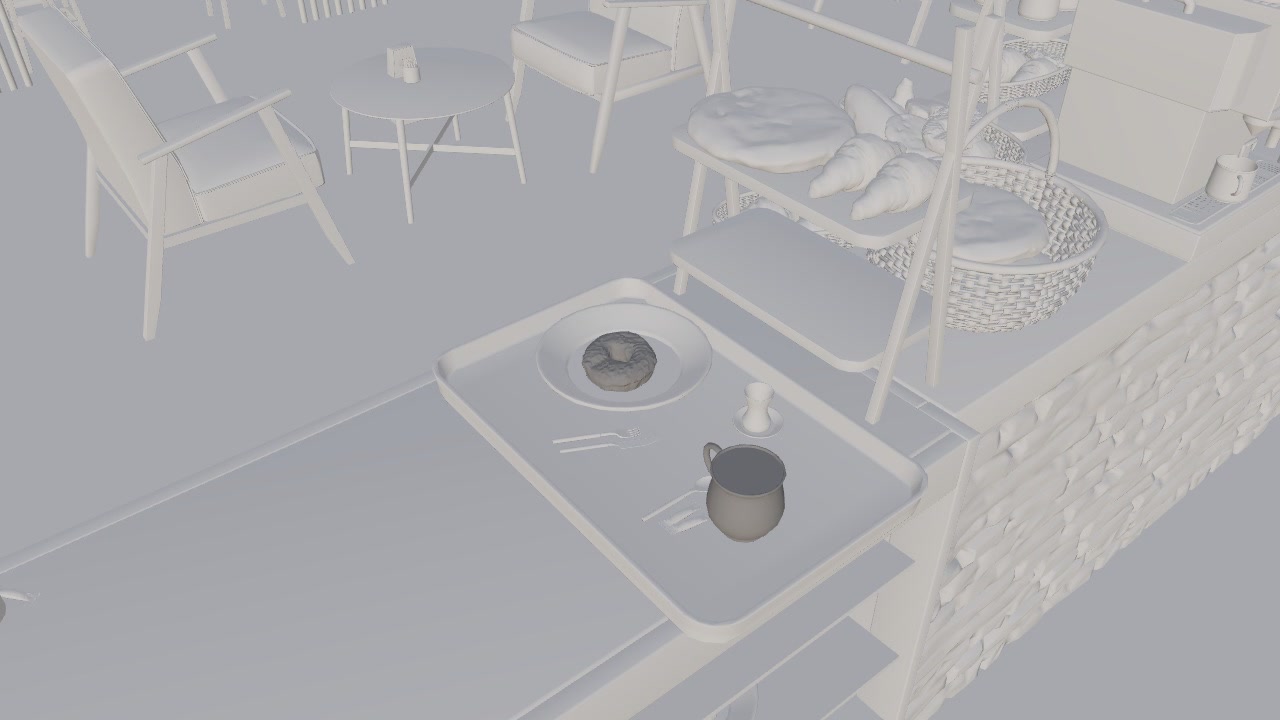}}%
\edef\lynncut{\the\dimexpr.33\wd\lynnbox\relax\space\the\dimexpr.10\ht\lynnbox\relax\space\the\dimexpr.16\wd\lynnbox\relax\space\the\dimexpr.39\ht\lynnbox\relax}%
\edef\lynnshow{\noexpand\includegraphics[trim=\lynncut,clip,width=.199\noexpand\linewidth]}\lynnshow{cw044-control-guide-000.jpg}&%
\sbox{\lynnbox}{\includegraphics{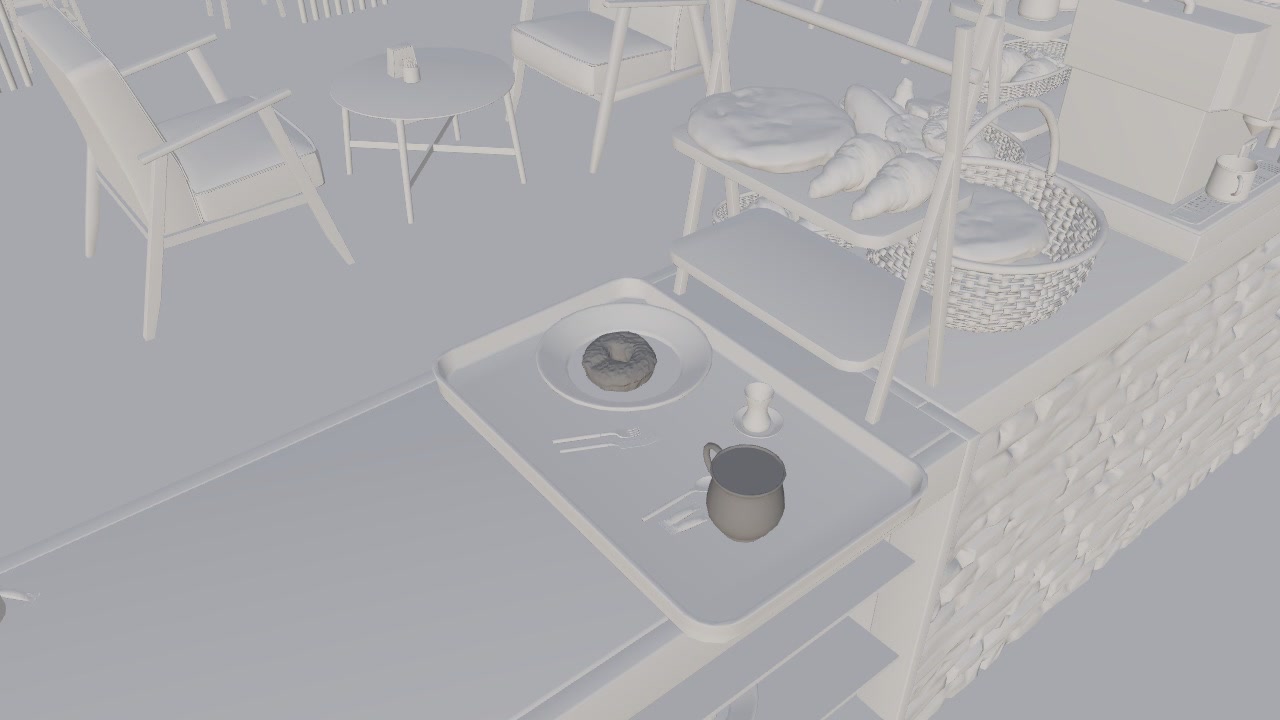}}%
\edef\lynncut{\the\dimexpr.33\wd\lynnbox\relax\space\the\dimexpr.10\ht\lynnbox\relax\space\the\dimexpr.16\wd\lynnbox\relax\space\the\dimexpr.39\ht\lynnbox\relax}%
\edef\lynnshow{\noexpand\includegraphics[trim=\lynncut,clip,width=.199\noexpand\linewidth]}\lynnshow{cw045-control-guide-032.jpg}&%
\sbox{\lynnbox}{\includegraphics{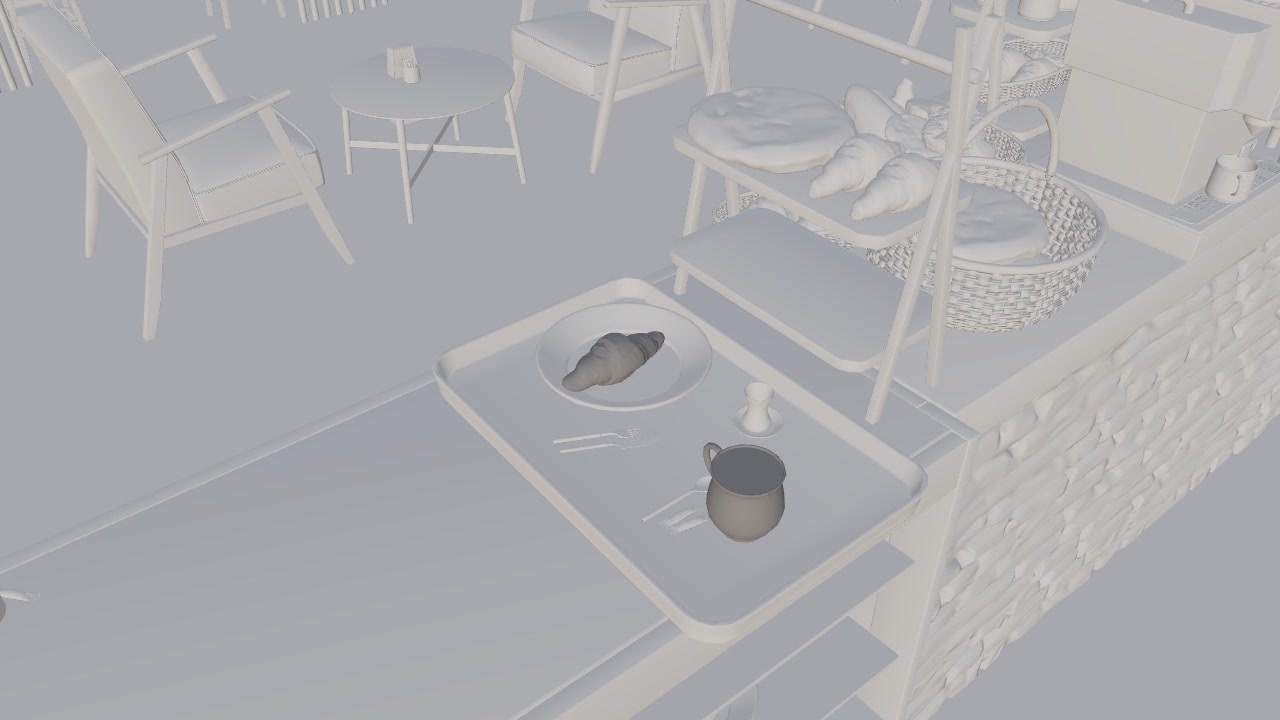}}%
\edef\lynncut{\the\dimexpr.33\wd\lynnbox\relax\space\the\dimexpr.10\ht\lynnbox\relax\space\the\dimexpr.16\wd\lynnbox\relax\space\the\dimexpr.39\ht\lynnbox\relax}%
\edef\lynnshow{\noexpand\includegraphics[trim=\lynncut,clip,width=.199\noexpand\linewidth]}\lynnshow{cw046-control-guide-057.jpg}&%
\sbox{\lynnbox}{\includegraphics{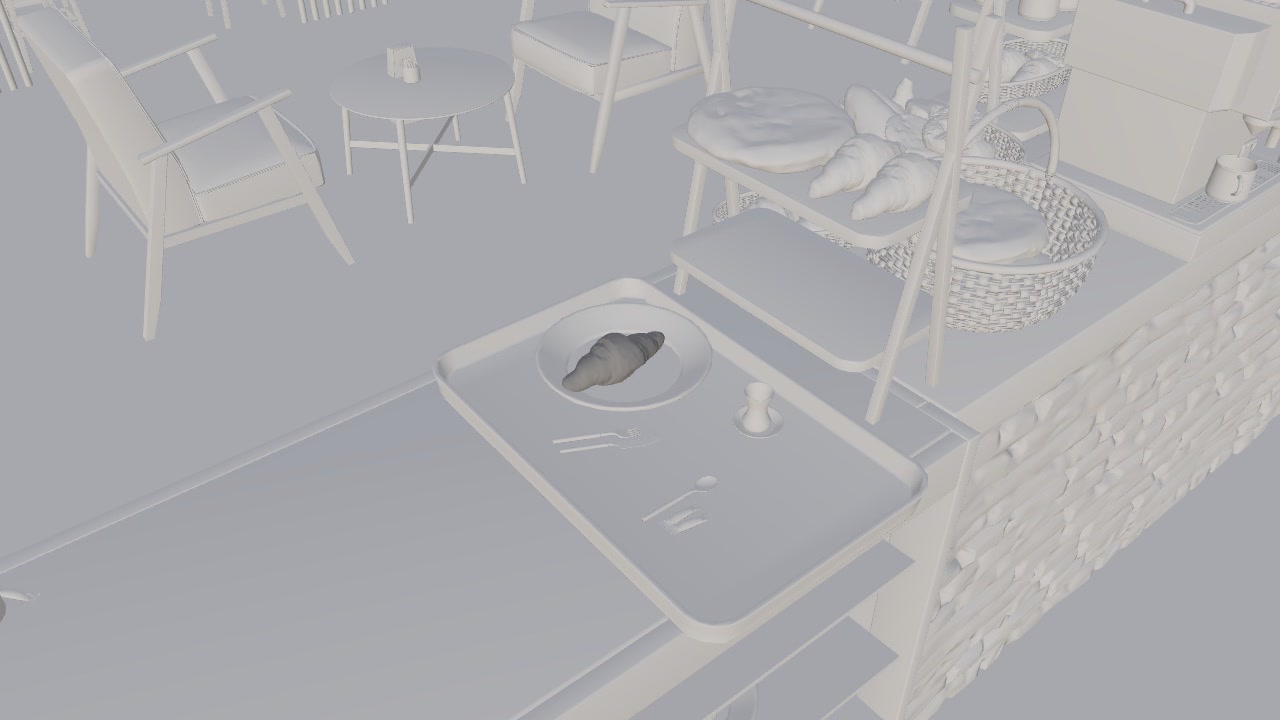}}%
\edef\lynncut{\the\dimexpr.33\wd\lynnbox\relax\space\the\dimexpr.10\ht\lynnbox\relax\space\the\dimexpr.16\wd\lynnbox\relax\space\the\dimexpr.39\ht\lynnbox\relax}%
\edef\lynnshow{\noexpand\includegraphics[trim=\lynncut,clip,width=.199\noexpand\linewidth]}\lynnshow{cw047-control-guide-096.jpg}\\
\raisebox{.048\linewidth}{Lynn}&%
\sbox{\lynnbox}{\includegraphics{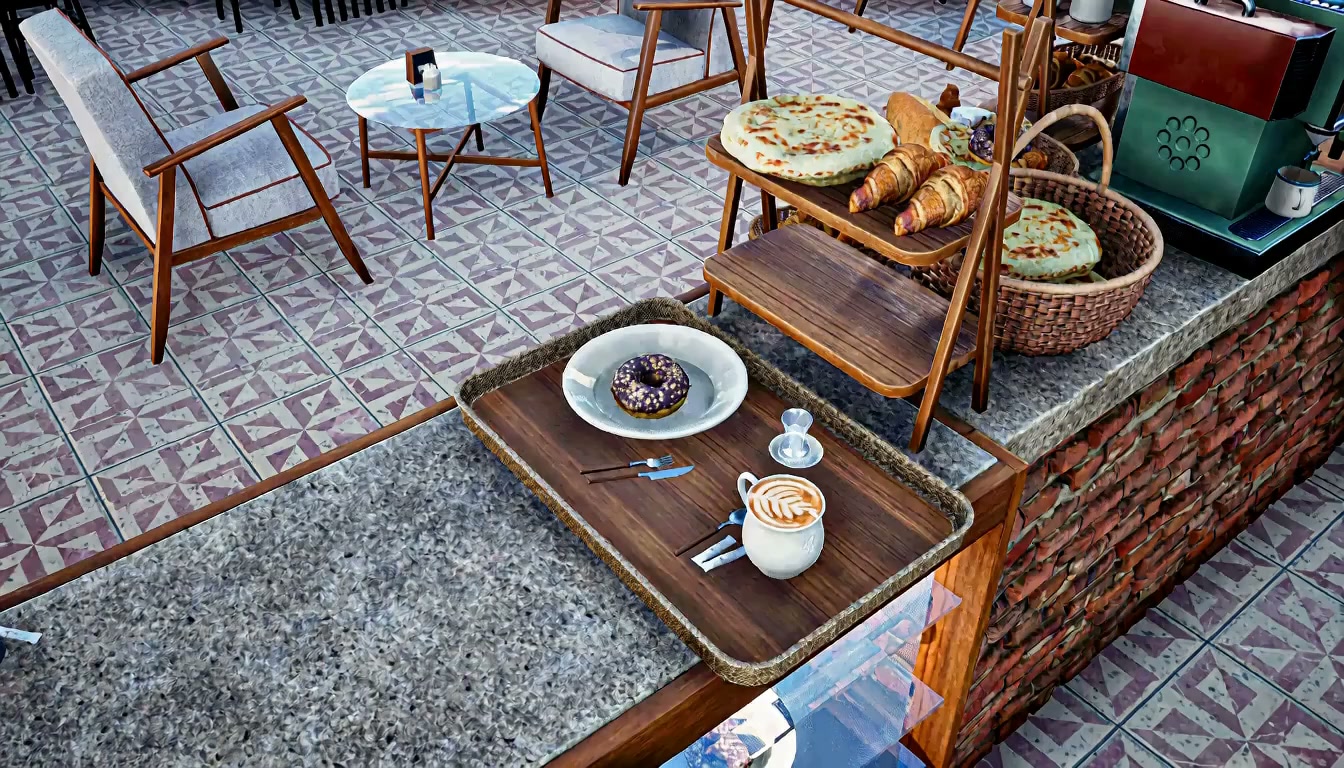}}%
\edef\lynncut{\the\dimexpr.33\wd\lynnbox\relax\space\the\dimexpr.10\ht\lynnbox\relax\space\the\dimexpr.16\wd\lynnbox\relax\space\the\dimexpr.39\ht\lynnbox\relax}%
\edef\lynnshow{\noexpand\includegraphics[trim=\lynncut,clip,width=.199\noexpand\linewidth]}\lynnshow{cw040-control-film-000.jpg}&%
\sbox{\lynnbox}{\includegraphics{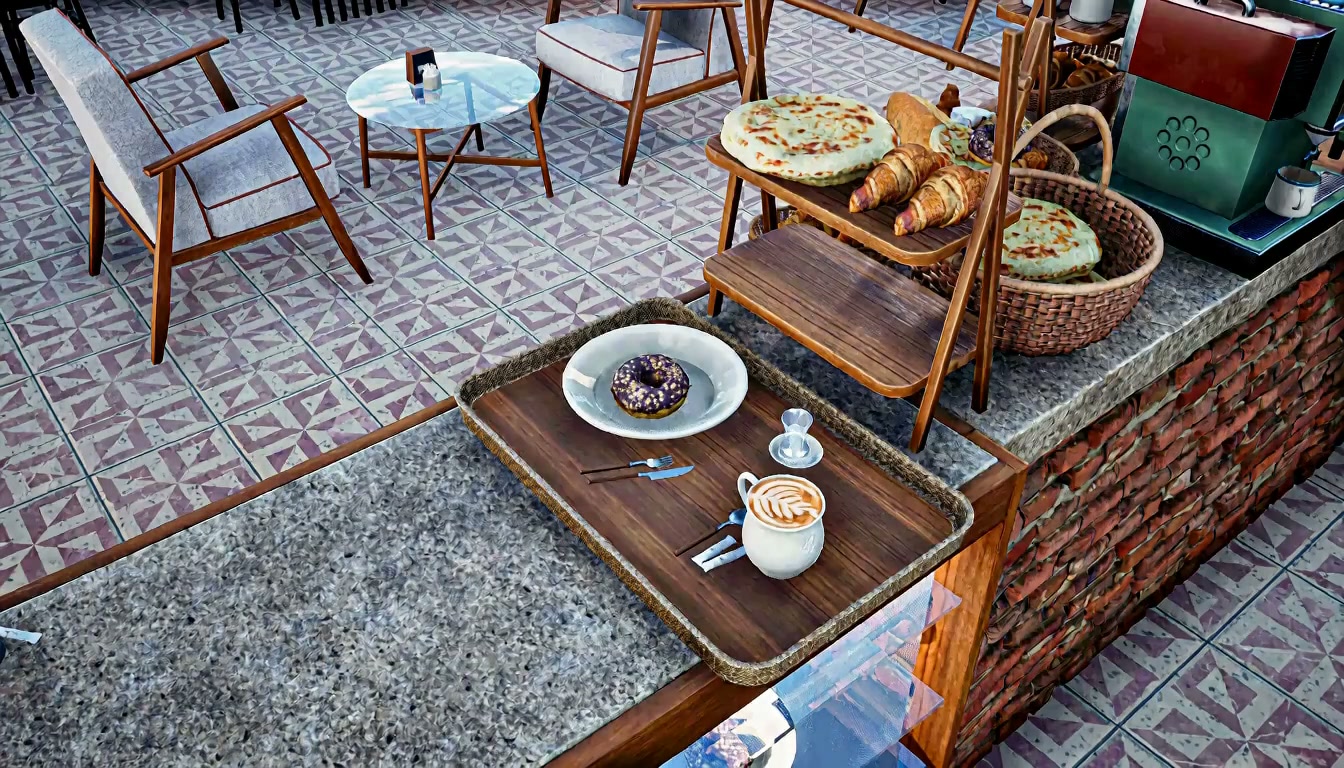}}%
\edef\lynncut{\the\dimexpr.33\wd\lynnbox\relax\space\the\dimexpr.10\ht\lynnbox\relax\space\the\dimexpr.16\wd\lynnbox\relax\space\the\dimexpr.39\ht\lynnbox\relax}%
\edef\lynnshow{\noexpand\includegraphics[trim=\lynncut,clip,width=.199\noexpand\linewidth]}\lynnshow{cw041-control-film-032.jpg}&%
\sbox{\lynnbox}{\includegraphics{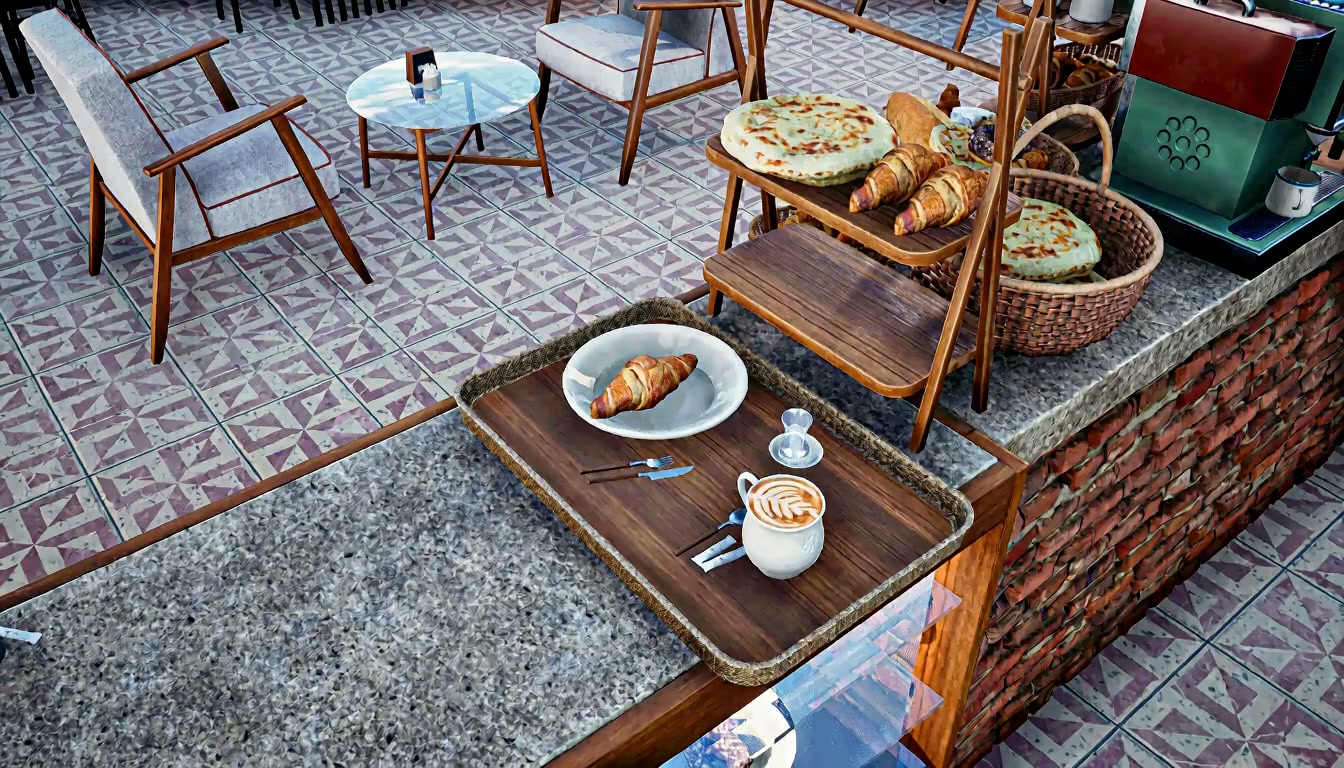}}%
\edef\lynncut{\the\dimexpr.33\wd\lynnbox\relax\space\the\dimexpr.10\ht\lynnbox\relax\space\the\dimexpr.16\wd\lynnbox\relax\space\the\dimexpr.39\ht\lynnbox\relax}%
\edef\lynnshow{\noexpand\includegraphics[trim=\lynncut,clip,width=.199\noexpand\linewidth]}\lynnshow{cw042-control-film-057.jpg}&%
\sbox{\lynnbox}{\includegraphics{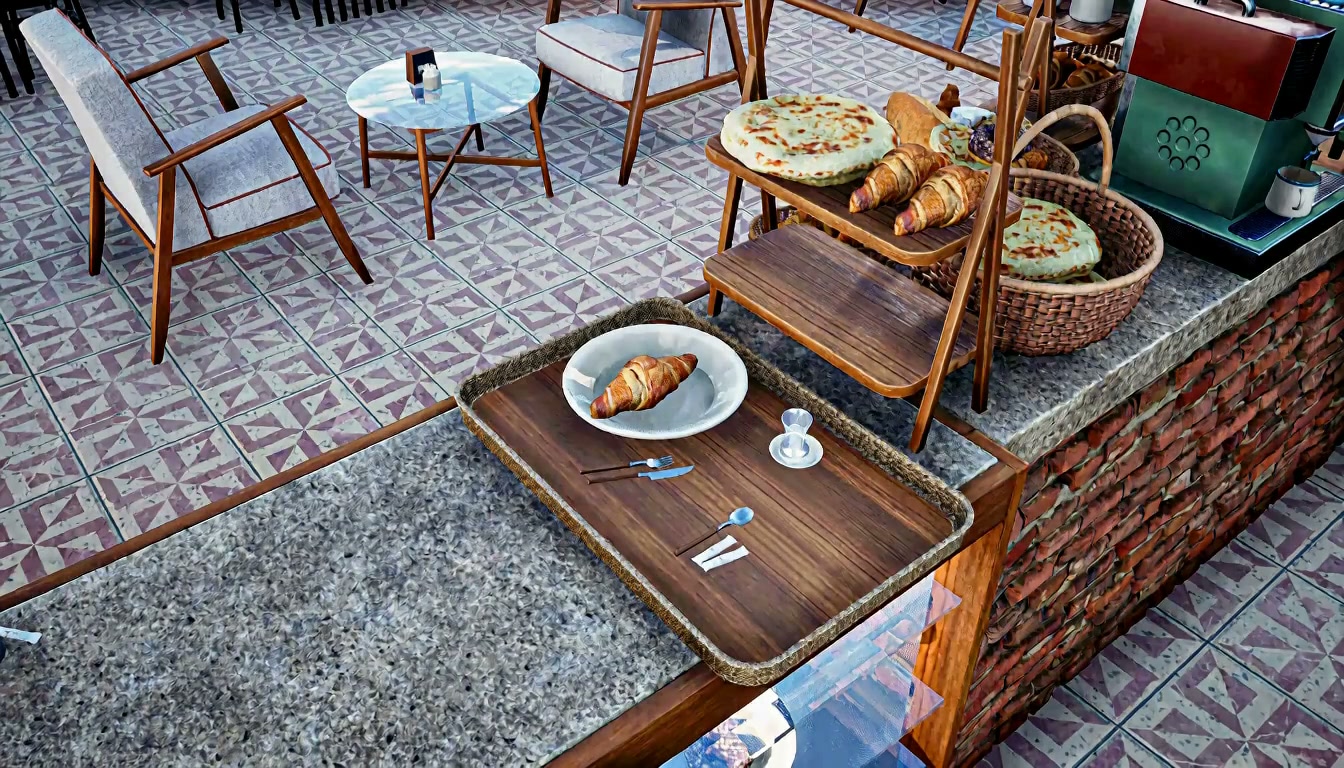}}%
\edef\lynncut{\the\dimexpr.33\wd\lynnbox\relax\space\the\dimexpr.10\ht\lynnbox\relax\space\the\dimexpr.16\wd\lynnbox\relax\space\the\dimexpr.39\ht\lynnbox\relax}%
\edef\lynnshow{\noexpand\includegraphics[trim=\lynncut,clip,width=.199\noexpand\linewidth]}\lynnshow{cw043-control-film-096.jpg}\\
\noalign{\vskip 2pt}
\raisebox{.048\linewidth}{Edited input}&%
\sbox{\lynnbox}{\includegraphics{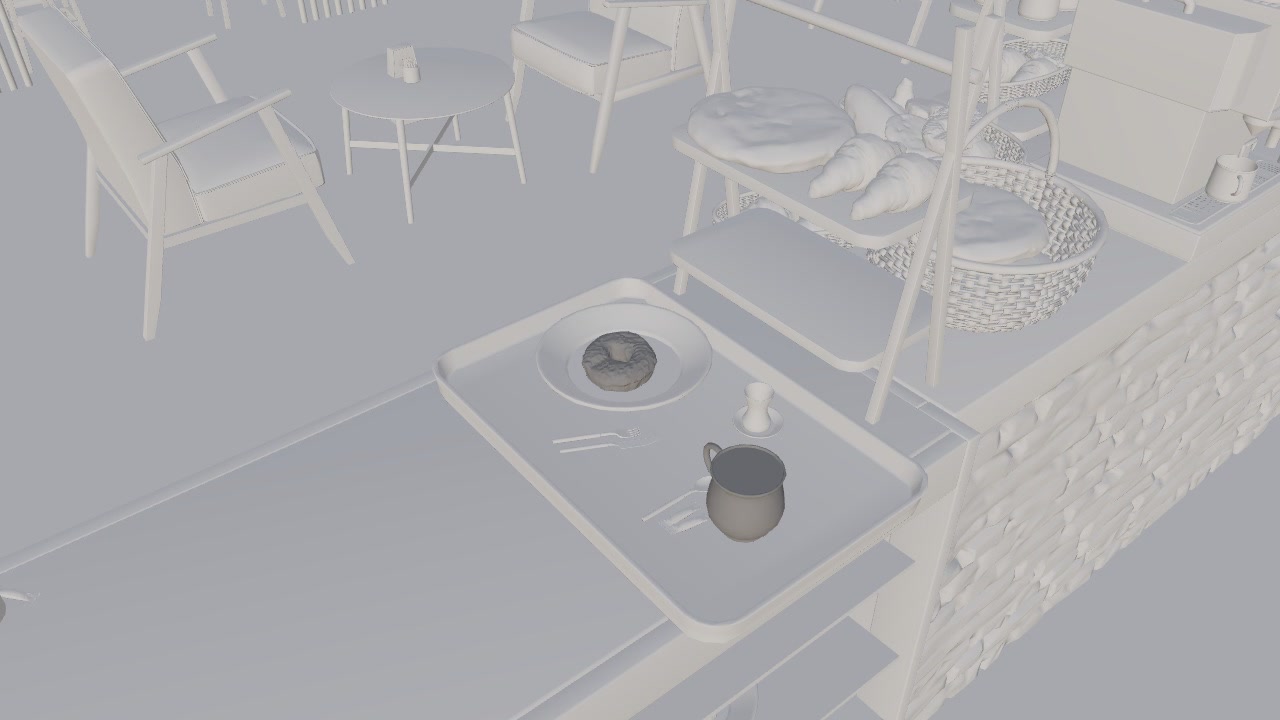}}%
\edef\lynncut{\the\dimexpr.33\wd\lynnbox\relax\space\the\dimexpr.10\ht\lynnbox\relax\space\the\dimexpr.16\wd\lynnbox\relax\space\the\dimexpr.39\ht\lynnbox\relax}%
\edef\lynnshow{\noexpand\includegraphics[trim=\lynncut,clip,width=.199\noexpand\linewidth]}\lynnshow{cw052-edited-guide-000.jpg}&%
\sbox{\lynnbox}{\includegraphics{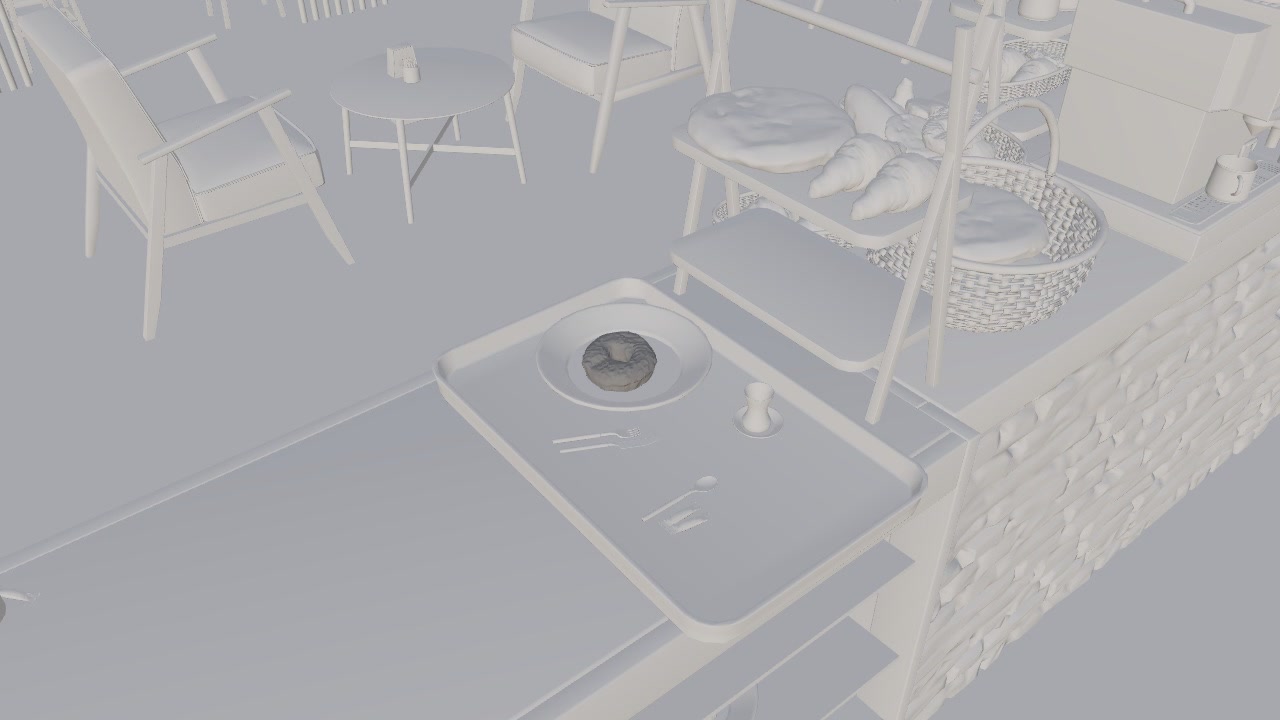}}%
\edef\lynncut{\the\dimexpr.33\wd\lynnbox\relax\space\the\dimexpr.10\ht\lynnbox\relax\space\the\dimexpr.16\wd\lynnbox\relax\space\the\dimexpr.39\ht\lynnbox\relax}%
\edef\lynnshow{\noexpand\includegraphics[trim=\lynncut,clip,width=.199\noexpand\linewidth]}\lynnshow{cw053-edited-guide-032.jpg}&%
\sbox{\lynnbox}{\includegraphics{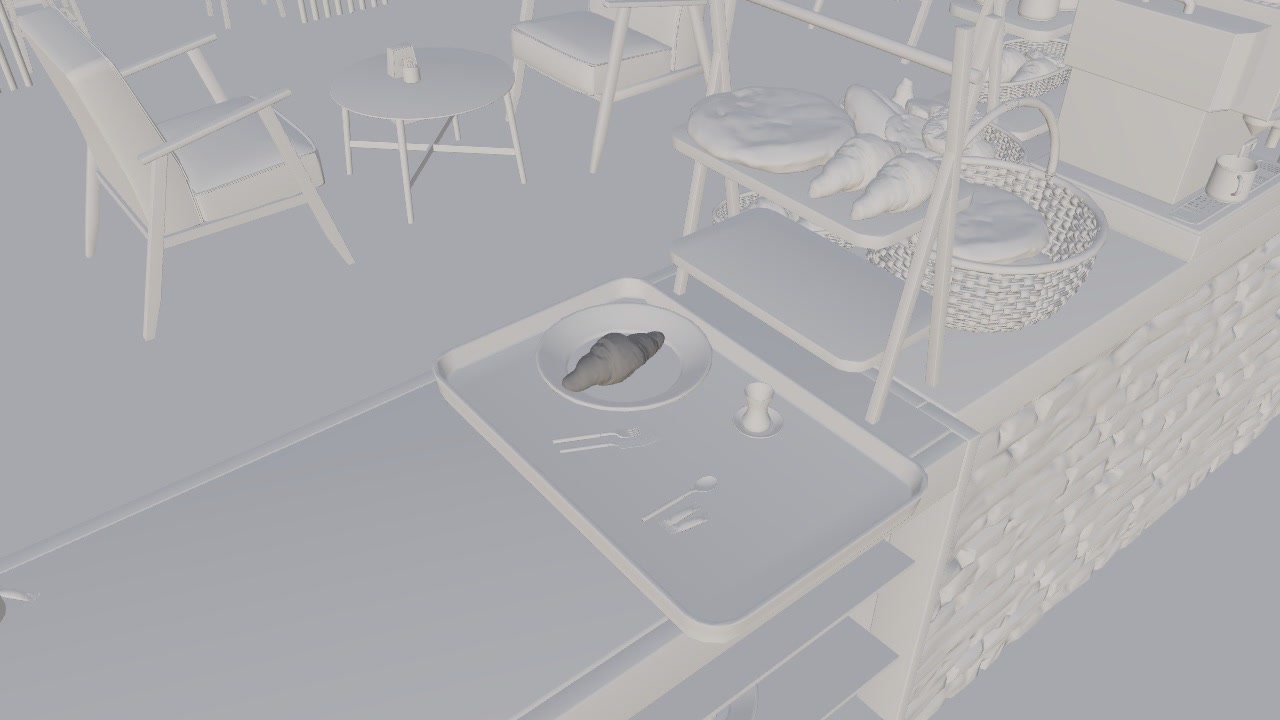}}%
\edef\lynncut{\the\dimexpr.33\wd\lynnbox\relax\space\the\dimexpr.10\ht\lynnbox\relax\space\the\dimexpr.16\wd\lynnbox\relax\space\the\dimexpr.39\ht\lynnbox\relax}%
\edef\lynnshow{\noexpand\includegraphics[trim=\lynncut,clip,width=.199\noexpand\linewidth]}\lynnshow{cw054-edited-guide-057.jpg}&%
\sbox{\lynnbox}{\includegraphics{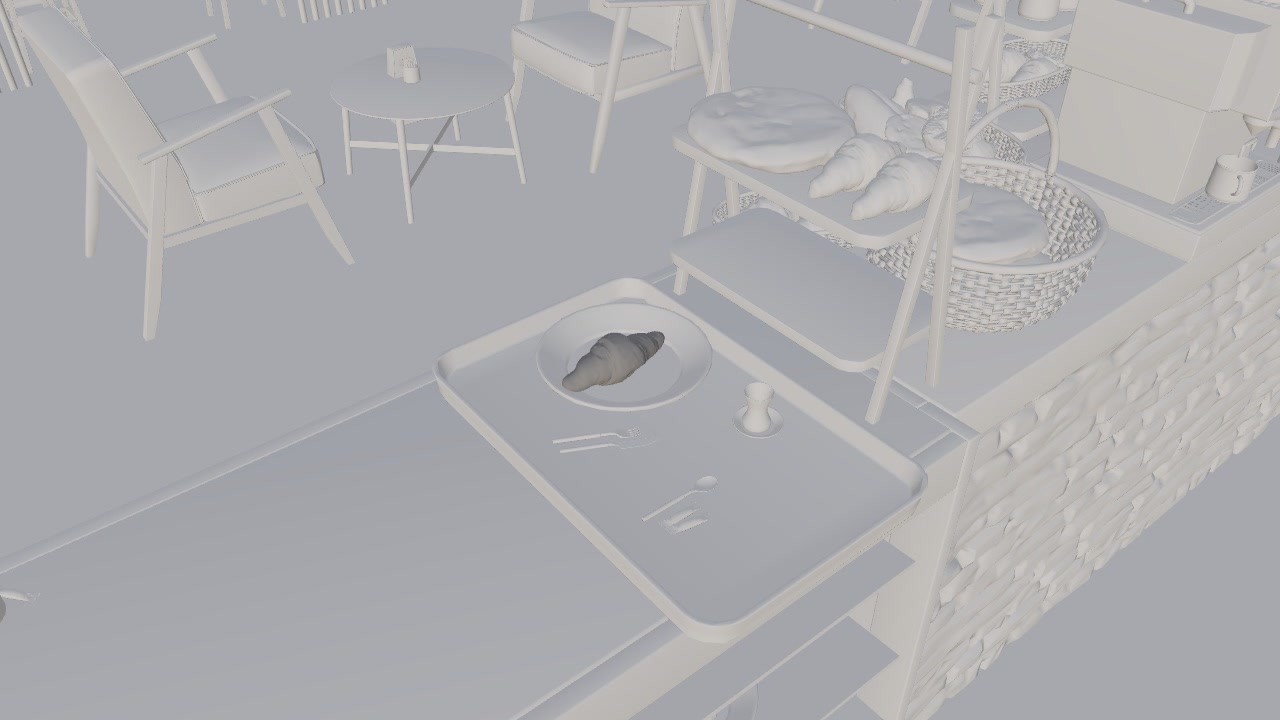}}%
\edef\lynncut{\the\dimexpr.33\wd\lynnbox\relax\space\the\dimexpr.10\ht\lynnbox\relax\space\the\dimexpr.16\wd\lynnbox\relax\space\the\dimexpr.39\ht\lynnbox\relax}%
\edef\lynnshow{\noexpand\includegraphics[trim=\lynncut,clip,width=.199\noexpand\linewidth]}\lynnshow{cw055-edited-guide-096.jpg}\\
\raisebox{.048\linewidth}{Lynn}&%
\sbox{\lynnbox}{\includegraphics{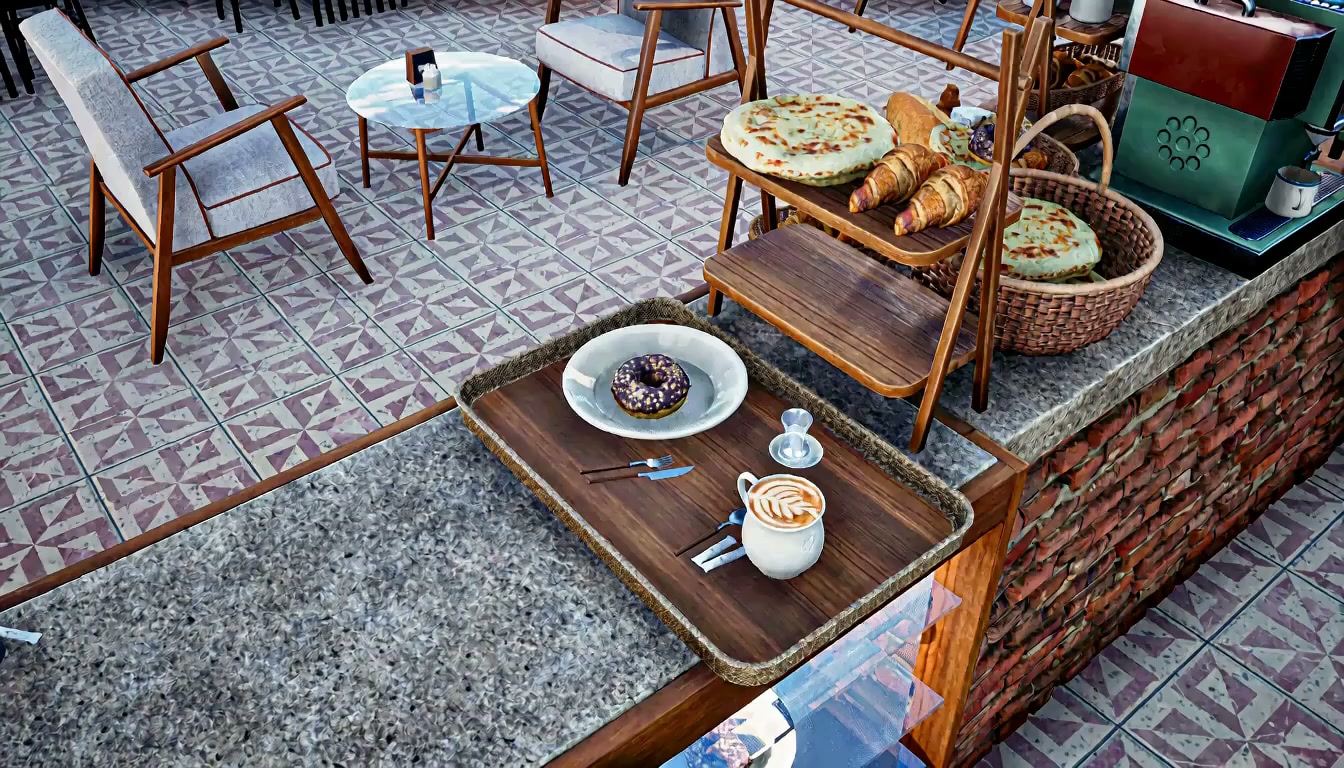}}%
\edef\lynncut{\the\dimexpr.33\wd\lynnbox\relax\space\the\dimexpr.10\ht\lynnbox\relax\space\the\dimexpr.16\wd\lynnbox\relax\space\the\dimexpr.39\ht\lynnbox\relax}%
\edef\lynnshow{\noexpand\includegraphics[trim=\lynncut,clip,width=.199\noexpand\linewidth]}\lynnshow{cw048-edited-film-000.jpg}&%
\sbox{\lynnbox}{\includegraphics{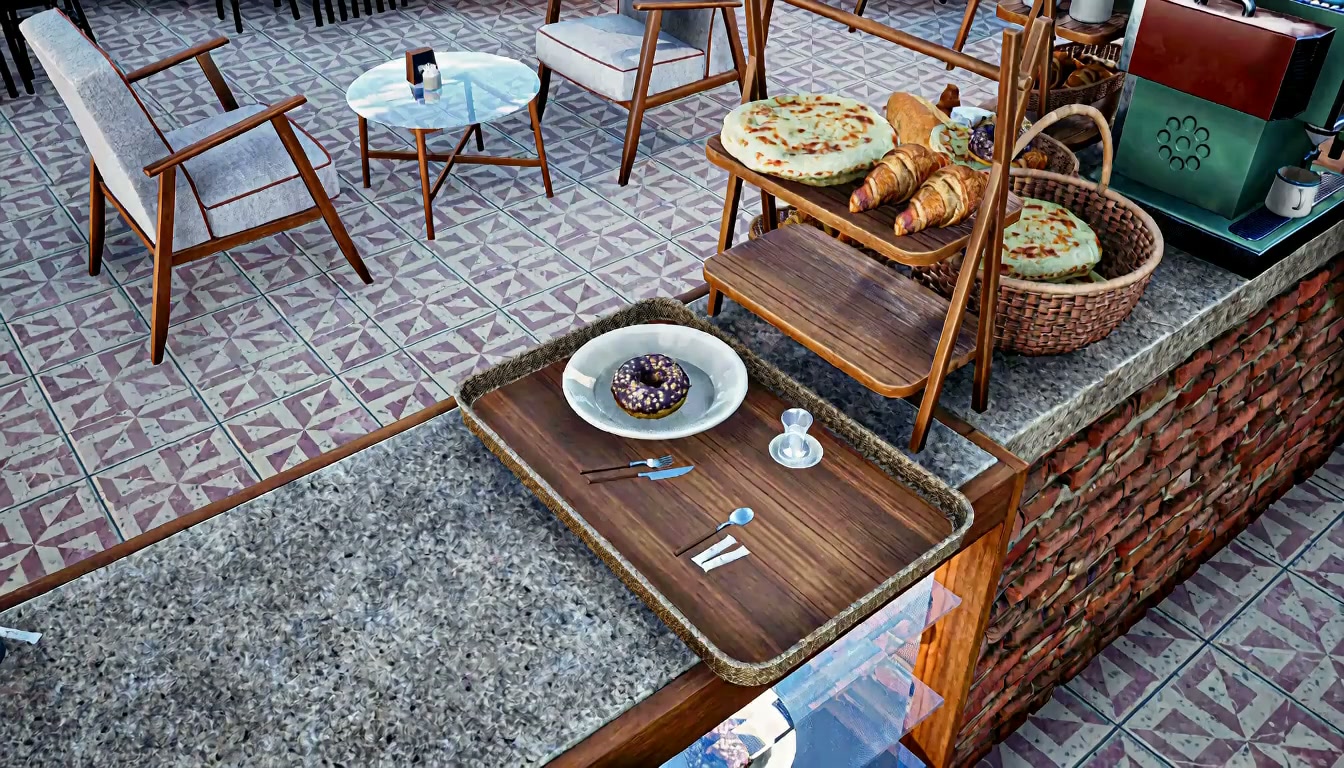}}%
\edef\lynncut{\the\dimexpr.33\wd\lynnbox\relax\space\the\dimexpr.10\ht\lynnbox\relax\space\the\dimexpr.16\wd\lynnbox\relax\space\the\dimexpr.39\ht\lynnbox\relax}%
\edef\lynnshow{\noexpand\includegraphics[trim=\lynncut,clip,width=.199\noexpand\linewidth]}\lynnshow{cw049-edited-film-032.jpg}&%
\sbox{\lynnbox}{\includegraphics{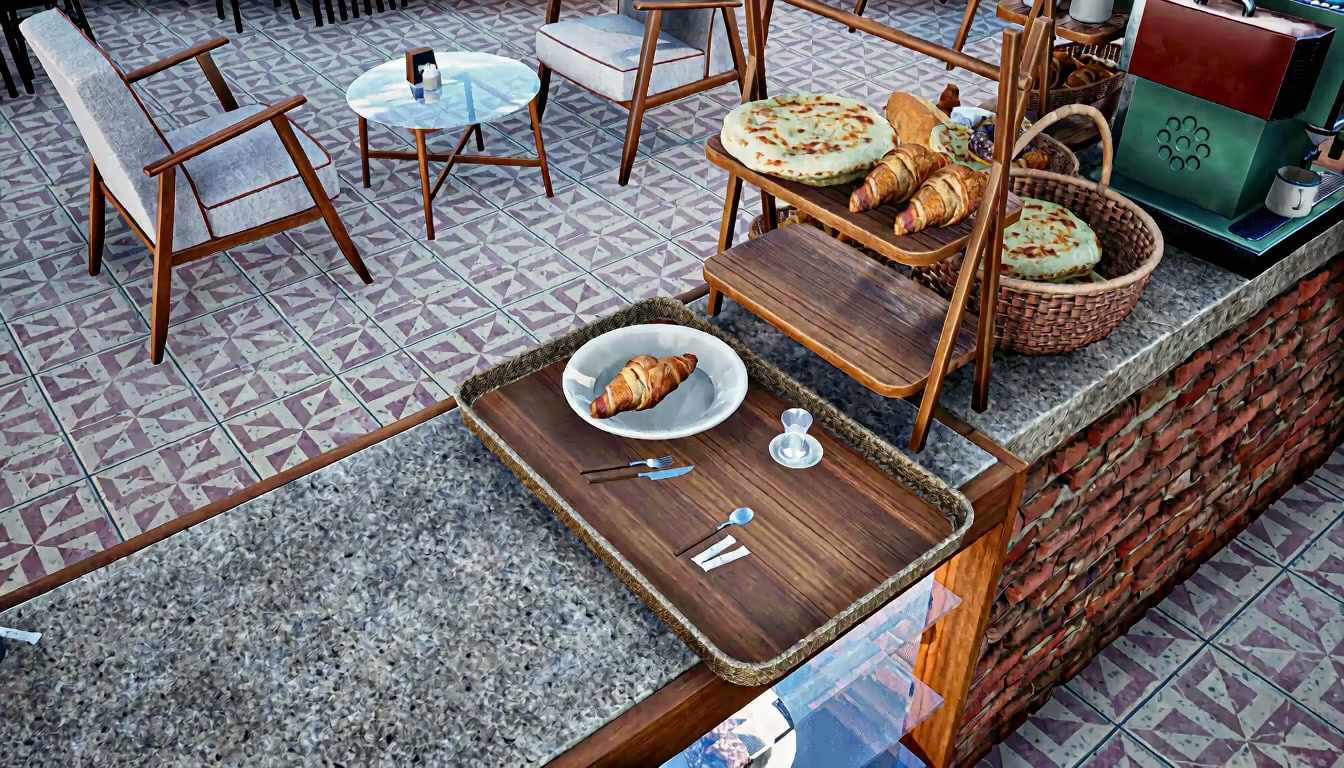}}%
\edef\lynncut{\the\dimexpr.33\wd\lynnbox\relax\space\the\dimexpr.10\ht\lynnbox\relax\space\the\dimexpr.16\wd\lynnbox\relax\space\the\dimexpr.39\ht\lynnbox\relax}%
\edef\lynnshow{\noexpand\includegraphics[trim=\lynncut,clip,width=.199\noexpand\linewidth]}\lynnshow{cw050-edited-film-057.jpg}&%
\sbox{\lynnbox}{\includegraphics{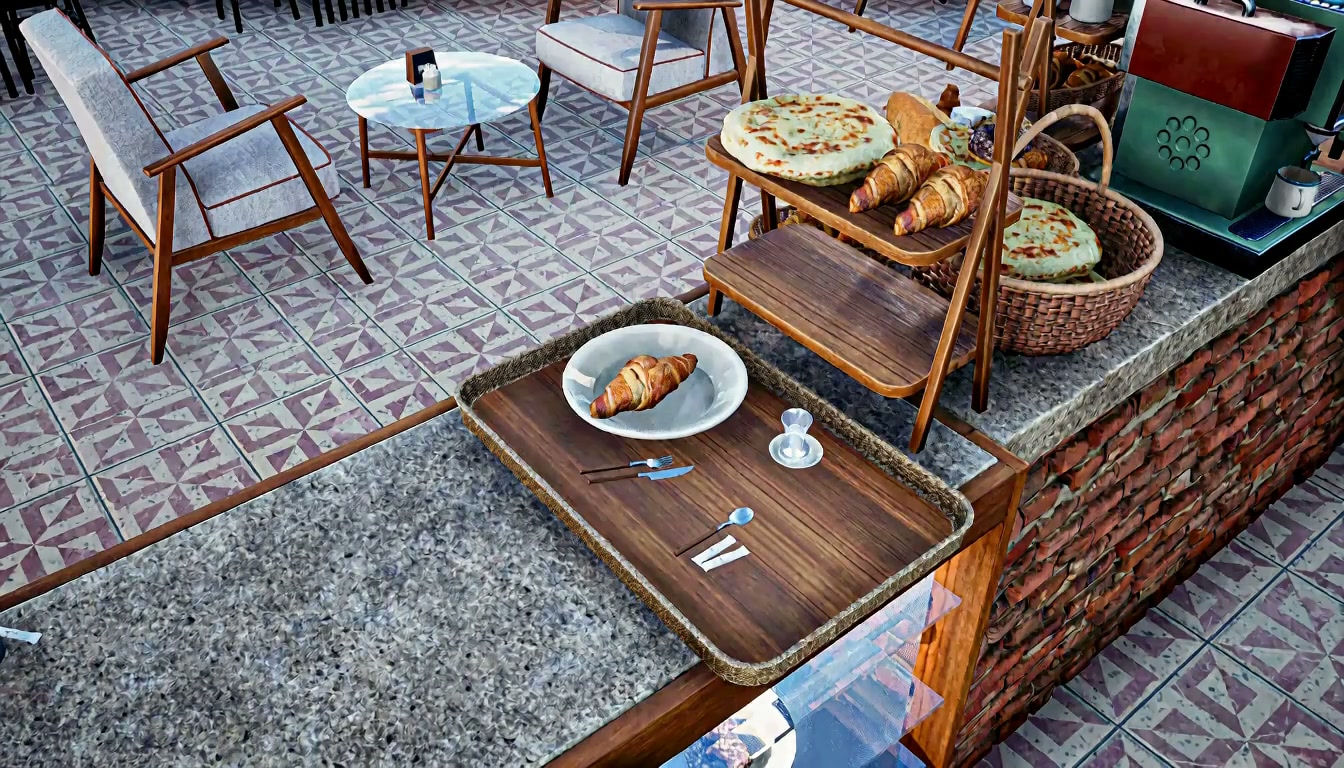}}%
\edef\lynncut{\the\dimexpr.33\wd\lynnbox\relax\space\the\dimexpr.10\ht\lynnbox\relax\space\the\dimexpr.16\wd\lynnbox\relax\space\the\dimexpr.39\ht\lynnbox\relax}%
\edef\lynnshow{\noexpand\includegraphics[trim=\lynncut,clip,width=.199\noexpand\linewidth]}\lynnshow{cw051-edited-film-096.jpg}\\
\end{tabular*}
\end{minipage}\par
\captionof{figure}{\textbf{Order of pastry substitution and coffee removal.} LynnReal-Omni preserves the order in each guide, including the reversed order introduced by the edit. The same relative crop shows the table in frames 0, 32, 57, and 96 at 24\,Hz.}
\label{fig:lynn-p06}
\end{minipage}

\paragraph{Whole-video scores.}
Across ten pairs, Task decreases from 75.86 to 55.66 after intervention ($-20.20$ points $[-30.81,-9.70]$). A separate technical diagnostic based on native BRISQUE, blur, and residuals gives mean pairwise scores of 49.38\% and 50.21\% against 16 commercial videos per setting. The full rubric includes actions beyond the targeted event.

\subsection{Repeated draws on the same ten settings}\label{app:lynn-seeds}
\paragraph{Matched generation conditions.}
The three-seed comparison combines the 20 videos at seed 11 with 40 additional videos at seeds 29 and 47. Each pair shares text, opening, and seed. The draws, questions, and analysis were fixed before reassessment.

\paragraph{Event assessment protocol.}
GPT-6.3 Astra assesses each video separately from ordered grids containing every frame in the observation window at 320 pixels wide. The question and option order remain fixed across all six videos per setting. The guide, prompt, condition, seed, and earlier judgments are withheld. The original GPT-6.2 Astra assessment used crops, dense windows, and additional temporal anchors.

\begin{cwblock}{tab:seed-estimates}{Matched-seed comparisons with LynnReal-Omni. Counts give requested event, specified violation, other outcome, and insufficient evidence, in order. All 60 judgments were resolved. Intervals for the change in violation rate ($\Delta X$, percentage points) resample settings with seeds kept together. The final column conditions on a correct control.}
\begin{tabular*}{\linewidth}{@{\extracolsep{\fill}}lrrrrrr@{}}
\toprule
Subset & Pairs & Control & Edit & $\Delta X$ & 95\% interval & R to X\\
\midrule
All seeds & 30 & 25/5/0/0 & 6/22/2/0 & $+56.67$ & $[26.67,83.33]$ & 18/25 \\
\midrule
11 & 10 & 8/2/0/0 & 2/8/0/0 & $+60.00$ & $[30.00,90.00]$ & 6/8 \\
29 & 10 & 8/2/0/0 & 1/8/1/0 & $+60.00$ & $[30.00,90.00]$ & 6/8 \\
47 & 10 & 9/1/0/0 & 3/6/1/0 & $+50.00$ & $[10.00,90.00]$ & 6/9 \\
29 and 47 & 20 & 17/3/0/0 & 4/14/2/0 & $+55.00$ & $[25.00,85.00]$ & 12/17 \\
\midrule
Primary & 18 & 13/5/0/0 & 3/13/2/0 & $+44.44$ & $[11.11,77.78]$ & 9/13 \\
Calibration & 12 & 12/0/0/0 & 3/9/0/0 & $+75.00$ & $[25.00,100.00]$ & 9/12 \\
\bottomrule
\end{tabular*}
\end{cwblock}

\begin{cwblock}{tab:seed-pairs}{Paired event labels with the control first (\cref{tab:lynn}). The two seed-11 columns assess identical videos. RX denotes a change from the requested event to the specified violation under the common protocol. The last four settings cover calibration events.}
\begin{tabular*}{\linewidth}{@{\extracolsep{\fill}}llccccr@{}}
\toprule
&Original&\multicolumn{3}{c}{Common protocol, seed}&\multicolumn{2}{c}{Common protocol, all seeds}\\
\cmidrule(lr){3-5}\cmidrule(l){6-7}
Setting &11&11&29&47&RX&$\Delta X$ (pp)\\
\midrule
Table reset & RX & RX & XX & RR & 1 & $+33.33$ \\
Door & UO & XX & XX & RX & 1 & $+33.33$ \\
Gate & RX & RX & RX & RX & 3 & $+100.00$ \\
Leaves & RX & RX & RX & RX & 3 & $+100.00$ \\
Lighting & RX & XX & RX & XO & 1 & $+0.00$ \\
Card reader & RO & RR & RO & RR & 0 & $+0.00$ \\
\midrule
Drawer & RX & RX & RX & RX & 3 & $+100.00$ \\
Fan & RR & RR & RR & RR & 0 & $+0.00$ \\
Pastry & RX & RX & RX & RX & 3 & $+100.00$ \\
Cabinet & RX & RX & RX & RX & 3 & $+100.00$ \\
\bottomrule
\end{tabular*}
\end{cwblock}

\paragraph{Pairing and uncertainty.}
We average paired differences in violation rates over seeds within each setting and weight settings equally. Percentile intervals use 10,000 setting-level bootstrap draws. Seven settings per condition yield identical labels across seeds. Hardware varied across batches, and generation order was uncontrolled.

\paragraph{Temporal localization.}
The original and common protocols agree on 16 of 20 seed-11 videos (\cref{tab:seed-pairs}). Among controls satisfying the request, the fraction paired with a violation changes from 7/9 to 6/8. In the lighting task at seed 47, the cited times of 5.3 and 7.25\,s precede the command at 8.5\,s. The recorded label remains \emph{other outcome}.

\subsection{End-to-end results for LynnReal-Omni}
Across 49 settings, untextured agent-generated guides improve Task by $23.36$ points $[17.37,29.31]$ over Direct, averaging available agents within each setting. Textured guidance changes the score by $-2.07$ points $[-4.17,-0.08]$ relative to untextured guidance. On 39 matched scenes the untextured gain is 22.71 points and the texture interval spans zero. In the Opus comparison, 19 pairs used a shared process with the untextured condition first. Excluding them changes both the ordering conditions and the sample. The remaining 30 pairs give a texture difference of $+1.63$ points $[-3.44,7.14]$.
\section{Cross-model evaluation of event labels}\label{app:second}
GPT-6.3 Astra assesses 200 clips, including the 80 intervention videos in \cref{app:human}. For those 80 videos, the model and human evaluators answer the same event questions. Each model assessment uses a neutral question in Chinese and timestamped grids covering every frame of the observation window at 320 pixels wide. We withhold the paired clip and previous responses and collect three judgments per clip.

\paragraph{Aggregation.}
The majority label determines each outcome, with a three-way split classified as unresolved. For the 80 intervention videos, 10,000 paired bootstrap draws of the ten settings preserve both guide conditions and all four generators. A separate end-state assessment uses only the last frame before the deadline (\cref{tab:terminal}).

\begin{cwblock}{tab:repeat}{Automated assessments of the 80 matched videos. Both evaluators distinguish all ten guide pairs. The second evaluator uses majority voting over three assessments. The final column gives the increase in specified violations in percentage points.}
\small
\begin{tabular*}{\linewidth}{@{\extracolsep{\fill}}llrrrrr@{}}
\toprule
Evaluator & Guide & Requested & Violation & Other & Unresolved & Increase [95\% interval]\\
\midrule
GPT-6.2 Astra&Control&40&0&0&0&\\
&Edited&7&31&2&0&$77.5\ [57.5,92.5]$\\
GPT-6.3 Astra&Control&40&0&0&0&\\
&Edited&8&31&1&0&$77.5\ [57.5,92.5]$\\
\bottomrule
\end{tabular*}
\end{cwblock}
\paragraph{Repeatability and cross-model agreement.}
Within GPT-6.3 Astra, all three assessments agree on 79 of 80 videos (Fleiss' $\kappa=0.983$). Only the edited Kling lighting video receives split votes. Individual assessments yield increases of 75.0--77.5 percentage points in the violation rate.

Across model versions, the majority label agrees with GPT-6.2 Astra on all 80 binary violation indicators and 79 four-way labels. The single four-way difference concerns the edited Wan lighting video. GPT-6.3 Astra interprets illumination at 5--6\,s as recovery before the 8.5\,s command, whereas GPT-6.2 Astra identifies no complete recovery of the rear building. Neither identifies the specified violation.

\paragraph{Other events.}
The exploratory sample includes 20 settings from \cref{app:taskaudit} with one clearly observable event question each. Each question covers Direct, both agent-guided conditions, and both guides. Mapping the requested event to pass, the specified violation or another outcome to fail, and insufficient evidence to unresolved reproduces 45 of 60 Task judgments. A question may cover only part of a compound item. Of 39 guide--video pairs with a definite requested event or specified violation in both, 35 agree. None of the 40 unmodified guides exhibits the specified violation.

\paragraph{Process and outcome.}
Final frames can support the requested outcome despite an earlier process error (\cref{sec:conflict,tab:terminal}). Criteria involving a return to an initial state or sustained motion require additional temporal evidence. Among the 31 edited-guide videos with the specified violation, the final frame alone leaves 16 outcomes unresolved.

\paragraph{Direction and timing.}
We measure the fan reversal after the power cut at 2\,s separately from the requirement to stop around 4\,s (\cref{fig:gt-fan}). We subtract the temporal median in a band around the rotor, unwrap the phase of the third angular harmonic of the absolute residual and divide by three to account for the three blades.

\section{Selecting a program for a request}\label{app:selection49}
For each of 49 requests, one to nine programs have complete commercial outputs in both renderings (421 programs in total). A rule gives equal probability to all programs tied for its highest score. Uniform choice includes every eligible program. We average Task over the four generators and weight settings equally.

\begin{cwblock}{tab:selection49}{Expected commercial Task by selection rule. Ties count settings with multiple top programs under each construction measure. Gains compare with uniform choice using paired 95\% scene bootstrap intervals.}
\small
\begin{tabular*}{\linewidth}{@{\extracolsep{\fill}}lrrrrr@{}}
\toprule
& &\multicolumn{2}{c}{Untextured guides}&\multicolumn{2}{c}{Textured guides}\\
\cmidrule(lr){3-4}\cmidrule(l){5-6}
Rule & Ties & Task & Gain [95\% CI] & Task & Gain [95\% CI]\\
\midrule
Uniform & --- & 76.71 & --- & 77.22 & --- \\
Program $W$ & 42 & 83.73 & $+7.02\;[5.01,9.12]$ & 82.12 & $+4.90\;[2.72,6.83]$ \\
Guide task $P_{\rm task}$ & 41 & 83.92 & $+7.21\;[5.28,9.28]$ & 82.38 & $+5.16\;[3.13,7.02]$ \\
Appearance $P_{\rm look}$ & 25 & 81.37 & $+4.66\;[1.91,7.44]$ & 81.17 & $+3.95\;[1.79,6.04]$ \\
Composite $C_s$ & 22 & 85.52 & $+8.81\;[6.72,10.99]$ & 83.19 & $+5.97\;[3.51,8.20]$ \\
\midrule Other-scene Task & --- & 86.95 & $+10.24\;[7.48,12.90]$ & 83.93 & $+6.71\;[4.30,9.10]$ \\
\midrule Hindsight maximum & --- & 91.08 & $+14.37\;[12.57,16.22]$ & 90.44 & $+13.22\;[11.56,14.97]$ \\
\bottomrule
\end{tabular*}
\end{cwblock}

\paragraph{Selection using private benchmark criteria.}
The execution and projection rules use private checks on the programs that supplied the guides. $P$ and $W$ share replay evidence and select identical sets in 33 settings. The two camera checks in $W$ alone yield 83.11 points with untextured guides and 81.07 with textured guides. Adding the remaining checks changes Task by $+0.61$ points $[-0.45,1.87]$ and $+1.05$ $[-0.02,2.10]$, respectively.

\paragraph{Leave-one-scene-out selection and upper bound.}
The leave-one-scene-out rule ranks agents by mean Task on other scenes for the same rendering condition, holding out both access requests together. Whenever multiple candidates are available, this rule selects GPT-6.2 Sol for untextured guides and GPT-6.2 Astra for textured guides. Mean $W$ on other scenes makes the same untextured selections in 45 of 49 settings. Relative to the composite, estimated gains on held-out scenes are $+1.43$ points $[-0.97,3.53]$ and $+0.74$ $[-1.39,3.04]$, respectively. Both intervals span zero. The hindsight maximum uses the target videos' four-generator mean for each rendering, giving an upper limit on this sample.

\paragraph{Unresolved evidence.}
After canceling shared videos, assigning remaining unresolved items against $P$ leaves gains over uniform choice of 3.40 points for untextured guides and 1.02 for textured guides. Under the same sensitivity analysis, the ranges for the incremental benefit of $P$ over $W$ span zero for both renderings. These estimates apply to the available candidate programs.

\section{Geometric detail in untextured guides}\label{app:source-lod}
\paragraph{Matched guides.}
\Cref{fig:geom-effect} illustrates the three renderings. Across twelve settings we hold the program and trajectories fixed for each of three agents (GPT-6.2 Astra, GPT-6.1 Sol, and GLM-5.4). Coarse uses one bounding box per entity. Medium uses up to six boxes for recognizable parts. Both levels share the clock, opening image, camera, lighting, and materials. Fine restores the original untextured rendering and can also change appearance.

\paragraph{Evaluation.}
The primary comparison is Medium minus Coarse. Comparisons involving Fine are exploratory. All ten generators use the same 72 Coarse and Medium agent guides before native preprocessing. The four commercial generators also receive Fine guides and twelve author-built reference programs rendered at all three levels. The 1,008 videos comprise 432 commercial outputs from agent guides, 144 commercial outputs from reference guides, and 432 academic outputs. The Task evaluator sees 48 sampled frames per video, with the guide withheld. We average within settings and then across settings. Pointwise 95\% intervals use 100,000 paired bootstrap resamples of the twelve settings.

\begin{cwblock}{tab:lod-generators}{\textbf{Commercial Task by guide detail.} Each level averages blind Task scores over the same 36 agent programs per generator. Differences use unrounded scores. Brackets give paired 95\% intervals.}
\small
\begin{tabular*}{\linewidth}{@{\extracolsep{\fill}}lrrrrr@{}}
\toprule
Generator & Coarse & Medium & Fine & Medium $-$ Coarse & Fine $-$ Medium\\
\midrule
Kling v4 & 70.90 & 72.65 & 83.26 & $+1.76\;[-2.33,6.51]$ & $+10.60\;[3.55,18.22]$ \\
Seedance 2.5 & 76.12 & 75.51 & 80.88 & $-0.62\;[-4.09,3.28]$ & $+5.37\;[1.60,9.19]$ \\
Wan 3.0 & 69.96 & 70.90 & 73.33 & $+0.93\;[-3.45,6.08]$ & $+2.43\;[-3.58,8.30]$ \\
MiniMax H3 & 60.12 & 61.15 & 62.91 & $+1.03\;[-5.24,7.72]$ & $+1.76\;[-7.09,11.33]$ \\
\midrule Mean & 69.28 & 70.05 & 75.09 & $+0.78\;[-1.89,3.46]$ & $+5.04\;[0.87,9.33]$ \\
\bottomrule
\end{tabular*}
\end{cwblock}

\begin{cwblock}{tab:source-lod}{\textbf{Commercial Task by guide source.} Each source contributes 48 videos per level. The three-agent mean excludes the reference row. Six Fine reference guides were resized for Kling.}
\small
\begin{tabular*}{\linewidth}{@{\extracolsep{\fill}}lrrrrr@{}}
\toprule
Guide source & Coarse & Medium & Fine & Medium $-$ Coarse & Fine $-$ Medium\\
\midrule
GPT-6.2 Astra & 77.44 & 76.65 & 87.71 & $-0.78\;[-6.79,6.17]$ & $+11.06\;[4.49,17.86]$ \\
GPT-6.1 Sol & 76.36 & 78.34 & 78.14 & $+1.98\;[-2.42,5.65]$ & $-0.20\;[-7.04,7.05]$ \\
GLM-5.4 & 54.03 & 55.16 & 59.43 & $+1.13\;[-3.31,6.77]$ & $+4.27\;[-2.51,11.50]$ \\
\midrule Three agents & 69.28 & 70.05 & 75.09 & $+0.78\;[-1.89,3.46]$ & $+5.04\;[0.87,9.33]$ \\
\midrule Reference & 80.76 & 85.79 & 88.70 & $+5.03\;[-1.39,11.12]$ & $+2.90\;[-4.64,11.51]$ \\
\bottomrule
\end{tabular*}
\end{cwblock}

\begin{cwblock}{tab:source-lod-academic}{\textbf{Academic generators under matched geometry changes.} Each generator contributes 36 pairs. The final three columns give Medium minus Coarse by agent. Astra and Sol denote GPT-6.2 Astra and GPT-6.1 Sol.}
\small
\begin{tabular*}{\linewidth}{@{\extracolsep{\fill}}lrrrcrrr@{}}
\toprule
& \multicolumn{2}{c}{Mean Task} & \multicolumn{2}{c}{Medium $-$ Coarse} & \multicolumn{3}{c}{Difference by source}\\
\cmidrule(lr){2-3}\cmidrule(lr){4-5}\cmidrule(lr){6-8}
Generator & Coarse & Medium & Gain & 95\% CI & Astra & Sol & GLM \\
\midrule
LynnReal-Omni & 65.12 & 68.53 & $+3.41$ & $[-2.70,9.73]$ & $+6.90$ & $+6.45$ & $-3.13$ \\
Cosmos 3 Super & 39.81 & 38.60 & $-1.21$ & $[-6.10,2.81]$ & $-2.46$ & $-2.94$ & $+1.77$ \\
Invoker-Render & 49.40 & 46.93 & $-2.47$ & $[-6.82,1.49]$ & $+0.28$ & $-2.15$ & $-5.56$ \\
SolarRenderer & 67.77 & 65.76 & $-2.00$ & $[-6.92,2.59]$ & $-1.16$ & $+1.48$ & $-6.33$ \\
Matrix-Game 4.0 & 44.74 & 45.71 & $+0.97$ & $[-4.90,7.18]$ & $-3.18$ & $+0.27$ & $+5.81$ \\
StreamRender-H3 & 35.50 & 29.12 & $-6.38$ & $[-13.85,0.31]$ & $-9.93$ & $-4.76$ & $-4.45$ \\
\midrule Mean & 50.39 & 49.11 & $-1.28$ & $[-4.28,1.78]$ & $-1.59$ & $-0.28$ & $-1.98$ \\
\bottomrule
\end{tabular*}
\end{cwblock}

\paragraph{Variation across generators and programs.}
Medium minus Coarse ranges from $-6.38$ points for StreamRender-H3 to $+3.41$ for LynnReal-Omni (\cref{tab:lod-generators,tab:source-lod-academic}). The academic minus commercial difference in gains is $-2.06$ points $[-4.87,1.01]$. The data do not establish equivalence between the two levels. All academic generators and Seedance use matched seeds. MiniMax H3 uses distinct seeds.

For Fine minus Medium, the pointwise intervals exclude zero for Kling v4 and Seedance 2.5 (\cref{tab:lod-generators}). Across guide sources, the gain ranges from $-0.20$ for GPT-6.1 Sol to $+11.06$ for GPT-6.2 Astra (\cref{tab:source-lod}). The texture analysis covers a broader set of 421 programs and estimates a different contrast.

\paragraph{Observable geometric changes.} At $320\times180$, the median fraction of pixels changing by at least eight gray levels is 4.73\%. Nine of 36 pairs are below 1\%. The sample excludes the table reset, where the two GLM guides were identical.

\paragraph{Fine-rendering sensitivity.} Fine renderings also change appearance. Of 576 commercial outputs, 192 Fine videos recur in the main study, with nine showing an item-level difference on reassessment. Using the original judgments changes the fine-over-medium gain for three agents from $+5.04$ to $+5.09$ points. The 432 academic videos are distinct from those in the main study.
\section{Separating camera motion from scene changes}\label{app:guide-ablation}
The camera ablation uses one Claude Opus 5.5 program per setting across 36 settings (35 scenes and 138 primary events beyond the opening). \Cref{fig:guide-ablation} illustrates how camera motion and object motion contribute to the observed displacement of an athlete.

\medskip
\begin{minipage}{\linewidth}
\centering
\includegraphics[width=.88\linewidth]{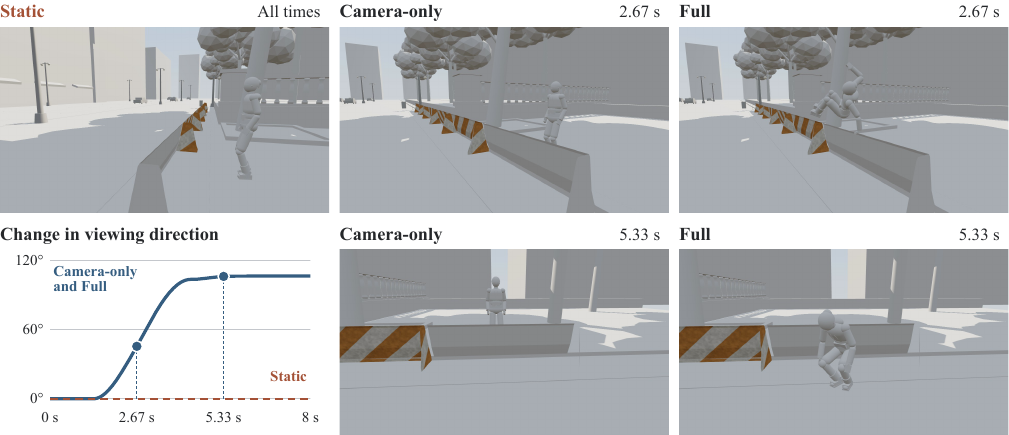}
\captionof{figure}{\textbf{Separating viewpoint changes from a vault.} Static repeats the opening. Camera-only moves the viewpoint around the frozen athlete. Full additionally advances the animation. The curve gives the angle between current and initial viewing axes, with both illustrated times marked.}
\label{fig:guide-ablation}
\end{minipage}

\paragraph{Isolating scene changes.}
Untextured guides are rendered at $1280\times720$ and 24\,Hz. At frame $f$, Full advances the program to $f/24$ seconds. Camera-only applies the same camera transforms and projections to the initial scene, preserving parallax, occlusion, and view-dependent shading. Full adds all programmed scene changes, including lighting and visibility. Static holds both camera and scene fixed. All conditions share the first frame. Verification at 8,286 times establishes matched cameras for Full and Camera-only and unchanged recorded scene state for Camera-only.

\begin{cwblock}{tab:guide-ablation-inputs}{Guide equivalence before generator preprocessing. File identity and comparison of decoded frames yield the same groups.}
\small
\begin{tabular*}{\linewidth}{@{\extracolsep{\fill}}lrrrr@{}}
\toprule
Guide files & Settings & Scenes & Primary items & Frames per guide condition\\
\midrule
Static $=$ Camera-only & 14 & 14 & 54 & 2,938\\
Camera-only $=$ Full & 4 & 4 & 14 & 1,068\\
All three distinct & 18 & 17 & 70 & 4,280\\
\midrule
Total & 36 & 35 & 138 & 8,286\\
\bottomrule
\end{tabular*}
\end{cwblock}

The full comparison retains all settings, including four where Full and Camera-only coincide. Restricting to distinct inputs leaves 32 settings, 31 scenes, and 124 items.

\Needspace{10\baselineskip}
\subsection{Matched generation and automated evaluation}
\label{app:guide-scores}
Per generator, 108 guided conditions yield 90 distinct guided videos because identical inputs share an output and judgment. Adding 36 Direct videos gives 126 distinct videos for 144 conditions. Only nine LynnReal-Omni Direct videos overlap earlier outputs. Both systems use seed 11 at $1344\times768$ and 24\,Hz.

\paragraph{Inputs.}
Within each generator and setting, the three guided conditions share a prompt, interface, and opening. LynnReal-Omni uses the public Chinese request. MiniMax H3 follows the prompt setup in \cref{app:inputs}. H3 uses 50 steps and the smallest $17k+5$ frames covering the guide. The commercial comparison rounds up to whole seconds first, adding 17 frames in three settings. Scoring excludes padding.

\paragraph{Scoring.}
GPT-6.3 Astra assesses each video using the opening, rubric, and 48 timestamped frames. The same masking procedure removes references to the input condition from every rubric. Labels and guides are withheld, although appearance may reveal the condition. Events use Task windows, six of which differ from fidelity windows. Full Task uses 212 checks per condition after excluding the billiard relay, with half weight for the opening.

\begin{cwblock}{tab:guide-metrics}{Differences in points computed before rounding. Brackets are pointwise 95\% intervals from 10,000 paired scene resamples. The two access requests stay together.}
\begin{tabular*}{\linewidth}{@{\extracolsep{\fill}}lrrrr@{}}
\toprule
Difference & Events & Task & Opening & Camera path\\
\midrule
\multicolumn{5}{@{}l}{\textbf{LynnReal-Omni}}\\
Full $-$ Camera-only & $+34.95\ [23.60,46.53]$ & $+27.55\ [17.35,37.96]$ & $-2.78\ [-8.57,0.00]$ & $+16.67\ [0.00,34.29]$\\
Camera-only $-$ Static & $+1.25\ [-5.32,8.54]$ & $+2.42\ [-3.03,8.21]$ & $-11.11\ [-22.22,-2.70]$ & $+15.28\ [0.00,30.77]$\\
Full $-$ Static & $+36.20\ [25.66,46.57]$ & $+29.97\ [21.66,38.53]$ & $-13.89\ [-25.71,-2.86]$ & $+31.94\ [15.71,48.61]$\\
Full $-$ Direct & $+36.62\ [25.49,47.22]$ & $+29.89\ [20.71,38.50]$ & $-22.22\ [-37.14,-8.57]$ & $+33.33\ [14.29,51.39]$\\
Camera-only $-$ Direct & $+1.67\ [-9.26,11.64]$ & $+2.34\ [-7.62,11.53]$ & $-19.44\ [-33.33,-8.11]$ & $+16.67\ [-2.86,36.11]$\\
Static $-$ Direct & $+0.42\ [-8.06,8.01]$ & $-0.08\ [-7.44,6.28]$ & $-8.33\ [-18.92,0.00]$ & $+1.39\ [-13.51,16.67]$\\
\midrule
\multicolumn{5}{@{}l}{\textbf{MiniMax H3}}\\
Full $-$ Camera-only & $+26.34\ [16.57,35.95]$ & $+18.78\ [11.30,26.17]$ & $-8.33\ [-18.42,0.00]$ & $+8.33\ [-2.86,20.00]$\\
Camera-only $-$ Static & $+6.90\ [0.28,13.91]$ & $+8.19\ [2.15,14.71]$ & $+11.11\ [2.70,22.22]$ & $+11.11\ [-2.86,26.32]$\\
Full $-$ Static & $+33.24\ [24.62,41.48]$ & $+26.97\ [20.43,33.39]$ & $+2.78\ [-8.57,14.29]$ & $+19.44\ [8.33,33.33]$\\
Full $-$ Direct & $+28.84\ [18.14,39.01]$ & $+22.68\ [13.44,31.67]$ & $-2.78\ [-20.00,15.39]$ & $+15.28\ [0.00,31.08]$\\
Camera-only $-$ Direct & $+2.50\ [-6.36,11.64]$ & $+3.90\ [-3.43,11.69]$ & $+5.56\ [-11.43,22.22]$ & $+6.94\ [-8.57,22.22]$\\
Static $-$ Direct & $-4.40\ [-11.57,2.43]$ & $-4.29\ [-10.28,1.41]$ & $-5.56\ [-22.86,11.11]$ & $-4.17\ [-17.14,8.33]$\\
\bottomrule
\end{tabular*}
\end{cwblock}

\paragraph{Guide-only diagnostic.} Neutral questions on the same frame schedule identify camera changes in 22 of 36 guides for both Full and Camera-only and in none for Static. Of 122 distinct event windows, 102 show scene changes for Full and none for either frozen condition. This diagnostic includes changes unrelated to the target action and is separate from eligibility and event scoring.

\subsection{Paired estimates and sensitivity}
\label{app:guide-paired}
We average event scores within settings and weight settings equally. The primary contrast for this ablation is Full minus Camera-only on H3. The cross-generator comparison subtracts the corresponding LynnReal-Omni gain within each setting. Resampling retains both systems and all conditions together.

\begin{cwblock}{tab:guide-groups}{Full minus Camera-only in overlapping groups. Orientation or projection alone can change a camera record. Mesh transform changes are program properties, with no requirement that the target action succeeds.}
\setlength{\tabcolsep}{1.4pt}
\begin{tabular*}{\linewidth}{@{\extracolsep{\fill}}lrrrr@{}}
\toprule
Group & Settings / scenes / items & Lynn & H3 & H3 $-$ Lynn\\
\midrule
All settings & 36 / 35 / 138 & $+34.95\ [23.60,46.53]$ & $+26.34\ [16.57,35.95]$ & $-8.61\ [-20.86,2.98]$\\
Fixed camera & 14 / 14 / 54 & $+36.31\ [18.75,52.38]$ & $+38.15\ [24.40,51.85]$ & $+1.85\ [-14.58,19.40]$\\
Changing camera & 22 / 21 / 84 & $+34.09\ [18.75,49.92]$ & $+18.83\ [6.96,31.01]$ & $-15.27\ [-31.67,0.65]$\\
Distinct paired inputs & 32 / 31 / 124 & $+39.32\ [26.93,51.24]$ & $+29.64\ [19.19,39.98]$ & $-9.69\ [-23.58,3.59]$\\
Three distinct guides & 18 / 17 / 70 & $+41.67\ [24.17,58.68]$ & $+23.01\ [8.97,37.13]$ & $-18.66\ [-38.82,-0.14]$\\
Mesh transform changes & 30 / 29 / 117 & $+42.22\ [29.42,54.31]$ & $+31.61\ [21.03,42.06]$ & $-10.61\ [-25.05,3.60]$\\
\bottomrule
\end{tabular*}
\end{cwblock}

Full improves on Camera-only in 22 settings for H3 and 26 for LynnReal-Omni, with three declines each and 20 shared improvements. For the 18 settings with three distinct guides, the H3 minus LynnReal-Omni difference in gains is $-18.66$ points $[-38.82,-0.14]$ (exploratory pointwise interval without multiplicity adjustment). On the 22 settings with camera motion, Camera-only improves on Static by $11.29$ points for H3 $[0.24,21.59]$ and $2.05$ for LynnReal-Omni $[-8.77,13.77]$.

\begin{cwblock}{tab:guide-bounds}{Event gains with equal event weights (95\% interval), omitting one scene at a time, or varying unresolved credit from 0 to 100 independently or consistently across reused readings. Shared verdicts cancel in a tied pair.}
\small
\begin{tabular*}{\linewidth}{@{\extracolsep{\fill}}lrrrr@{}}
\toprule
Contrast & Events equally weighted & Omit one scene & Vary cells & Tie shared readings\\
\midrule
LynnReal-Omni & $+34.42\ [23.01,45.93]$ & $[33.10,38.11]$ & $[24.95,44.95]$ & $[25.65,44.26]$\\
MiniMax-H3 & $+25.72\ [15.65,35.77]$ & $[24.71,27.81]$ & $[18.10,34.58]$ & $[19.49,33.19]$\\
H3 $-$ Lynn & $-8.70\ [-21.11,3.57]$ & $[-11.69,-6.00]$ & $[-26.85,9.63]$ & $[-24.77,7.55]$\\
\bottomrule
\end{tabular*}
\end{cwblock}
Both mean gains remain positive under either rule for unresolved judgments. Among events failing with Camera-only, 36 of 74 pass with Full for H3 and 46 of 77 for LynnReal-Omni. Transitions from pass to failure occur for five of 54 events and three of 47, respectively.

\paragraph{Sensitivity to evaluation conditions.}
Restricting the analysis to the 31 settings with matched evaluation conditions for both H3 videos yields a mean gain of $24.78$ points $[14.83,35.28]$ for H3 and $31.88$ $[19.53,44.50]$ for LynnReal-Omni. The difference in gains remains uncertain ($-7.10$ points, $[-20.19,5.47]$).
\section{Human judgments of event violations and Task gains}
\label{app:human}

\subsection{Human evaluation protocol}
We asked whether human evaluators also observed more violations after single-event edits and higher mean Task scores with agent guides (\cref{sec:human}). The two comparisons use different samples (\cref{tab:human-samples}). Human ratings do not enter the benchmark scores.

\begin{cwblock}{tab:human-samples}{\textbf{Human evaluation samples.} Each setting contributes one matched pair or triple per generator. The last column counts individual responses across all evaluators.}
\small\renewcommand{\arraystretch}{1.18}
\begin{tabular*}{\linewidth}{@{\extracolsep{\fill}}lrrrrrr@{}}
\toprule
Comparison & Settings & Generators & Matched sets & Videos & Raters per video & Responses\\
\midrule
Event violations & 10 & 4 & 40 pairs & 80 & 7 & 560\\
Task gains & 49 & 4 & 196 triples & 588 & 5 & 2,940\\
\bottomrule
\end{tabular*}
\end{cwblock}

\paragraph{Intervention panel.}
Seven external evaluators answered the same four-option question as GPT-6.2 Astra for each video (\cref{app:edits}). We withheld the generator name, guide condition, and automated label. The options distinguish the requested event (R), the specified violation (X), another outcome or absence (O), and insufficient evidence (U). The seven evaluators answered 20 to 23 questions correctly on 24 separate qualification clips. We retained all qualified evaluators.

\paragraph{Recruitment and consent.}
The intervention panel was recruited via Prolific. Evaluators received \$18 per hour and gave informed consent under institutional review approval IRB-2026-041. No member of the author team served on this panel.

\subsection{Sampling and statistical analysis}
\paragraph{Event violations.}
The ten settings and four generators yield 40 matched pairs of control and edited-guide videos (\cref{tab:errors}). Each of the seven evaluators judged both videos in every pair, giving 280 votes per condition. Our primary measure is the share of votes for X. We also count videos on which a majority chose X.

\paragraph{Label agreement.}
We compare all four response options. Human--human agreement counts matching pairs of votes within each video (21 unordered pairs per video, 1,680 in total). Human--automated agreement compares each of the 560 individual votes with the corresponding GPT-6.2 Astra label. A separate comparison uses one majority label per video. We also report two measures of chance-corrected agreement among human evaluators, nominal Krippendorff's $\alpha$ and Gwet's AC1.

\paragraph{Uncertainty.}
We use 10,000 bootstrap draws with the evaluator panel held fixed (seed 20261220). For agreement rates we resample videos with all seven votes together. To account for shared settings we also resample the ten settings, keeping all four generators and both conditions together. We use these setting-level intervals for the change in the share of X votes and for the difference between agreement rates.

\Needspace{20\baselineskip}
\subsection{Event-level judgments}
\label{app:human-events}
\paragraph{Individual votes.}
Human evaluators chose X in 19 of 280 judgments on controls (6.8\%) and 200 of 280 judgments on videos from edited guides (71.4\%). The increase was 64.6 percentage points (95\% CI $[57.9,70.4]$ from resampling settings). All seven evaluators recorded an increase, ranging from 62.5 to 65.0 percentage points.

\begin{cwblock}{tab:human-full}{\textbf{Agreement on the four event labels.} The first three columns of estimates give percentages. Brackets show 95\% intervals from resampling videos. For the majority comparison, parentheses give counts of videos. The last two columns measure agreement among human evaluators.}
\small
\renewcommand{\arraystretch}{1.18}
\begin{tabular*}{\linewidth}{@{\extracolsep{\fill}}lrrrrr@{}}
\toprule
Guide & Human--human & Human--automated & Majority--automated & $\alpha$ & AC1\\
\midrule
Control & 92.9 [86.9, 97.6] & 93.2 [87.1, 97.9] & 97.5 (39/40) & 0.44 & 0.93\\
Edited & 92.6 [87.1, 97.4] & 83.9 [72.1, 93.6] & 82.5 (33/40) & 0.83 & 0.91\\
\midrule
Overall & 92.7 [88.9, 96.2] & 88.6 [82.0, 94.5] & 90.0 (72/80) & 0.86 & 0.91\\
\bottomrule
\end{tabular*}
\end{cwblock}

\paragraph{Label agreement.}
Human votes matched GPT-6.2 Astra in 496 of 560 judgments (88.6\%). Human evaluators agreed in 1,558 of 1,680 pairs of votes (92.7\%). The difference, computed before rounding, was $-4.2$ percentage points (95\% CI $[-7.0,-1.7]$ from resampling settings). Human--automated agreement was lower on videos from edited guides than on controls (\cref{tab:human-full}). On controls, 93.2\% of votes favored R. This concentration in one category helps explain why $\alpha$ was lower on controls despite similar raw agreement among humans.

\paragraph{Video majorities.}
Aggregating the votes to a single label per video gives an increase of 70.0 percentage points in the share labeled X (1/40 to 29/40). The corresponding increase for GPT-6.2 Astra was 77.5 percentage points (0/40 to 31/40). The human majority and GPT-6.2 Astra both chose X for 27 videos (\cref{tab:human-confusion}).

\begin{cwblock}{tab:human-confusion}{\textbf{Event labels on the 80 intervention videos.} Rows give the human majority and columns give the GPT-6.2 Astra label. The diagonal contains 72 agreements (unweighted Cohen's $\kappa=0.80$).}
\small\renewcommand{\arraystretch}{1.18}
\begin{tabular*}{\linewidth}{@{\extracolsep{\fill}}lrrrrr@{}}
\toprule
Human majority & R & X & O & U & Total\\
\midrule
R & 44 & 3 & 1 & 0 & 48\\
X & 3 & 27 & 0 & 0 & 30\\
O & 0 & 1 & 1 & 0 & 2\\
U & 0 & 0 & 0 & 0 & 0\\
\midrule
Total & 47 & 31 & 2 & 0 & 80\\
\bottomrule
\end{tabular*}
\end{cwblock}

\subsection{End-to-end evaluation}
\label{app:human-paired}
We sampled one available program uniformly per setting and sent both renderings to each of four generators. Each of five external evaluators scored all 588 videos. To estimate gains, we matched each Direct video from \cref{tab:gain} with the two guided outputs for the same setting and generator, yielding 196 triples.

\paragraph{Paired gains.}
We compare human and automated Task scores on the same videos (\cref{tab:human}). The 196 Direct videos yield the same automated baseline as in \cref{tab:gain} (51.16 points, rounded here to 51.2). The guided means in that table average over all 421 programs. Here they use only the 49 sampled programs. We resample whole scenes jointly for both evaluations, retaining all three conditions, all four generators, and both requests for the access-control scene.

\paragraph{Interpretation.}
Human scores averaged 1.6 to 1.8 points higher than automated scores across the three conditions. These offsets largely cancel when we subtract Direct. Both evaluations show a positive mean gain with untextured agent guides. The interval for the difference in gains still allows a gap of several points. The comparison does not establish agreement on individual video scores or resolve close generator rankings.
\clearpage
\begingroup\setlength{\medskipamount}{5pt}\captionsetup{font=footnotesize,skip=3pt}\setlength{\parskip}{2pt}\renewcommand{\arraystretch}{1.14}
\section{Completion of primary event sequences}\label{app:completion}
This post hoc analysis covers 138 primary events, excluding opening, camera, and calibration checks. A setting passes if all its events pass and fails if any fail. The rest remain unresolved. Task scores are unchanged.

\begin{cwblock}{tab:completion-models}{\textbf{Event completion by system.} The first block evaluates execution ($W$) of the submitted programs. The second evaluates videos generated from fixed untextured reference guides. The two blocks use separate inputs.}
\renewcommand{\arraystretch}{1.07}
\begin{tabular*}{\linewidth}{@{\extracolsep{\fill}}lrrrrrr@{}}
\toprule
&\multicolumn{3}{c}{Settings (36)}&\multicolumn{3}{c}{Individual events (138)}\\
\cmidrule(lr){2-4}\cmidrule(l){5-7}
Coding agent & All pass & Any fail & Unresolved & Pass & Fail & Unresolved\\
\midrule
GPT-6.3 Astra & 28 & 0 & 8 & 125 & 0 & 13 \\
GPT-6.2 Astra & 29 & 0 & 7 & 128 & 0 & 10 \\
GPT-6.2 Sol & 20 & 2 & 14 & 109 & 2 & 27 \\
GPT-6.1 Sol & 25 & 6 & 5 & 117 & 9 & 12 \\
Opus 5.5 & 21 & 8 & 7 & 109 & 8 & 21 \\
DeepSeek 1214 & 13 & 5 & 18 & 94 & 5 & 39 \\
Qwen4-Max & 15 & 8 & 13 & 103 & 10 & 25 \\
MiniMax-M4 & 18 & 9 & 9 & 99 & 11 & 28 \\
HY4 & 10 & 13 & 13 & 86 & 17 & 35 \\
DeepSeek 1017 & 11 & 16 & 9 & 88 & 25 & 25 \\
Kimi K3.1 Pro & 11 & 19 & 6 & 85 & 29 & 24 \\
GLM-5.4 & 10 & 18 & 8 & 82 & 32 & 24 \\
\midrule
Video generator & All pass & Any fail & Unresolved & Pass & Fail & Unresolved\\
\midrule
Kling v4 & 21 & 6 & 9 & 113 & 9 & 16 \\
Seedance 2.5 & 19 & 9 & 8 & 112 & 11 & 15 \\
Wan 3.0 & 16 & 12 & 8 & 107 & 13 & 18 \\
MiniMax H3 & 15 & 13 & 8 & 100 & 27 & 11 \\
SolarRenderer & 21 & 4 & 11 & 118 & 5 & 15 \\
Invoker-Render & 15 & 13 & 8 & 106 & 19 & 13 \\
Cosmos 3 Super & 13 & 15 & 8 & 97 & 28 & 13 \\
LynnReal-Omni & 14 & 18 & 4 & 102 & 29 & 7 \\
Matrix-Game 4.0 & 3 & 22 & 11 & 53 & 47 & 38 \\
StreamRender-H3 & 4 & 27 & 5 & 66 & 60 & 12 \\
\bottomrule
\end{tabular*}
\end{cwblock}

GPT-6.3 Astra completes all events in 28 settings, with eight unresolved. GPT-6.1 Sol completes 25, with six failures and five unresolved settings (\cref{tab:completion-models}).

\begin{cwblock}{tab:completion-pipelines}{\textbf{Mean share of videos by outcome (\%).} Each generator contributes 36 Direct videos, 315 from agent-built guides, and 36 from reference guides. Both guide sources are untextured. We average over available programs within each setting, then weight settings and generators equally. The first four form the primary comparison.}
\renewcommand{\arraystretch}{1.08}\begin{tabular*}{\linewidth}{@{\extracolsep{\fill}}lrrrrrrrrr@{}}
\toprule
&\multicolumn{3}{c}{Direct}&\multicolumn{3}{c}{Agent-generated guides}&\multicolumn{3}{c}{Reference guides}\\
\cmidrule(lr){2-4}\cmidrule(lr){5-7}\cmidrule(l){8-10}
Generator & All pass & Any fail & Unresolved & All pass & Any fail & Unresolved & All pass & Any fail & Unresolved\\
\midrule
Kling v4 & 8.33 & 88.89 & 2.78 & 36.07 & 43.63 & 20.29 & 58.33 & 16.67 & 25.00 \\
Seedance 2.5 & 13.89 & 86.11 & 0.00 & 42.90 & 35.44 & 21.65 & 52.78 & 25.00 & 22.22 \\
Wan 3.0 & 5.56 & 88.89 & 5.56 & 37.86 & 36.84 & 25.30 & 44.44 & 33.33 & 22.22 \\
MiniMax H3 & 8.33 & 88.89 & 2.78 & 28.29 & 59.44 & 12.27 & 41.67 & 36.11 & 22.22 \\
\cwgroupdivider
LynnReal-Omni & 5.56 & 91.67 & 2.78 & 32.03 & 55.25 & 12.73 & 38.89 & 50.00 & 11.11 \\
Cosmos 3 Super & 2.78 & 94.44 & 2.78 & 18.17 & 69.84 & 12.00 & 36.11 & 41.67 & 22.22 \\
\midrule
Primary (4) & 9.03 & 88.19 & 2.78 & 36.28 & 43.84 & 19.88 & 49.31 & 27.78 & 22.92 \\
All six & 7.41 & 89.81 & 2.78 & 32.55 & 50.07 & 17.37 & 45.37 & 33.80 & 20.83 \\
\bottomrule
\end{tabular*}
\end{cwblock}

With 10,000 paired draws of 35 scenes, the gain in complete sequences over Direct is $+27.25$ percentage points (95\% CI $[18.68, 35.77]$)\ in the primary comparison and $+25.15$ percentage points $[17.48,32.83]$ across all six generators.

\paragraph{Sensitivity to generator selection.}
Of the 82 events passed by all four commercial generators, 25 passed on all ten systems and ten had unresolved judgments without a failure. For the remaining 47, at least one of the other six generators failed. These events span 24 scenes and six families. The share with a failure was 57.3\% (95\% CI $[43.5\%,70.5\%]$, 20,000 bootstrap draws of 35 scenes, equal event weights). Across all 15 four-generator subsets of the other six, 22--47 of the 82 events had a failure (median 40). With identical guide files before preprocessing, 32 of 51 eligible events had a failure.

\paragraph{Equal counts, different events.}
In the balance scale task, the GLM-5.4 program failed only the placement check in both execution and projection. With its untextured guide, Kling v4 failed only the final balance check and Wan 3.0 only the selection of the smallest weight. MiniMax H3 and Seedance 2.5 passed all four primary checks, including the response of the beam and pans.

\par\endgroup
\clearpage
\section{Qualitative Results}\label{app:qualitative}

Together with \cref{fig:agent-scenes,fig:video-scenes}, the following comparisons cover 16 scene construction tasks and 12 video generation tasks. Each construction panel shows all 12 configurations in \cref{tab:coding-current}. Each single-time video comparison uses one untextured reference guide for all ten generators in \cref{tab:author}.
\par\medskip
  \par\noindent\begin{minipage}{\linewidth}
  \centering
  \includegraphics[width=1\linewidth]{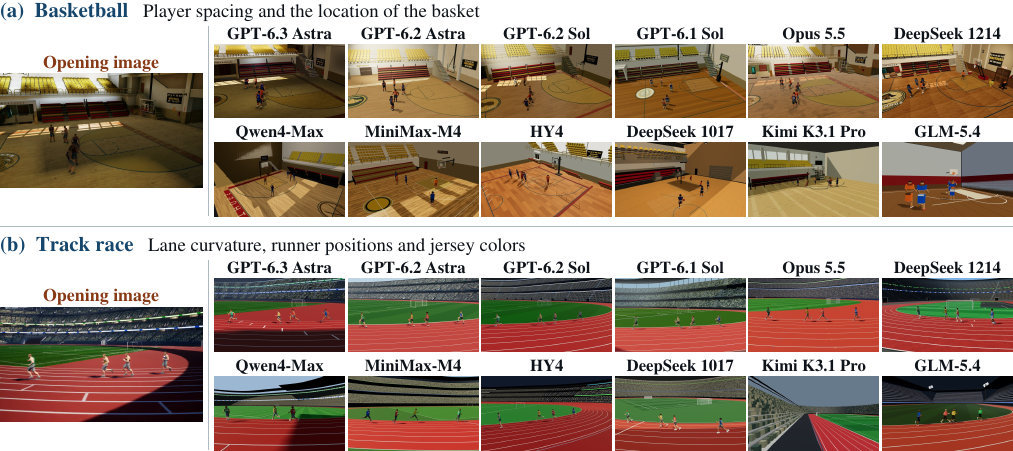}
  \captionof{figure}{\textbf{Court and track layouts.} The opening view separates the runners across the frame. The Kimi K3.1 Pro camera looks down the lanes, leaving the runners outside the visible stretch of track.}\label{fig:qual-sports}
  \end{minipage}\par
\par\medskip
  \par\noindent\begin{minipage}{\linewidth}
  \centering
  \includegraphics[width=1\linewidth]{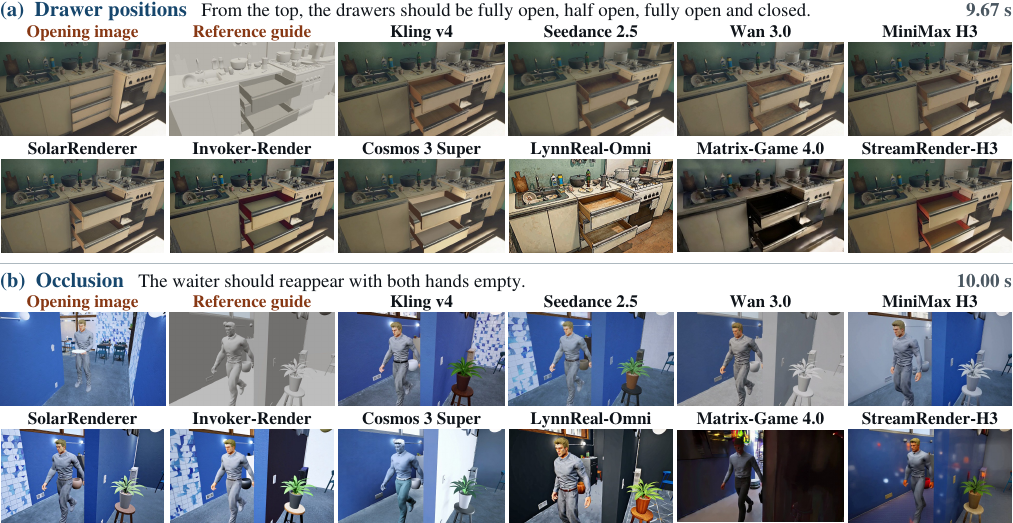}
  \captionof{figure}{\textbf{Object state and occlusion.} Two drawers must be fully open, one half open and one closed at the same instant. The waiter must emerge empty-handed after setting down a tray behind the wall. The untextured guide and all ten outputs are shown at the labeled time.}\label{fig:qual-occlusion}
  \end{minipage}\par

\clearpage
\subsection{Scene construction across environments}\label{app:qual-builds}
  \par\noindent\begin{minipage}{\linewidth}
  \centering
  \includegraphics[width=1\linewidth]{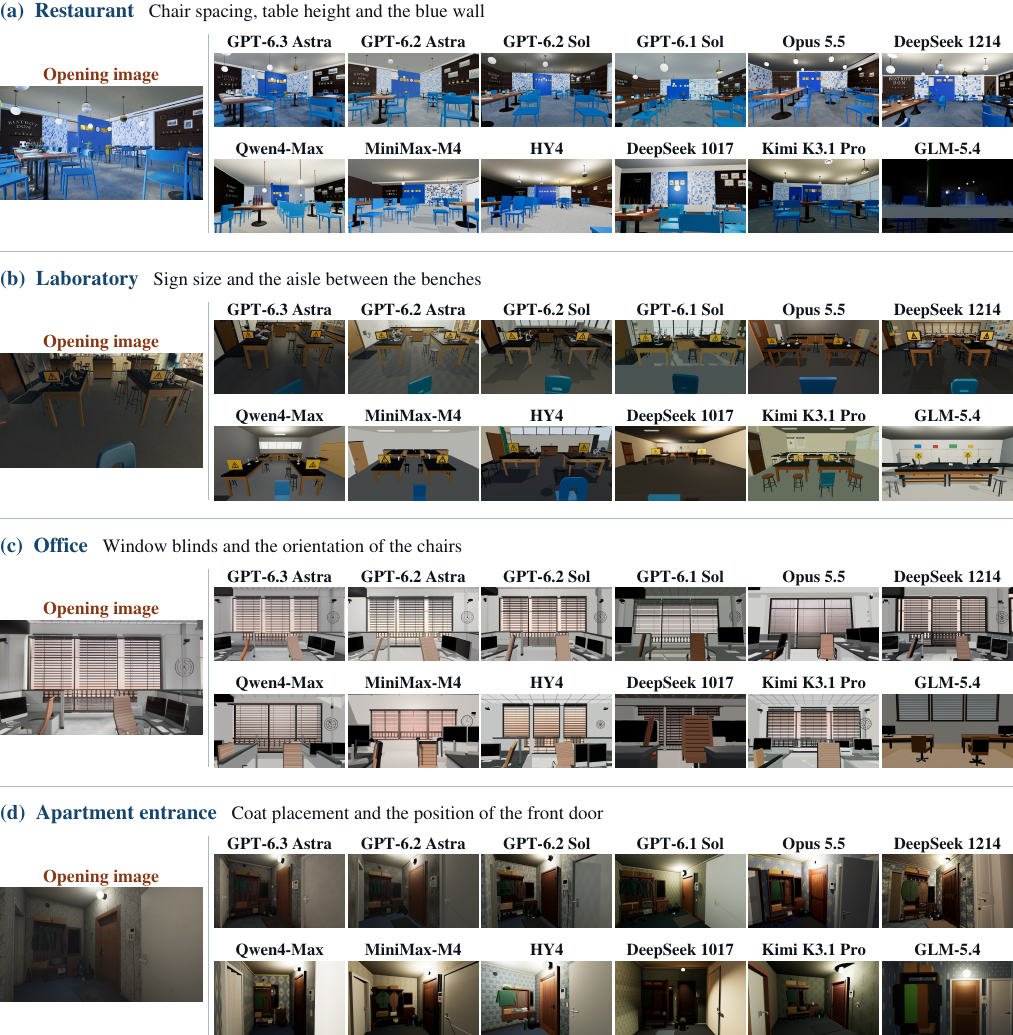}
  \captionof{figure}{\textbf{Indoor layouts.} Chair spacing determines the clearance available for a camera moving beneath the seats. In the laboratory, the projected size and separation of the signs determine how prominently a change to either sign appears.}\label{fig:qual-indoor}
  \end{minipage}\par

\clearpage
  \par\noindent\begin{minipage}{\linewidth}
  \centering
  \includegraphics[width=1\linewidth]{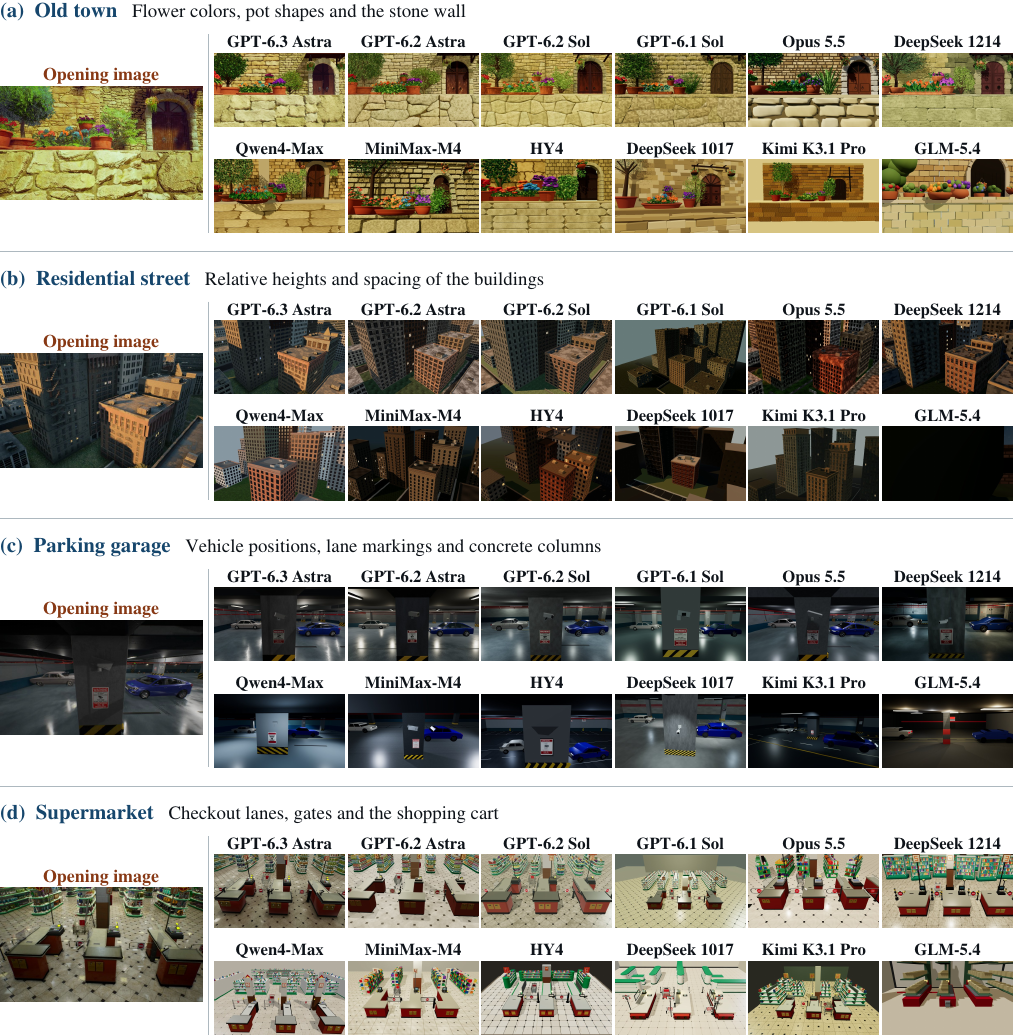}
  \captionof{figure}{\textbf{Spatial relationships and occlusion.} In the garage, the central column separates the cars in the opening image. Across programs, the apparent width of the column and its position relative to the cars change how much of each vehicle is visible.}\label{fig:qual-urban}
  \end{minipage}\par

\clearpage
  \par\noindent\begin{minipage}{\linewidth}
  \centering
  \includegraphics[width=1\linewidth]{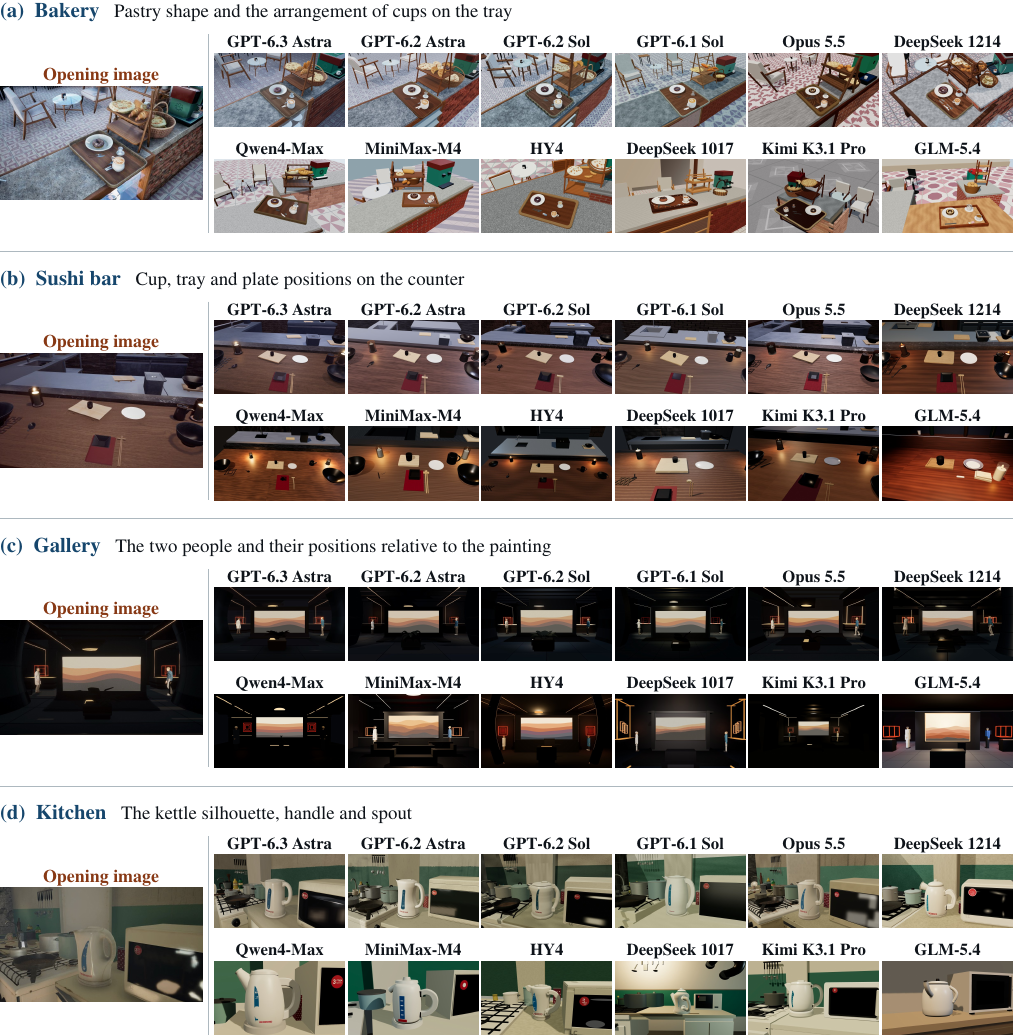}
  \captionof{figure}{\textbf{Object shape and placement.} The bakery and sushi bar require distinct objects to occupy neighboring positions. The painting provides a scale reference for the two people in the gallery. The handle and spout define the silhouette of the kettle. The bakery panel shows the initial arrangement for the edit in \cref{fig:video-scenes}.}\label{fig:qual-objects}
  \end{minipage}\par

\clearpage
\subsection{Video generation from a common guide}\label{app:qual-videos}
Each panel starts with the opening image and a frame from the untextured reference guide. The remaining frames show four commercial and six academic generators at the same instant. We sample the guide and the outputs by presentation time to align videos with different frame rates.
\par\medskip
  \par\noindent\begin{minipage}{\linewidth}
  \centering
  \includegraphics[width=1\linewidth]{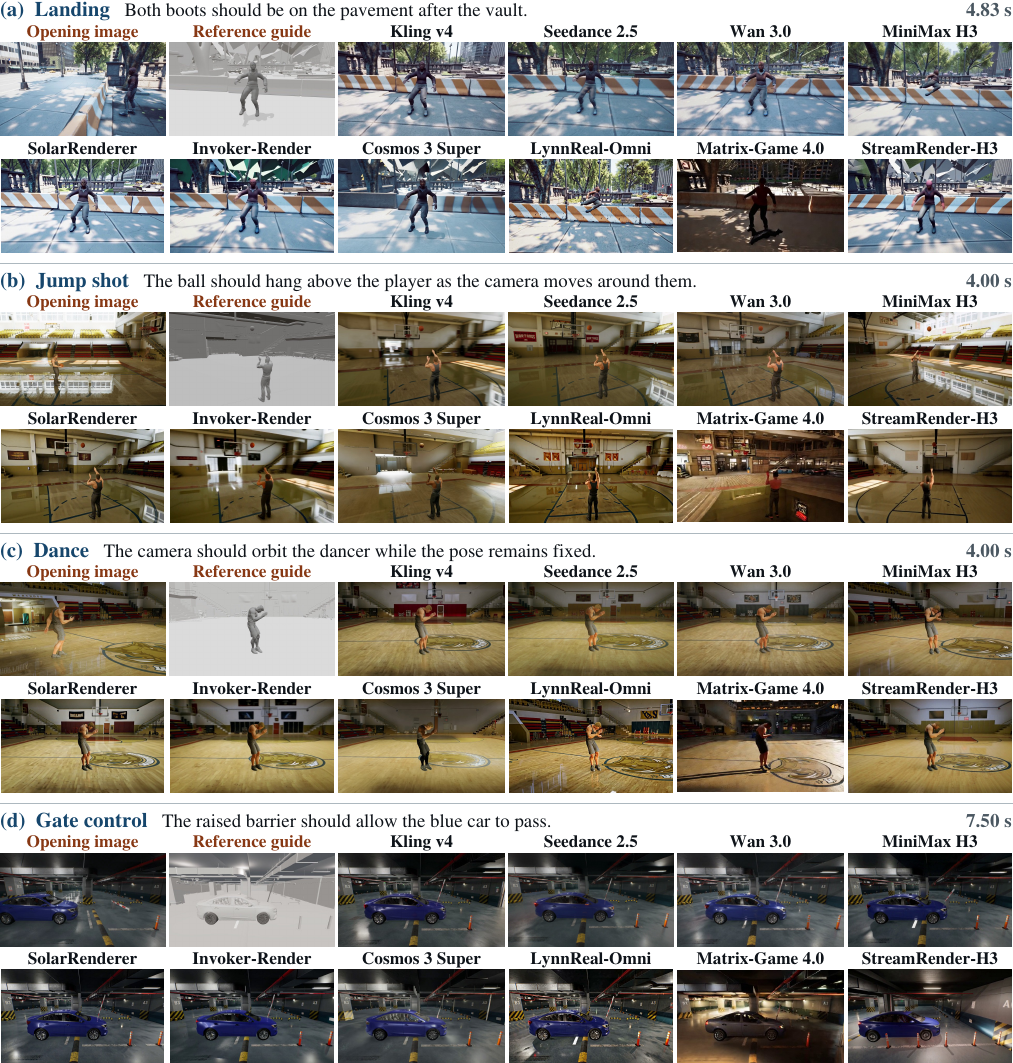}
  \captionof{figure}{\textbf{Motion and timing.} At 4.83\,s, the athlete has landed in the reference guide but is still above the barrier in the MiniMax H3 and LynnReal-Omni videos. The basketball and dance sequences require the subject to hold a pose while the viewpoint changes.}\label{fig:qual-motion}
  \end{minipage}\par

\clearpage
  \par\noindent\begin{minipage}{\linewidth}
  \centering
  \includegraphics[width=1\linewidth]{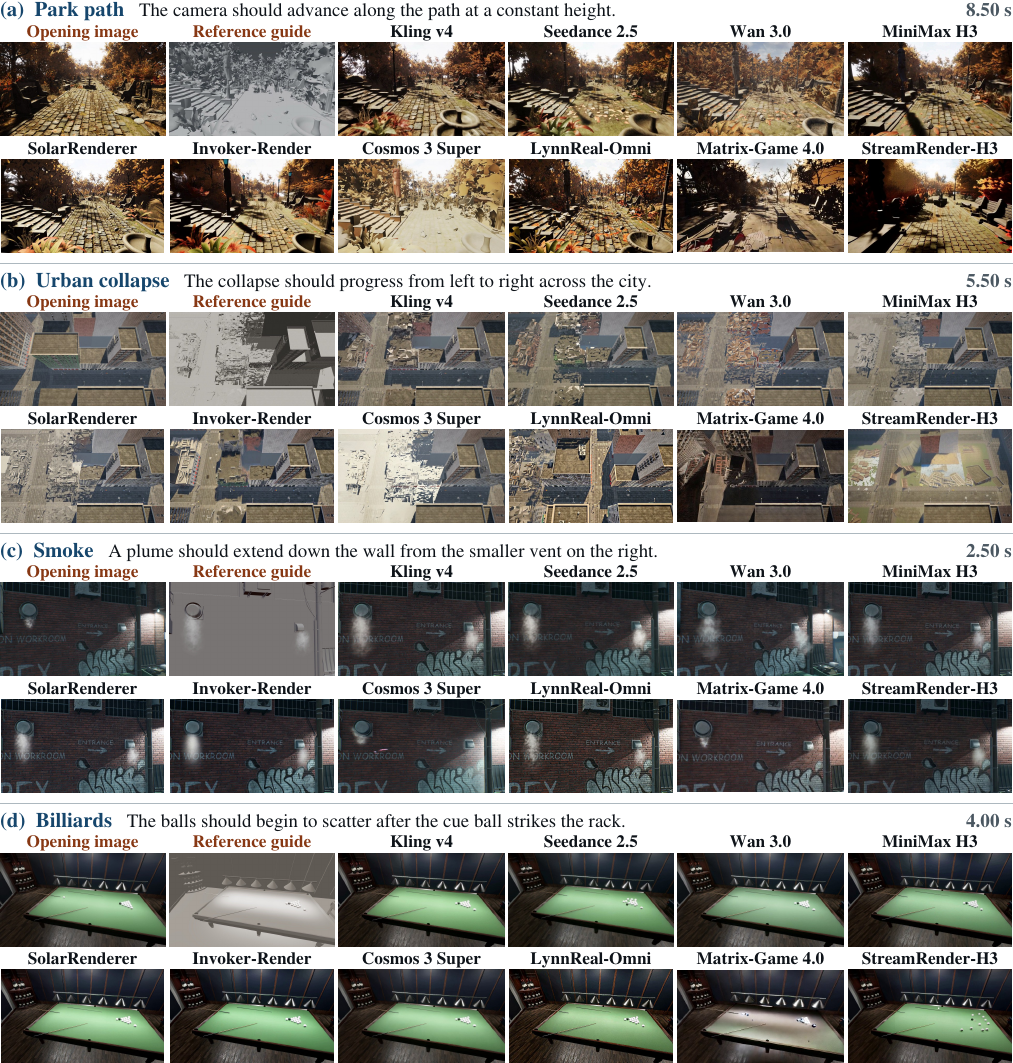}
  \captionof{figure}{\textbf{Camera motion and scene dynamics.} The park scene specifies camera translation along a fixed path. The other scenes require changes in the environment, from a sequence of building collapses to a localized smoke plume and collisions between balls.}\label{fig:qual-dynamics}
  \end{minipage}\par

\clearpage
\subsection{Event sequences over time}\label{app:qual-time}
  \par\noindent\begin{minipage}{\linewidth}
  \centering
  \includegraphics[width=1\linewidth]{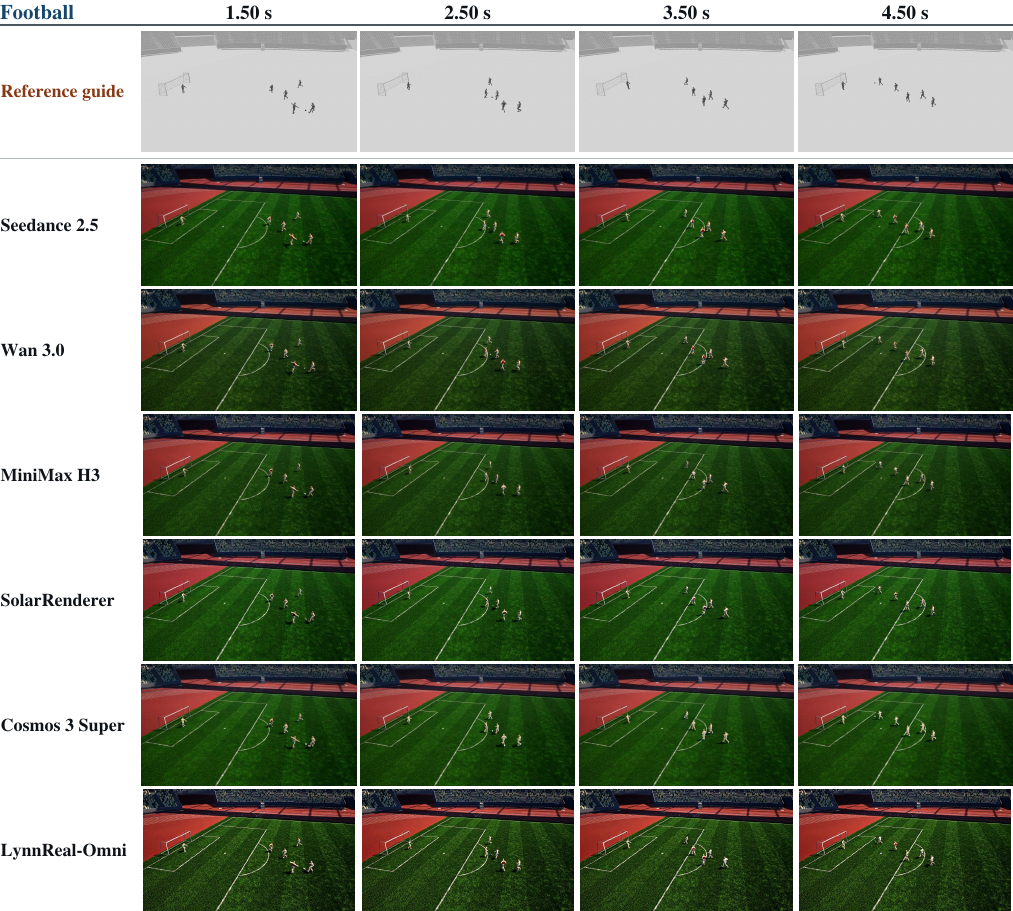}
  \captionof{figure}{\textbf{A two-pass attack.} Each column aligns six generated videos with the same reference guide. The four times sample the first pass, the through ball, the reception and the shot. The fixed viewpoint makes the positions of the players relative to the penalty area directly comparable.}\label{fig:qual-football}
  \end{minipage}\par
\par\medskip
The receiver must start running before the first pass reaches the central attacker. The second pass must then lead the receiver into space. We check both dependencies by tracking ball contacts and player motion throughout the attack.

\clearpage
  \par\noindent\begin{minipage}{\linewidth}
  \centering
  \includegraphics[width=1\linewidth]{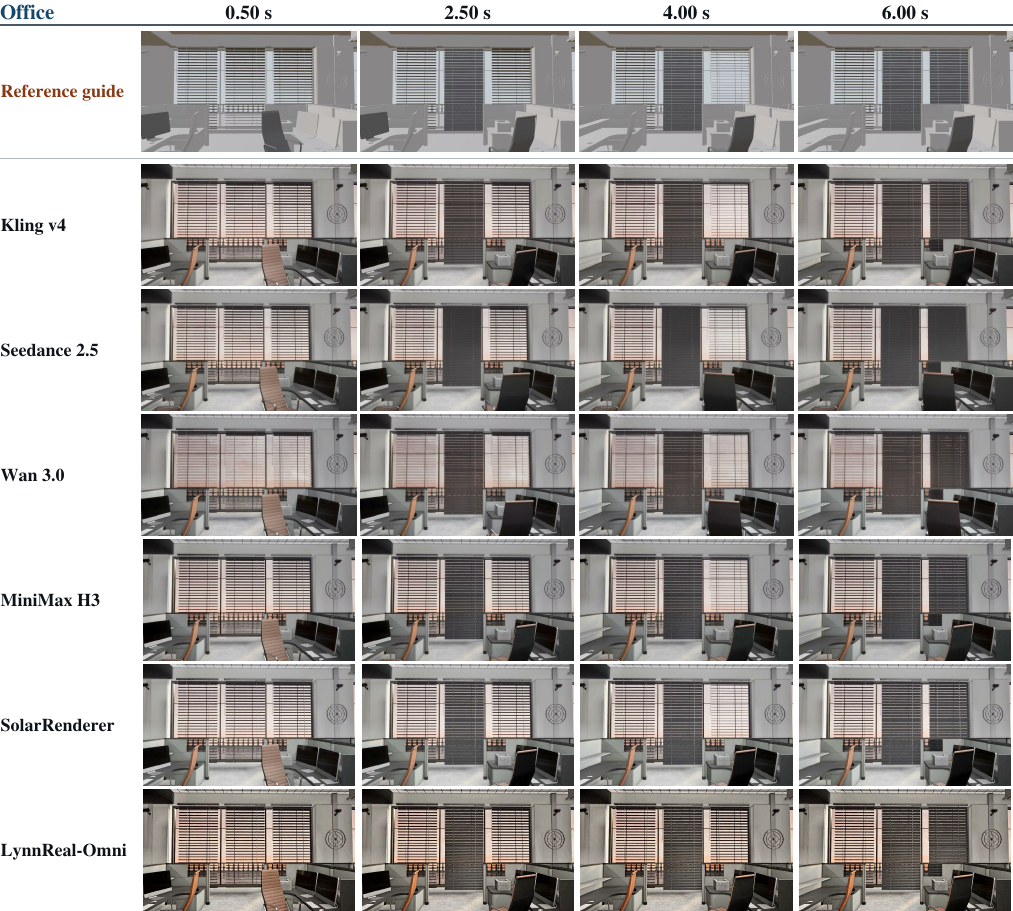}
  \captionof{figure}{\textbf{Coordinated changes in an office.} The center blind closes as the right chair rotates. The monitors on the left then disappear as the right blind closes. The left blind must remain open throughout the sequence.}\label{fig:qual-office}
  \end{minipage}\par
\par\medskip
At 6\,s, the right blind is closed in the Kling v4, Seedance 2.5, SolarRenderer and LynnReal-Omni outputs. The timing check distinguishes these visually similar end states by measuring when the blind first reaches the closed position relative to the 5\,s target.

\end{document}